%% file: main.tex
\documentclass{article}
\PassOptionsToPackage{numbers,square,sort&compress}{natbib}
\usepackage[preprint]{neurips_2025}
\makeatletter\renewcommand{\@noticestring}{}\makeatother  % no "Preprint." footer
\def\arxivversion{1}           % turns on the arXiv-only parts of the shared sec/*.tex files

\usepackage[utf8]{inputenc}
\usepackage[T1]{fontenc}
\usepackage{times}
\usepackage{xspace}
\usepackage[dvipsnames]{xcolor}
\usepackage{graphicx,amsmath,amssymb,booktabs,nicefrac}
\usepackage[format=plain,labelformat=simple,labelsep=period,font=small,labelfont=bf]{caption}
\usepackage[font=footnotesize,skip=3pt,subrefformat=parens]{subcaption}
\usepackage[hyphens]{url}

\input{preamble}

\makeatletter
\renewcommand{\paragraph}{\@startsection{paragraph}{4}{\z@}{1.5ex \@plus 0.5ex \@minus 0.2ex}{-1em}{\normalsize\bf}}
\renewcommand{\normalsize}{\@setfontsize\normalsize\@xpt\@xipt
  \abovedisplayskip 7\p@ \@plus 2\p@ \@minus 5\p@ \abovedisplayshortskip \z@ \@plus 3\p@
  \belowdisplayskip \abovedisplayskip \belowdisplayshortskip 4\p@ \@plus 3\p@ \@minus 3\p@}
\normalsize
\makeatother
\usepackage{adjustbox}
\usepackage{fontawesome5}  % icons of the release links under the title

\renewcommand{\resizebox}[3]{\adjustbox{max width=#1}{#3}}


\definecolor{cvprblue}{rgb}{0.21,0.49,0.74}
\usepackage[pagebackref,breaklinks,colorlinks,allcolors=cvprblue]{hyperref}
\usepackage[capitalize]{cleveref}
\crefname{section}{Sec.}{Secs.}
\Crefname{section}{Section}{Sections}
\crefname{table}{Tab.}{Tabs.}
\Crefname{table}{Table}{Tables}
\crefname{figure}{Fig.}{Figs.}
\Crefname{figure}{Figure}{Figures}
\crefname{equation}{Eq.}{Eqs.}

\makeatletter
\DeclareRobustCommand\onedot{\futurelet\@let@token\@onedot}
\def\@onedot{\ifx\@let@token.\else.\null\fi\xspace}
\def\eg{\emph{e.g}\onedot} 
\def\ie{\emph{i.e}\onedot}

\makeatother
\newcommand{\maketitlesupplementary}{\begin{center}{\Large\bfseries Appendix}\end{center}\vspace{0.5em}}

\title{WildTrack3D: Metric 3D Tracking in the Wild}

\newcommand{\logo}[1]{\raisebox{-0.5\height}{#1}}
\author{\textbf{\small Weikai Huang$^{1}$ \hspace{0.55em} Jieyu Zhang$^{1}$ \hspace{0.55em} Sijun Li$^{1}$ \hspace{0.55em} Bowen Wen$^{2}$ \hspace{0.55em} Baicheng Wu$^{1}$ \hspace{0.55em} Gehao Zhang$^{1}$} \\
\textbf{\small Bharath Hariharan$^{3}$ \hspace{0.55em} Zhongzheng Ren$^{4,5}$ \hspace{0.55em} Ranjay Krishna$^{1}$} \\[4pt]
{\normalfont\small $^1$University of Washington \hspace{0.45em} $^2$NVIDIA \hspace{0.45em} $^3$Cornell University \hspace{0.45em} $^4$UNC-Chapel Hill \hspace{0.45em} $^5$Allen Institute for AI} \\[8pt]
\logo{\includegraphics[height=0.7cm]{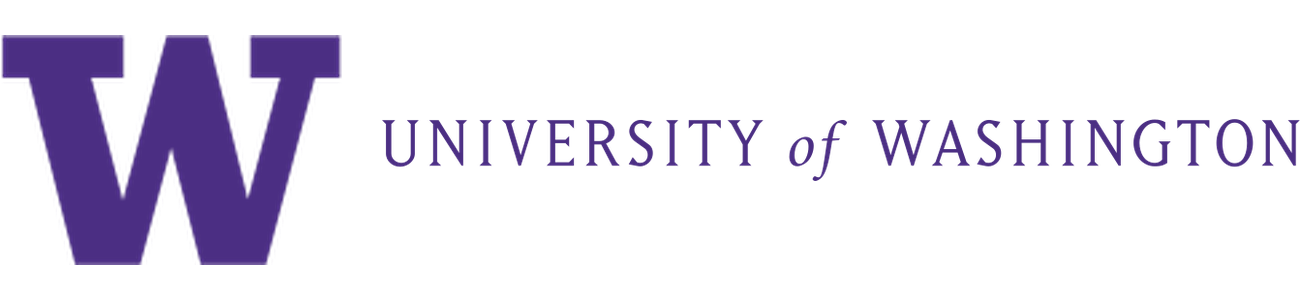}}\hspace{1.2em}\logo{\includegraphics[height=0.7cm]{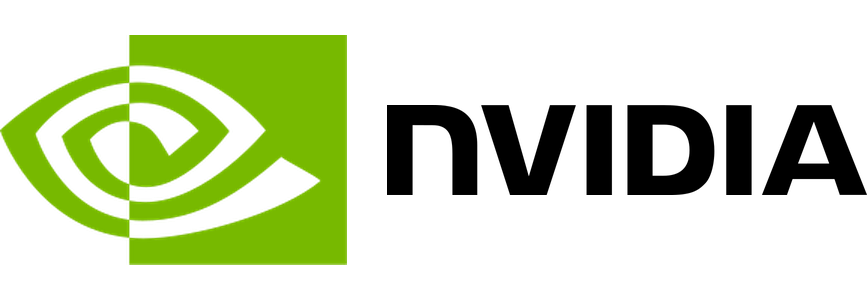}}\hspace{1.2em}\logo{\includegraphics[height=0.7cm]{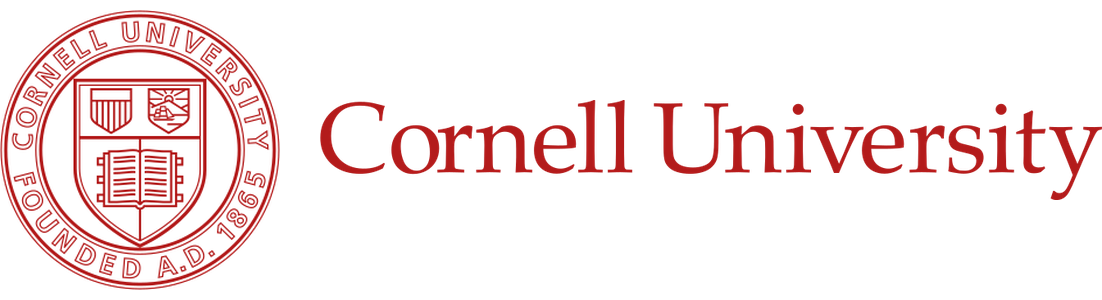}}\hspace{1.2em}\logo{\includegraphics[height=0.7cm]{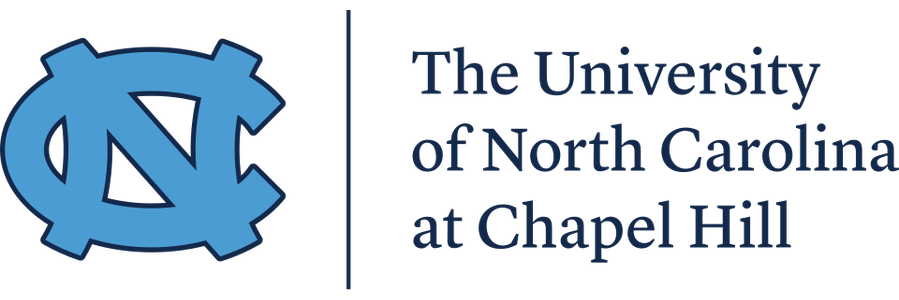}}\hspace{1.2em}\logo{\includegraphics[height=0.7cm]{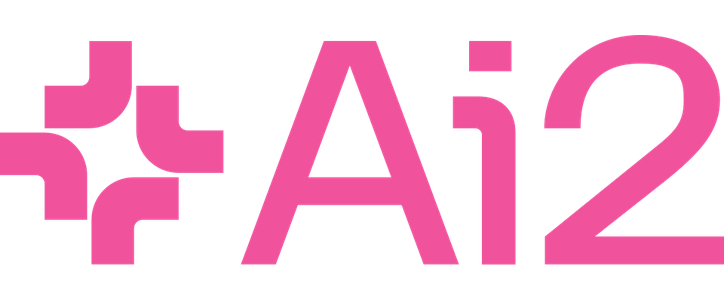}} \\[8pt]
{\normalfont\small
\begin{tabular}{@{}r@{\hspace{0.6em}}l@{}}
\faGlobe\ Project Page: & \url{https://weikaih04.github.io/wildtrack3d/} \\
\faGithub\ Code: & \url{https://github.com/weikaih04/wildtrack3d}
\end{tabular}}}

\makeatletter\renewcommand{\@toptitlebar}{\vskip 0.2in}\renewcommand{\@bottomtitlebar}{\vskip 0.2in}\makeatother

\begin{document}
\maketitle
\vspace{-0.6em}
\begin{figure}[h]
  \centering
  \includegraphics[width=\linewidth]{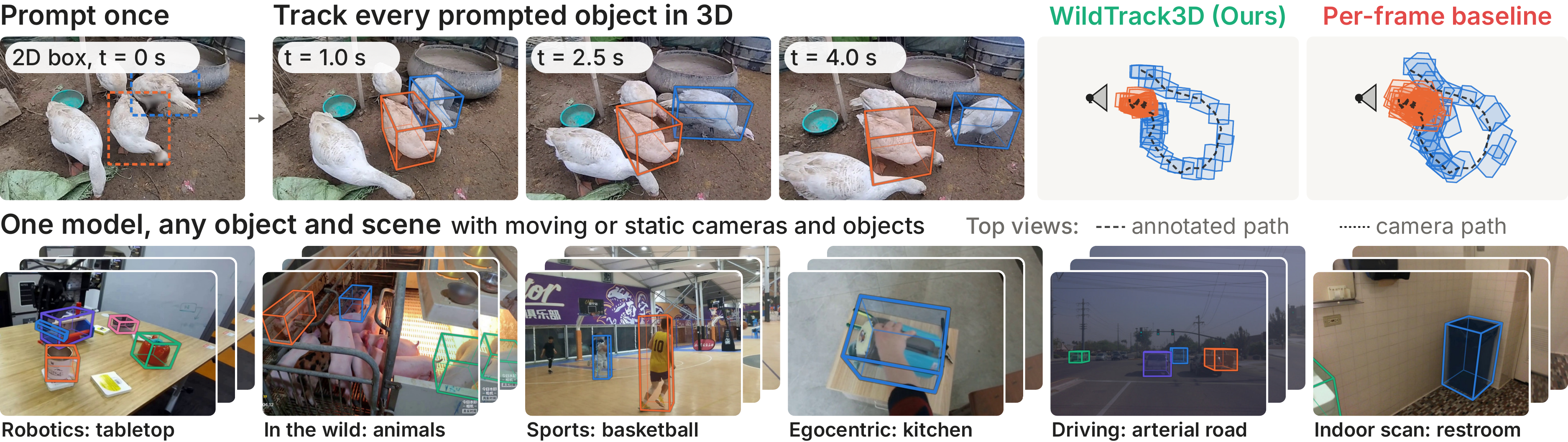}
  \caption{\textbf{Promptable 3D object tracking.} Given a 2D box on the first frame, \model returns each object's metric 3D box in every later frame of a monocular video. \textit{Top:} on a held-out video, our boxes follow the annotated paths (dashed, seen from above), while a 2D tracker with a per-frame 3D detector scatters them. \textit{Bottom:} our predictions across domains (three frames per tile, about 1\,s apart).}
  \label{fig:teaser}
\end{figure}
\input{sec/0_abstract}

\input{sec/1_intro}

\input{sec/3_method}

\input{sec_arxiv/4_data}

\input{sec_arxiv/5_experiments}

\input{sec_arxiv/6_downstream}

\input{sec/2_related}

\input{sec/7_conclusion}

\clearpage
{
    \small
    \bibliographystyle{ieeenat_fullname}
    \bibliography{main}
}

\input{sec_arxiv/X_suppl}

\end{document}

%% file: preamble.tex
\usepackage{cuted} %< for strip environment

\usepackage{currfile} %< for \currfilebase macro

\usepackage{caption} %< for "\captionof" commands (teaser)

\newcommand{\model}[0]{WildTrack3D\xspace}
\newcommand{\dataset}[0]{WildTrack3D-2M\xspace}
\newcommand{\policy}[0]{\model-Policy\xspace}

\usepackage{multirow}
\usepackage{makecell}
\usepackage{colortbl}
\definecolor{oursbg}{RGB}{232,241,251}
\definecolor{dgood}{RGB}{22,128,60}
\definecolor{dbad}{RGB}{190,45,45}
\newcommand{\dup}[1]{{\scriptsize\color{dgood}#1}}
\newcommand{\ddn}[1]{{\scriptsize\color{dbad}#1}}
\newcommand{\dz}[1]{{\scriptsize\color{gray}#1}}

\usepackage{microtype}
\makeatletter
\renewcommand\paragraph{\@startsection{paragraph}{4}{\z@}{1.0ex \@plus .5ex \@minus .2ex}{-1em}{\normalfont\normalsize\bfseries}}
\def\cvprsection{\@startsection {section}{1}{\z@}{-6pt plus -2pt minus -2pt}{4pt} {\large\bf}}
\def\cvprsubsection{\@startsection {subsection}{2}{\z@}{-5pt plus -2pt minus -2pt}{3pt} {\elvbf}}
\g@addto@macro\normalsize{%
  \setlength\abovedisplayskip{5pt plus 2pt minus 2pt}\setlength\belowdisplayskip{5pt plus 2pt minus 2pt}%
  \setlength\abovedisplayshortskip{2pt plus 2pt}\setlength\belowdisplayshortskip{4pt plus 2pt minus 2pt}}
\makeatother

%% file: sec/0_abstract.tex
\begin{abstract}
To understand the physical world, vision models must reason about objects not just as they appear in individual 2D frames, but as they persist and evolve through 3D space and time.
Although it is possible today to track 3D objects by combining 2D tracking methods with single-frame 3D detection, independently estimating geometry in each frame fails to exploit information accumulated across observations. 
We introduce \textbf{\model}, a model for promptable in-the-wild 3D object tracking that maintains both object identity and geometric information over time. 
\model combines a promptable video tracker with a depth-anchored 3D prediction head and an object-centric 3D memory of earlier frames, which keeps the predicted boxes consistent over time. To support training across diverse objects and motion patterns, we introduce \textbf{\dataset}, a collection of 238K videos and 2.29M object tracks from fourteen sources, including four newly constructed datasets. \model substantially outperforms the strongest baseline, a promptable 2D tracker whose masks are lifted to 3D boxes with depth in every frame, achieving \textbf{37.4 vs.\ 26.6 3D AUC} with depth input on evaluation datasets drawn from training domains and \textbf{49.0 vs.\ 30.5} on datasets excluded from video training.
We will release our code, models, and the newly constructed datasets.
\end{abstract}

%% file: sec/1_intro.tex
\section{Introduction}
\label{sec:intro}

Videos reveal a changing view of a persistent 3D world: objects move, rotate, and disappear from view, yet retain their identities and physical geometry. Maintaining a persistent 3D track is fundamental to spatio-temporal intelligence, with applications in robotics, embodied AI, and augmented reality. Recent advances in monocular 3D detection~\cite{brazil2023omni3dlargebenchmarkmodel,huang2026wilddet3dscalingpromptable3d} have made it possible to localize diverse objects in individual images. However, new challenges arise in videos that cannot be addressed by processing each frame independently. Consider a chair rotating from a frontal to a side view. While its physical dimensions remain unchanged, independent 3D predictions may disagree about its width, depth, and orientation as different surfaces become visible. These inconsistencies become more pronounced under occlusion, camera motion, and changes in viewpoint.

Despite progress in video understanding and 3D perception, existing methods address only parts of this problem. Promptable video trackers~\cite{ravi2024sam2segmentimages,carion2026sam3segmentconcepts} can follow arbitrary objects through video but produce only 2D predictions. Traditional 3D multi-object trackers~\cite{hu2021monocularquasidense3dobject,fischer2022cc3dtpanoramic3dobject,lin2023sparse4dv2recurrenttemporal} recover trajectories in 3D but are largely restricted to predefined object categories and sensing configurations, while 6D pose trackers~\cite{wen2024foundationposeunified6dpose,wen2023bundlesdfneural6doftracking,wen2021bundletrack6dposetracking,wen2020se3tracknetdatadriven6dpose} typically require object-specific references or depth measurements. To our knowledge, no existing end-to-end model can track arbitrary prompted objects in 3D across unconstrained videos. A natural alternative is to combine a state-of-the-art 2D video tracker with monocular 3D detection, independently lifting each tracked object into 3D. However, this approach inherits the limitations of per-frame estimation, producing inconsistent geometry and trajectories despite maintaining object identity. 

Developing a general-purpose 3D tracking model for videos presents three technical challenges. \textbf{(1)~3D boxes must stay consistent over time.} Each frame provides only partial evidence about an object's shape, dimensions, and pose. Appearance-based representations are effective for following an object's identity, but keeping its geometry consistent under rotation and occlusion requires retaining what earlier frames showed, in an explicit object-centric 3D memory. \textbf{(2)~Metric 3D geometry must be recovered for arbitrary objects.} In the wild, objects have no category of known size, their distances range from centimetres to tens of metres, and cameras differ in intrinsics, so metric size and distance cannot come from the priors of a single domain. \textbf{(3)~Learning these capabilities requires diverse, temporally consistent 3D supervision at scale.} Existing 3D tracking datasets are concentrated in constrained domains.

We address these challenges with \textbf{\model}, a promptable model for in-the-wild 3D object tracking (\cref{fig:arch}). Our key insight is to separate object identity tracking from 3D geometric estimation while maintaining dedicated temporal memories for both. A promptable video tracker maintains a 2D memory to associate the target across frames, accommodating changes in appearance and occlusion. A geometry-aware 3D head estimates the object's spatial properties from visual and depth cues, predicting its distance as a correction to the depth observed on the object. Also, we introduce an \textit{object-centric 3D memory} that carries geometric information across observations, which keeps the size and orientation of the predicted box consistent over time. This separation lets \model leverage the robustness of modern video trackers for identity association while explicitly reasoning about the persistent 3D geometry of tracked objects.

To train \model at scale, we introduce \textbf{\dataset}, a unified collection of 238K videos and 2.29M object tracks drawn from fourteen sources. Beyond integrating existing 3D tracking datasets, we construct four complementary data sources spanning unconstrained videos, robotic environments, synthetic scenes, and fully simulated environments with exact labels for every object. Together, these sources provide temporally consistent supervision across diverse object categories, viewpoints, environments, and motion patterns.

Across our benchmarks, \model substantially outperforms approaches that independently lift 2D tracks into 3D. On seven evaluation datasets from domains represented in training, it achieves \textbf{37.4 3D AUC}, compared to \textbf{26.6} for the strongest baseline, which fits a box to the tracked object's depth points in every frame, and 15.2 for per-frame 3D detection. These gains generalize to four video datasets excluded from video training (\textbf{49.0 vs.\ 30.5}) and persist without depth input (\textbf{25.4 vs.\ 13.0}).

Beyond tracking benchmarks, we extend \model to a robot manipulation policy that acts on its persistent 3D object tracks. On LIBERO-PRO~\cite{zhou2026liberoprorobustfairevaluation} and RoboTwin~2.0~\cite{chen2025robotwin20scalabledata}, the policy outperforms recent vision-language-action and world-action models in average success (\textbf{66.3\%} and \textbf{57.0\%}).

%% file: sec/3_method.tex
\section{In-the-wild 3D tracking}
\label{sec:method}

\begin{figure*}[t]
  \centering
  \includegraphics[width=0.98\linewidth]{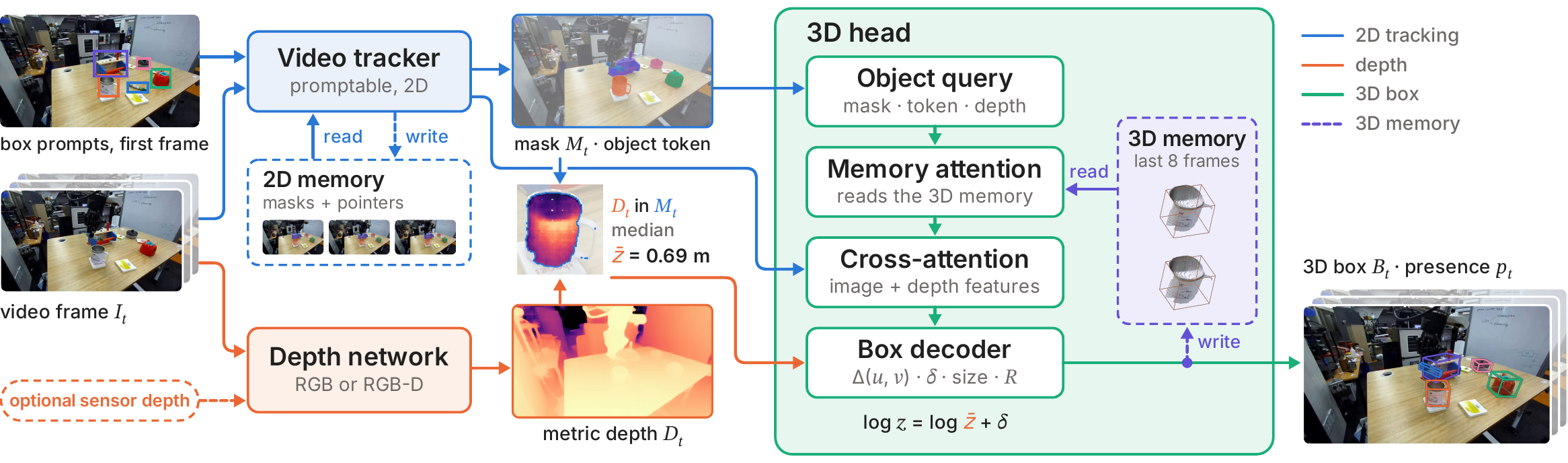}
  \caption{\textbf{\model architecture.} At each frame $t$, a video tracker (blue) gives each prompted object's mask $M_t$ and object token, and a depth network (orange) gives metric depth $D_t$. The 3D head (green) reads the object's 3D memory (violet) and predicts its box $B_t$: the projected center as an offset $\Delta(u,v)$ from the center of the mask's 2D box, and the depth as a residual $\delta$ on the median depth $\bar z$ inside the mask.}
  \label{fig:arch}
\end{figure*}

Given an RGB video $\{I_t\}_{t=1}^{T}$ with camera intrinsics $\{K_t\}_{t=1}^{T}$ and an initial 2D object prompt, our goal is to predict the object's presence $p_t$ and oriented 3D box $B_t=(\mathbf{c}_t,\mathbf{s}_t,R_t)$ (center, size and rotation) in each frame. We consider online tracking, where predictions depend only on current and past observations, and support multiple prompted objects within the same video.\looseness=-1

\subsection{Why is in-the-wild 3D tracking challenging?}
\label{sec:challenge}

Existing systems obtain 3D tracks in two steps. A single-image model estimates a box from each frame alone,
\begin{equation}
B_t=f(I_t,\,K_t,\,\mathbf{b}_t),
\label{eq:perframe}
\end{equation}
where $f$ is a single-image 3D detector and $\mathbf{b}_t$ is the object's 2D box in frame $t$; the boxes are then associated and smoothed over time, typically with a Kalman filter~\cite{weng20203dmultiobjecttrackingbaseline,huang2026wilddet3dscalingpromptable3d} or with learned appearance and motion cues~\cite{hu2021monocularquasidense3dobject,fischer2022cc3dtpanoramic3dobject}. Time thus enters only after prediction, through a step that sees box parameters and not the images: it can make the boxes steadier, but it cannot recover what a frame did not show. Trackers that carry object queries through the video~\cite{pang2023standingpastfuturespatiotemporal,lin2023sparse4dv3advancingendtoend} put time inside the model, but only for fixed categories, on a calibrated rig with known ego-motion.\looseness=-1

\noindent\textbf{Challenges.}
A model for this task faces two challenges.
\textbf{(C1)~3D temporal consistency.}
The 3D box of an object must stay consistent over the video: for a rigid object the same size in every frame, and a position and an orientation that change only as the object moves. Per-frame 3D detection has no state that could enforce this, and a video tracker remembers the object's 2D appearance, not its geometry.
\textbf{(C2)~Metric 3D geometry for arbitrary objects in the wild.}
In the wild, objects are of any kind, with no category of known size, and their distances range from a few centimetres for a hand-held object to tens of metres for a car on the road. Cameras differ in intrinsics, and most videos come without sensor depth. The metric distance and size of an object therefore cannot come from the priors of a single domain.

\subsection{Overview}
\label{sec:arch}
\model addresses both challenges in one model (\cref{fig:arch}): a video tracker keeps the object's identity, and a 3D head with a memory of its own predicts its metric box. At frame $t$, a promptable video tracker $\mathcal{T}$, which already follows objects of any kind through occlusion and clutter~\cite{ravi2024sam2segmentimages,carion2026sam3segmentconcepts}, reads the image and its 2D memory $\mathcal{M}^{\mathrm{2D}}_{t-1}$ of the previous frames. For each prompted object it outputs a mask $M_t$, the probability $p_t$ that the object is present, and a token $\mathbf{o}_t$ that summarizes it. A depth network~\cite{piccinelli2024unidepthuniversalmonocularmetric,wang2025moge2accuratemonoculargeometry,tan2026maskeddepthmodelingspatial} predicts a dense metric depth map $D_t$ from RGB and, when given, sensor depth. A 3D head $\mathcal{H}$ then predicts the box:
\begin{equation}
\begin{aligned}
(M_t,\,p_t,\,\mathbf{o}_t)&=\mathcal{T}\big(I_t,\,\mathcal{M}^{\mathrm{2D}}_{t-1}\big),\\
B_t&=\mathcal{H}\big(\mathbf{q}_t,\;\mathcal{M}^{\mathrm{3D}}_{t-1},\;F_t\big),
\end{aligned}
\end{equation}
where $\mathbf{q}_t$ is a query that says what to look for (the 2D box of the mask $M_t$, the object token $\mathbf{o}_t$, the mask and the depth of $D_t$ inside the box), $\mathcal{M}^{\mathrm{3D}}_{t-1}$ is a 3D memory of the object's earlier frames, and $F_t$ are tokens of the current frame. In contrast to \cref{eq:perframe}, the box depends on earlier frames.

\noindent\textbf{Design space.}
We organize the design as four questions, two per challenge, and compare each answer with its alternative (\cref{sec:exp_ablation,sec:supp_ablation}).
For 3D temporal consistency (C1, \cref{sec:design}): \emph{where does the 3D state live}, in the tracker's memory or in a memory of its own (D1), and \emph{when does the past enter}, after the prediction, by filtering the boxes, or before it (D2)?
For metric 3D geometry (C2, \cref{sec:design_metric}): \emph{what does the head see}, image features alone or also the camera ray and depth of every patch (D3), and \emph{how is the distance predicted}, regressed directly or as a correction to the observed depth (D4)?
In each case we take the second option.

\subsection{Designs for 3D temporal consistency}
\label{sec:design}

\noindent\textbf{(D1)~Two memories.}
Identity and geometry place different requirements on a memory, and we therefore maintain two separate memories. The tracker's 2D memory $\mathcal{M}^{\mathrm{2D}}$ stores dense mask features of earlier frames and determines \emph{which pixels} belong to the object. It underlies the robustness of in-the-wild 2D tracking, and we retain its design, initializing $\mathcal{T}$ from SAM~3.1~\cite{carion2026sam3segmentconcepts}. Consistency in 3D requires a different representation: a few tokens per object that encode its size, orientation and visible shape in metric units. Writing these into the tracker's memory would mix metric quantities into features trained for pixel matching; the 3D head is therefore given a dedicated memory. Storing the 3D state in the tracker's memory instead yields less stable boxes (rotation-rate error 25.5 vs.\ 17.0\,deg/s, flips 6.0\% vs.\ 3.1\%; \cref{sec:supp_ablation}). The head also takes the tracker's image features as input, and the two are trained jointly.

\noindent\textbf{(D2)~An object-centric 3D memory, read before prediction.}
A single frame is only a partial observation of an object: it shows one side, which is often truncated, occluded or only a few pixels wide. The 3D memory provides the evidence from earlier frames. After every frame in which the object is present, the head writes one entry and keeps the last eight:
\begin{equation}
\mathcal{M}^{\mathrm{3D}}_t=\big\{(B_\tau,\,\mathbf{a}_\tau,\,P_\tau)\big\}_{\tau\,\in\,\text{last 8 present frames}},
\end{equation}
where $B_\tau$ is the box predicted at frame $\tau$, $\mathbf{a}_\tau$ is an appearance token (the head's output for the object plus the frame tokens averaged inside its mask), and $P_\tau$ are four tokens that encode the object's visible 3D points, \ie the pixels of the mask back-projected with $D_\tau$ and expressed relative to $B_\tau$. Each entry is tagged with the time elapsed since it was written and the displacement of the object's 2D box since then, and it remains in the camera coordinates of its own frame, so that no camera poses are required.

The head reads the memory before the current frame (\cref{fig:arch}): the query $\mathbf{q}_t$ attends to the memory entries with two cross-attention layers, then to the frame tokens $F_t$ with six, and the box decoder operates on the result. Earlier views thus inform the prediction itself rather than being fused with it afterwards. Richer memory contents, a point-cloud branch or more point tokens, did not improve the results further (\cref{sec:supp_ablation,sec:supp_impl}).

\subsection{Designs for metric 3D geometry in the wild}
\label{sec:design_metric}

\noindent\textbf{(D3)~Camera- and depth-aware tokens.}
The depth network, initialized from a fine-tuned LingBot-Depth~\cite{tan2026maskeddepthmodelingspatial,huang2026wilddet3dscalingpromptable3d}, predicts $D_t$ from the image and, when available, sensor depth. The 3D head builds one token per image patch from three components: the tracker's image feature of the patch, the direction of the camera ray through the patch under $K_t$, and the logarithm of the patch's depth in $D_t$. A ray and a depth together determine the 3D position of the patch, independently of the camera, and the logarithm covers distances from centimetres to tens of metres. $F_t$ are these tokens after two self-attention layers. The depth enters through a zero-initialized layer, so that training starts from the image features, and it is detached: the 3D losses do not update the depth network, which retains its own metric-depth supervision. In training, the sensor depth is dropped or partly masked at random per clip, so that a single model handles RGB and RGB-D input.

\noindent\textbf{(D4)~Depth-anchored distance.}
An arbitrary object has no category of known size from which its distance could be inferred; the head therefore does not regress the distance directly. It regresses the size $\mathbf{s}_t$ and the rotation $R_t$ directly, but for the center it predicts the pixel $(u_t,v_t)$ at which the 3D center projects, as an offset from the center of the 2D box of the mask $M_t$, and a correction $\delta_t$ to the observed depth:
\begin{equation}
\log z_t=\log\bar z_t+\delta_t,\qquad
\mathbf{c}_t=z_t\,K_t^{-1}\,[u_t,\;v_t,\;1]^{\top},
\end{equation}
where $\bar z_t$ is the median of the depth map $D_t$ inside the mask, $z_t$ is the depth of the center, and $K_t^{-1}$ back-projects the pixel at that depth to the 3D center $\mathbf{c}_t$. The center of an object lies within half its extent of its visible surface, so this correction is small, whereas the distance itself ranges from centimetres to tens of metres. $\delta_t$ is initialized to zero, so that training starts from the observed depth, $z_t=\bar z_t$.

\subsection{Training}
\label{sec:train}

\noindent\textbf{Training stages.}
We first train the tracker on single images, treating each as a one-frame video and keeping the depth network frozen, and then the whole model on video clips of \dataset (\cref{sec:data}) with a small share of image steps; the 3D head enters at the video stage, initialised from an earlier image-trained version (\cref{sec:supp_impl}). The tracker is fine-tuned alone on SA-V beforehand, to produce the mask, 2D box and object token the head reads (\cref{sec:supp_tracker}).

\noindent\textbf{Rotation targets.}
The same 3D box can be written with several rotations: swapping which edge is called the width and which the length, or flipping an axis, changes $R_t$ and the order of $\mathbf{s}_t$ but not the box. A regression target therefore needs the naming of the axes to be normalized, and our training sources follow different conventions or, like indoor scans and pseudo-labels, none. For single images, the usual normalization~\cite{huang2026wilddet3dscalingpromptable3d} takes the upright axis as the one closest to gravity, the width as at most the length, and folds the yaw into $[0,\pi)$. In a video this normalization cannot be applied frame by frame: when an object is tipped over, another axis becomes the closest to gravity, the names switch, and the target rotation jumps although the object turned smoothly. We therefore normalize once, on the first frame of the object in a clip, and keep that naming in all later frames, so that the target turns continuously with the object, also upside down.

\noindent\textbf{Training objectives.}
We train with per-frame box losses~\cite{huang2026wilddet3dscalingpromptable3d} and add one temporal term, $\mathcal{L}_{\mathrm{rel}}$:
\begin{equation}
\mathcal{L}=\underbrace{\mathcal{L}_{\mathrm{3D}}+\mathcal{L}_{\mathrm{conf}}+\lambda\,\mathcal{L}_{\mathrm{rel}}}_{\text{3D tracking losses}}
+\underbrace{\mathcal{L}_{\mathrm{geom}}+\mathcal{L}_{\mathrm{2D}}}_{\text{auxiliary losses}} .
\end{equation}
A box is encoded as a vector $\mathbf{p}_t$ (projected center, log depth, log size and 6D rotation), and $\mathcal{L}_{\mathrm{3D}}$ is the L1 distance between $\mathbf{p}_t$ and its ground truth $\mathbf{p}_t^{\star}$ on every annotated frame; the other terms train the box quality score, the depth network, and the tracker's mask and presence (all terms, their targets and weights in \cref{sec:supp_impl}, \cref{tab:supp_loss}).
$\mathcal{L}_{\mathrm{3D}}$ scores every frame independently. The relative-motion loss applies the same distance to the motion of the box:
\begin{equation}
\mathcal{L}_{\mathrm{rel}}=\frac{1}{N'}\sum_{k\in\{1,2,4\}}\sum_{t}\big\lVert\Delta^{k}\mathbf{p}_t-\Delta^{k}\mathbf{p}_t^{\star}\big\rVert_1 ,
\end{equation}
where $\Delta^{k}\mathbf{p}_t$ is the motion of the box (center, depth and rotation) from frame $t{-}k$ to frame $t$ and $N'$ is the number of frame pairs. A constant error in the box is not penalized by this term, only a motion that differs from the object's.

%% file: sec_arxiv/4_data.tex
\begin{figure*}[t]
  \centering
  \includegraphics[width=\linewidth]{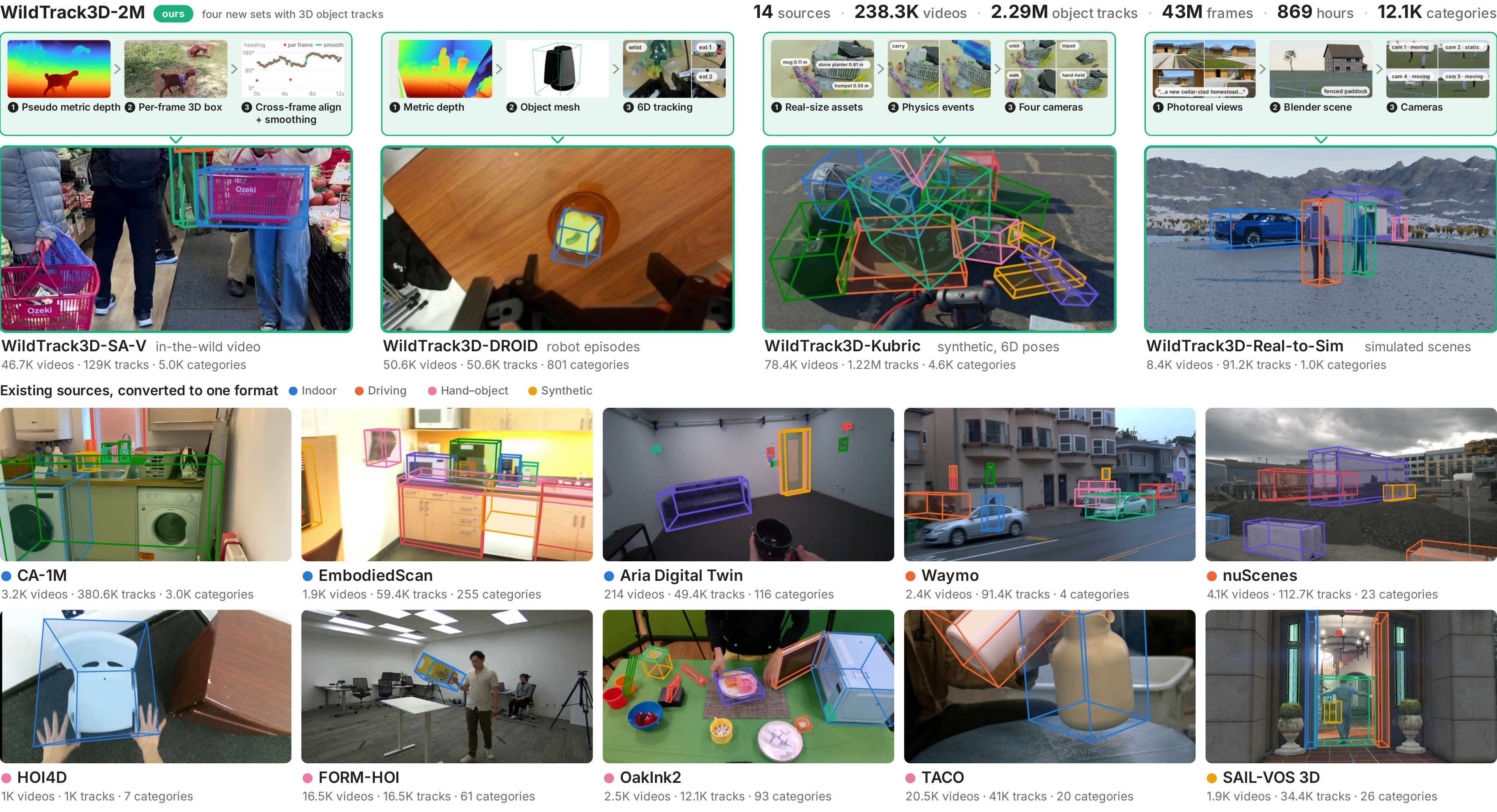}
  \caption{\textbf{\dataset.} One training frame with its 3D boxes from each of the fourteen sources, with its number of videos, object tracks and categories. Top: the four sets we build, each with three steps of its pipeline (actual intermediate outputs) above its final labels; bottom: existing sources converted to one format. Details in \cref{sec:supp_data}. %\jr{highlight the numbers on the top right. }
  }
  \label{fig:data}
\end{figure*}
\begin{figure*}[t]
  \centering
  \includegraphics[width=\linewidth]{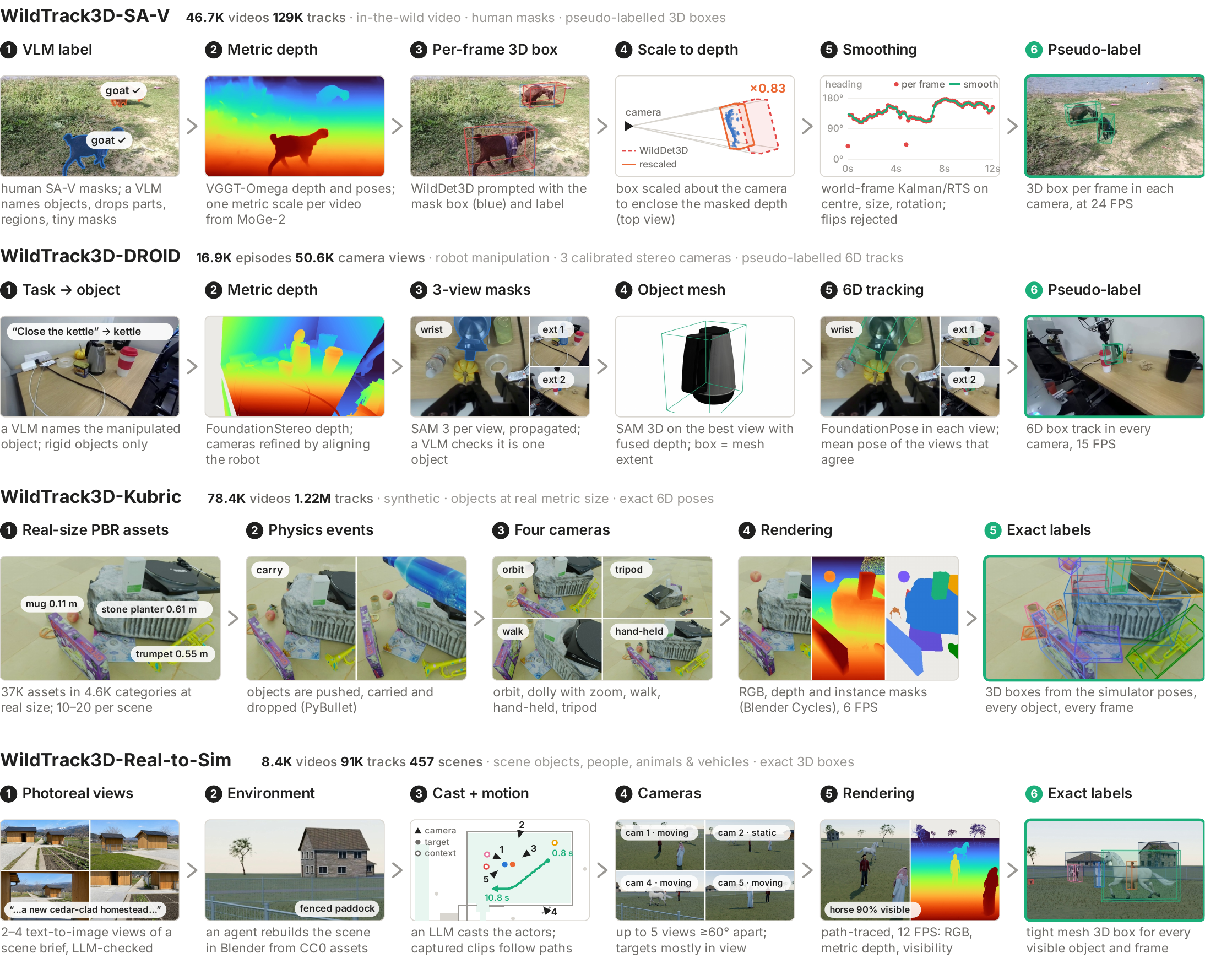}
  \caption{\textbf{All steps of the four pipelines} of \cref{fig:data}, with the actual intermediate outputs of one example each.}
  \label{fig:pipelines_full}
\end{figure*}
\section{\dataset}
\label{sec:data}

Training in-the-wild 3D trackers requires videos with object identities and 3D boxes that are consistent over time. Existing video datasets with 3D object tracks fall short in three ways.
\textbf{(1)~Limited scenes and objects:} driving datasets~\cite{sun2020scalabilityperceptionautonomousdriving,caesar2020nuscenesmultimodaldatasetautonomous} contain road scenes with 4--23 categories, hand--object datasets~\cite{liu2024hoi4d4degocentricdataset,formhoi,zhan2024oakink2datasetbimanualhandsobject,liu2024tacobenchmarkinggeneralizablebimanual} tabletop scenes with 7--93 categories, and indoor scans~\cite{lazarow2024cubifyanythingscalingindoor,wang2023embodiedscanholisticmultimodal3d} rooms in which no object moves; moving objects come from at most 116 categories.
\textbf{(2)~Few highly dynamic cases:} objects that are turned over, carried or dropped are rare outside hand--object data, and cars only turn about the vertical axis.
\textbf{(3)~Limited cameras:} most data are recorded with a fixed camera configuration: each dataset has one device, with the same intrinsics, field of view, camera height and kind of trajectory in every video (a forward-driving vehicle rig, a head-mounted or scanning device, or static laboratory cameras), without the shake and zoom of hand-held video.

We therefore build four new sets aimed at these gaps (\cref{fig:data}, top; all steps in \cref{fig:pipelines_full}) and combine them with ten existing datasets, converted to one format, into \textbf{\dataset}: \textbf{238K videos and 2.29M object tracks} from fourteen sources (\cref{fig:data}; a video is one camera view, and 13\% of the tracks are moving objects; statistics in \cref{tab:data}). Evaluation videos and held-out object instances are excluded from training. We summarise each set below; every pipeline step, its settings and the label-quality checks are detailed in \cref{sec:supp_data}.

\textbf{\model-SA-V: diverse scenes, objects and cameras} (gaps 1, 3).
SA-V~\cite{ravi2024sam2segmentimages} has 51K hand-held videos with human-verified object masks but no 3D annotation.
We lift the masks to 3D: VGGT-Omega~\cite{wang2026vggtomega} and WildMoGe~\cite{xiangli2026honeyishrunkarc} give metric depth and camera poses, WildDet3D~\cite{huang2026wilddet3dscalingpromptable3d} predicts a box on every annotated frame, and the boxes are rescaled to the depth inside the mask and smoothed over time, yielding \textbf{46.7K videos and 129K pseudo-labeled 3D tracks} of 5.0K categories.

\textbf{\model-DROID: manipulated objects} (gap 2).
DROID~\cite{khazatsky2025droidlargescaleinthewildrobot} has 95.7K robot episodes (including those marked unsuccessful) from three stereo cameras, without object annotation.
We segment the manipulated object with SAM\,3~\cite{carion2026sam3segmentconcepts}, reconstruct it with SAM\,3D~\cite{sam3dteam2026sam3d3dfyimages} and track it in 6D across views with FoundationPose~\cite{wen2024foundationposeunified6dpose}, yielding \textbf{16.9K episodes} with multi-view 3D tracks.

\textbf{\model-Kubric and -Real-to-Sim: exact labels for hard cases} (gaps 1--3).
Pseudo-labels are least reliable under fast motion, occlusion and unusual viewpoints, so we render such cases.
In Kubric~\cite{greff2022kubricscalabledatasetgenerator}, 37K textured models at their real size are pushed, carried or dropped under physics and recorded by four moving cameras (\textbf{78.4K videos, 1.22M tracks}).
For complete environments, a coding agent rebuilds generated reference images as Blender scenes, in which people, animals and vehicles are animated with captured motion (\textbf{8.4K videos, 91K tracks}).
Both pseudo-label pipelines are checked against human 3D boxes in \cref{sec:exp_ablation} (\cref{tab:label_quality}).

%% file: sec_arxiv/5_experiments.tex
\section{Experiments}
\label{sec:experiments}

Our experiments answer three questions.
(1)~Can \model track arbitrary prompted objects in metric 3D across domains, and how far is it ahead of what existing components can do (\cref{sec:exp_main})?
(2)~How does one general model, trained on all types of data, compare with state-of-the-art models built for a single domain (\cref{sec:exp_closed})?
(3)~Which designs of the model and which parts of \dataset matter (\cref{sec:exp_ablation})?

\input{tables_arxiv/main_results}

\input{tables_arxiv/closed_vocab_full}
\input{tables/ablation}

\begin{figure*}[t]
\centering
\includegraphics[width=\textwidth]{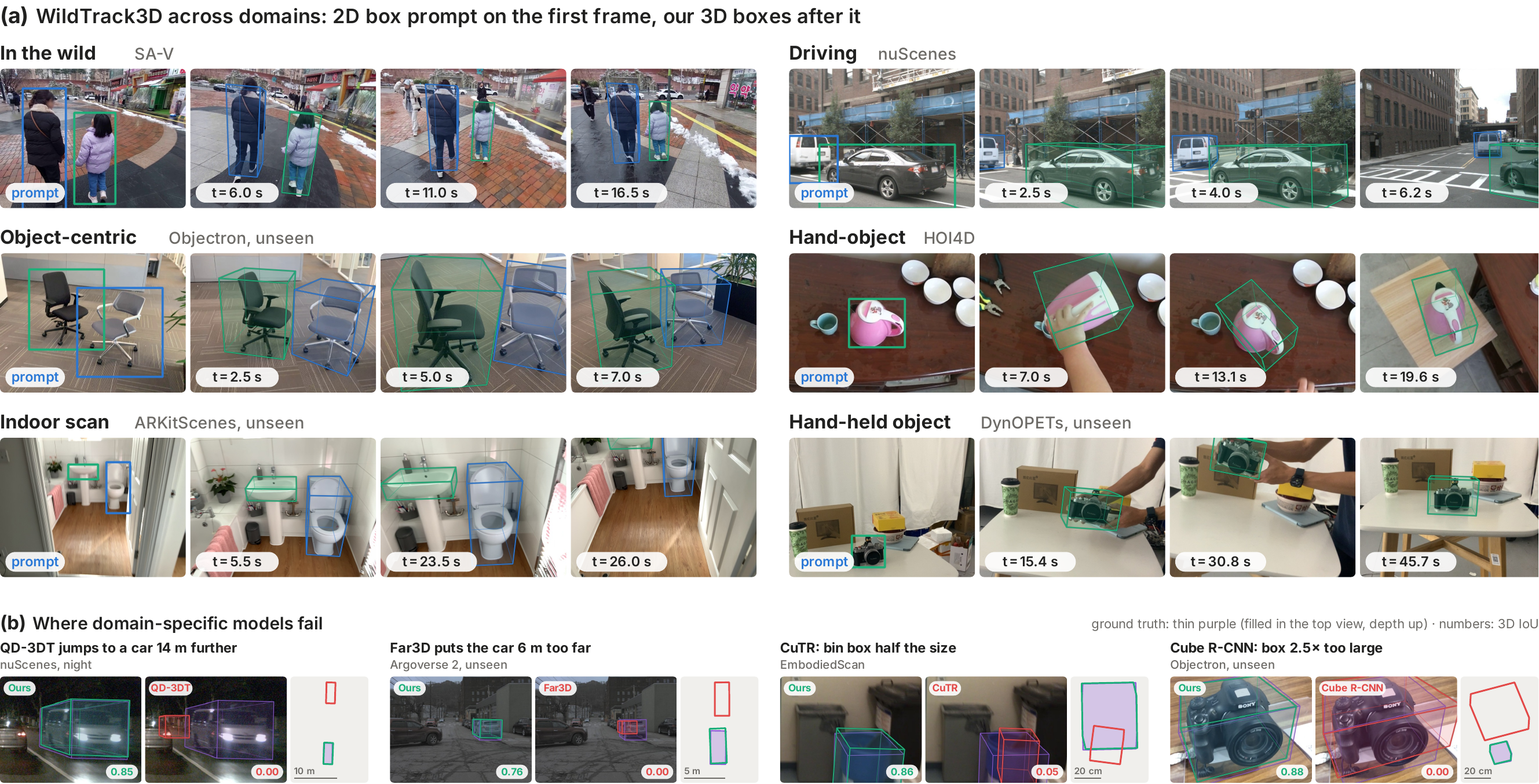}
\caption{\textbf{Qualitative results} (RGB input). \textbf{(a)}~\model on six domains: the 2D box prompts on the first frame, then our 3D boxes at later times, one colour per object. \textbf{(b)}~Frames where a model built for one domain fails and \model does not (ground truth in purple, numbers are the 3D IoU).}
\label{fig:qualitative_main}\label{fig:qualitative_full}
\end{figure*}
\begin{figure*}[p]
\centering
\includegraphics[width=0.92\textwidth]{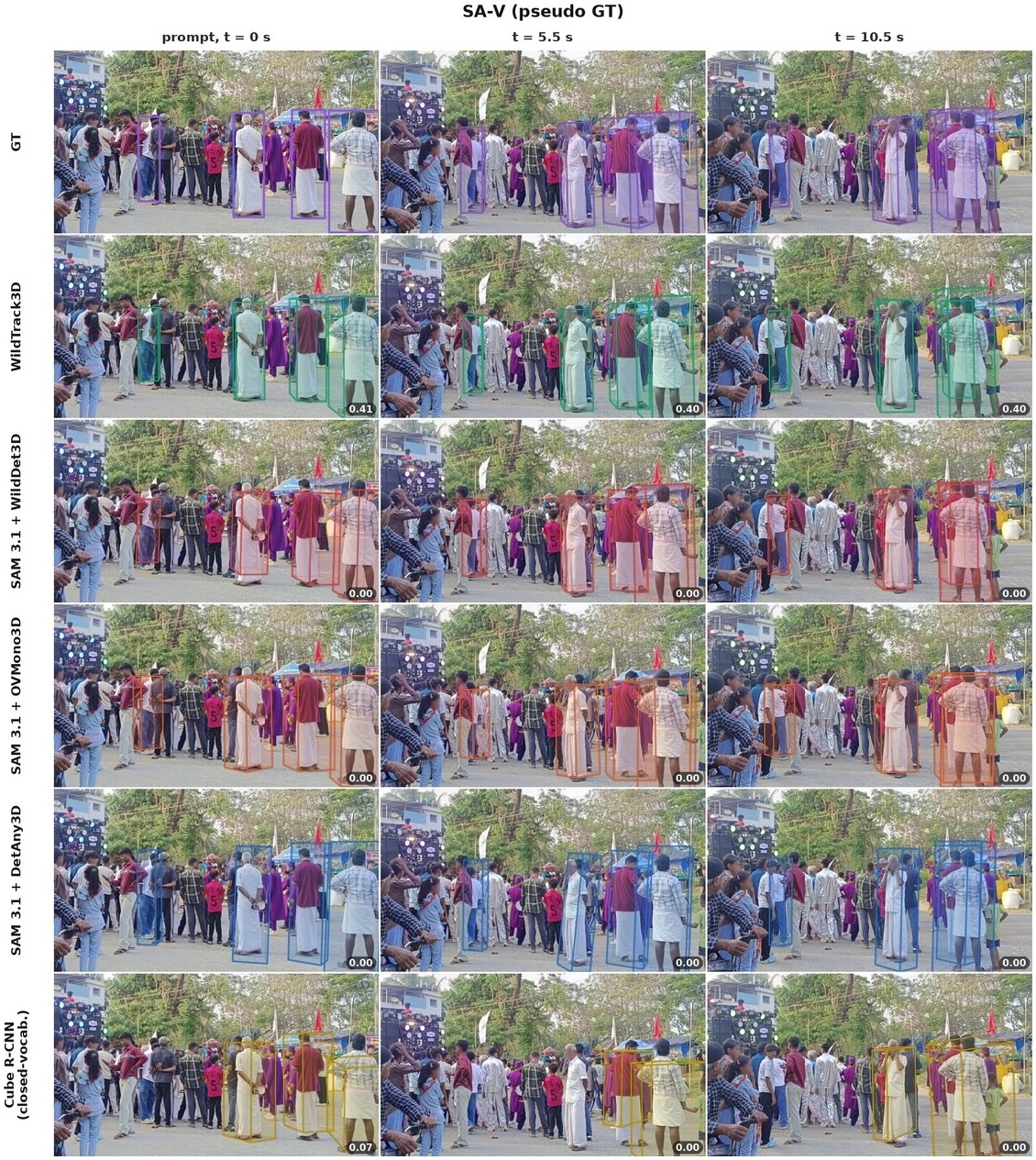}
\caption{\textbf{Comparison with all baselines (RGB input)}, (a) SA-V with our pseudo ground truth; (b) nuScenes, (c) Objectron and (d) HOI4D follow on the next pages. Each block is one video; columns are frames over time (seconds since the prompt, each frame cropped around the tracked objects), rows are the ground truth and the methods. The first GT cell shows the 2D box prompts given on the first frame; the number in each cell is the mean 3D IoU with the ground truth over the tracked objects (a missing box counts as 0). The open-vocabulary baselines lift the same SAM\,3.1 2D track per frame with WildDet3D, OVMono3D-LIFT (MoGe-2 depth) or DetAny3D; the closed-vocabulary Cube R-CNN~\cite{brazil2023omni3dlargebenchmarkmodel} (Omni3D categories) takes the per-frame detection matched to that track. On SA-V the per-frame detectors place the people at the wrong depth; on nuScenes they latch onto the truck passing next to the camera once the prompted cars are small; on Objectron their 2D track loses both chairs after the prompt frame, while \model keeps tracking them; on HOI4D they miss the small hand-held object as it moves.}
\label{fig:supp_qualitative}
\end{figure*}
\begin{figure*}[p]
\ContinuedFloat
\centering
\includegraphics[width=0.92\textwidth]{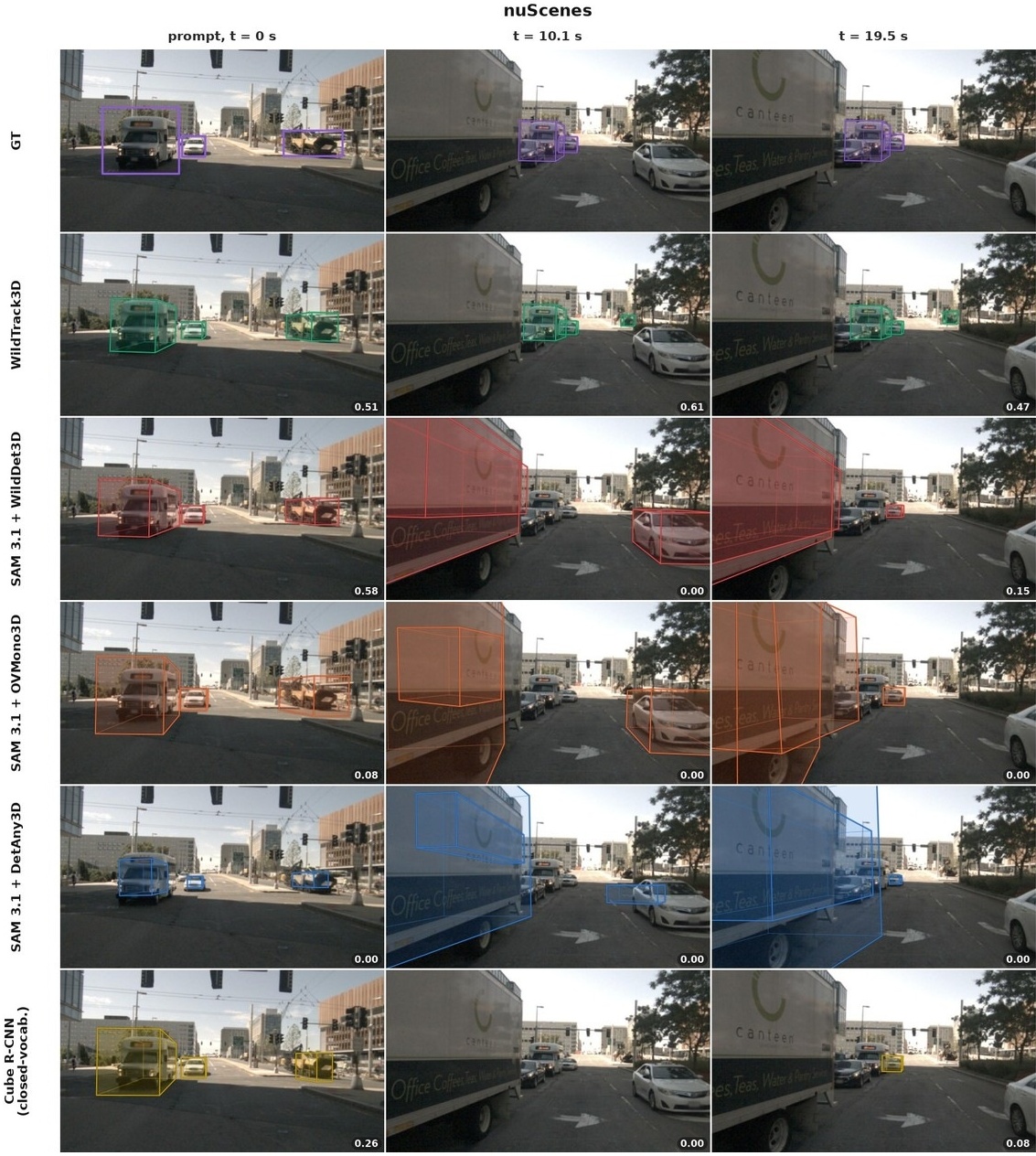}
\caption{\textbf{Comparison with all baselines (continued)}, (b) nuScenes: once the prompted cars are small, the per-frame detectors latch onto the truck passing next to the camera, while \model stays on the cars.}
\end{figure*}
\begin{figure*}[p]
\ContinuedFloat
\centering
\includegraphics[width=0.92\textwidth,height=0.86\textheight,keepaspectratio]{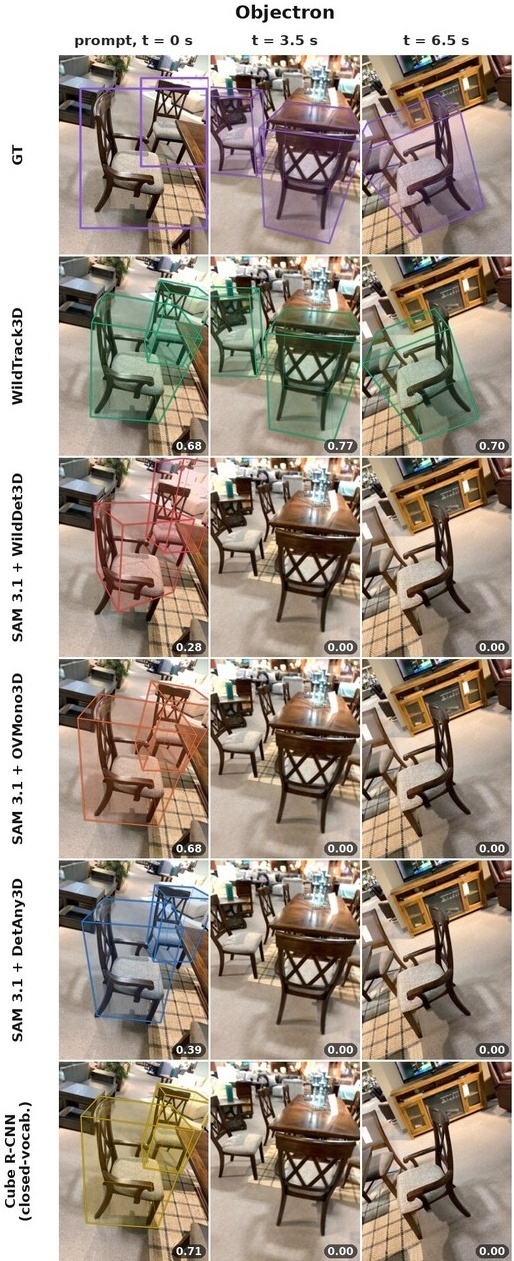}
\caption{\textbf{Comparison with all baselines (continued)}, (c) Objectron: the 2D track of the baselines loses both chairs after the prompt frame, while \model keeps tracking them.}
\end{figure*}

\begin{figure*}[p]
\ContinuedFloat
\centering
\includegraphics[width=0.92\textwidth]{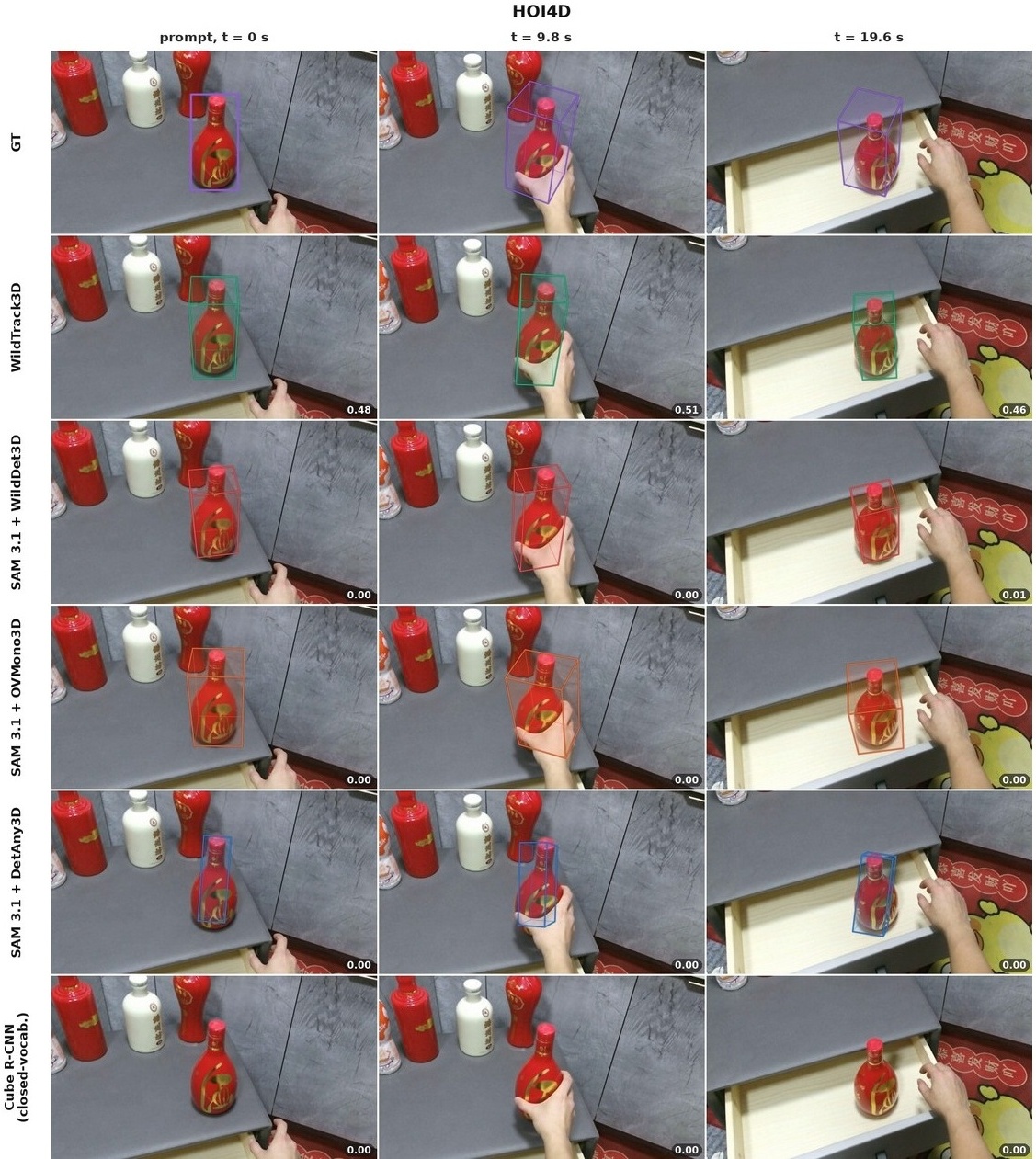}
\caption{\textbf{Comparison with all baselines (continued)}, (d) HOI4D: the per-frame detectors miss the small hand-held bottle as it moves, while \model keeps tracking it.}
\end{figure*}

\paragraph{Benchmarks.}
We evaluate on held-out videos of eight datasets whose training split is part of \dataset (\emph{seen}) and on four datasets of which no video is used in training (\emph{unseen}: Objectron~\cite{ahmadyan2020objectronlargescaledataset}, ARKitScenes~\cite{baruch2022arkitscenesdiverserealworlddataset}, Argoverse~2~\cite{wilson2023argoverse2generationdatasets}, DynOPETs~\cite{meng2025dynopetsversatilebenchmarkdynamic}).
SA-V has pseudo ground truth and is reported separately; splits and overlaps with the training data are detailed in \cref{sec:supp_eval}.

\paragraph{Metric.}
Each object is prompted with its 2D box on its first annotated frame and scored on every later one.
3D AUC is the fraction of frames whose predicted box reaches a 3D IoU of $\tau$ with the ground truth, averaged over $\tau\in\{0.05,0.10,\dots,0.50\}$ and then over tracks and datasets; a missing box counts as a failure.
Temporal consistency is measured on the same 2\,FPS grid: the rotation-rate error (predicted vs.\ ground-truth frame-to-frame rotation, deg/s), the share of flipped frame pairs (above $45^\circ$) and the jitter of the box center (\cref{sec:supp_eval}).

\paragraph{Baselines.}
No existing method takes a 2D box prompt and tracks that object in metric 3D from monocular video, so we compare with two-stage pipelines built from released models.
Each first tracks the prompted object in 2D with SAM\,3.1~\cite{carion2026sam3segmentconcepts} and then estimates its 3D box in every frame independently, in one of two ways: an open-vocabulary 3D detector is given the tracked 2D box (WildDet3D~\cite{huang2026wilddet3dscalingpromptable3d}, DetAny3D~\cite{zhang2025detect3dwild}, 3D-MOOD~\cite{yang20253dmoodlifting2d3d}, OVMono3D~\cite{yao2025openvocabularymonocular3d}), or the tracked mask is back-projected with the depth map and a box is fitted to its points (\emph{depth lifting}).

\subsection{Promptable 3D tracking}
\label{sec:exp_main}

\paragraph{\model tracks prompted objects in 3D far better than any combination of existing components.}
With depth it reaches a mean 3D AUC of 37.4 on the seen and 49.0 on the unseen datasets, against 15.2 and 28.0 for SAM\,3.1 with per-frame WildDet3D, and it is better on every dataset (\cref{tab:main}).
From RGB alone the margin holds (25.4 and 31.3 against 10.9 and 25.5).

\paragraph{Per-frame 3D detection does not give consistent tracks.}
Single-image detectors misjudge the distance, size and orientation of small, truncated or unusually viewed objects, differently in every frame (\cref{fig:qualitative_main,fig:supp_qualitative}).
The other open-vocabulary detectors are weaker still (\cref{sec:supp_results}).\looseness=-1

\paragraph{Depth lifting works only with dense depth on close objects.}
Fitting a box to the masked sensor depth is the strongest baseline (26.6 and 30.5) and is close to \model on close-range DynOPETs (81.7 vs.\ 85.7), but fails with sparse depth or one-sided views, \eg nuScenes (4.2 vs.\ 39.1), and drops to 13.0 and 13.4 with monocular depth. Every method is low on Argoverse~2, where most objects are distant.
\subsection{Comparison with state-of-the-art domain-specific models}
\label{sec:exp_closed}

\paragraph{One general model matches or beats models specialized for a single domain.}
Every domain has its own state-of-the-art models, trained on that domain alone for its fixed classes and sensor setup. \model is one general model, trained jointly on all these types of data (\cref{sec:data}), and we evaluate the same weights in every domain against the strongest released specialist, on the objects that specialist covers (\cref{tab:closed_vocab}, examples in \cref{fig:qualitative_main}b).
\model from one nuScenes camera (37.0) is about twice as accurate as monocular 3D trackers (QD-3DT~\cite{hu2021monocularquasidense3dobject} 20.0), and with LiDAR depth (45.7) above multi-camera trackers (Sparse4D\,v3~\cite{lin2023sparse4dv3advancingendtoend} 44.4).
It is twice as accurate as CuTR on indoor scans (32.1 vs.\ 15.9) and as Cube R-CNN~\cite{brazil2023omni3dlargebenchmarkmodel} on Objectron and ARKitScenes (46.6 vs.\ 21.7), both trained on these domains, and, with LiDAR depth, above Far3D~\cite{jiang2023far3dexpandinghorizonsurroundview} on Argoverse~2 (12.0 vs.\ 11.6), which uses seven cameras and was trained on it.
Only RGB-D category-level pose estimators that register depth points per frame are more accurate at close range (F2G-Pose~\cite{zhang2026f2gposegeometryawarefoundationfeature} 95.7 vs.\ 85.8): they need depth and a known category and are trained on SOPE~\cite{zhang2024omni6dposebenchmarkmodeluniversal}, a synthetic dataset for category-level pose that \model does not use.

\paragraph{Its tracks are steadier than per-frame detection and pose estimation.}
Per-frame estimates change from frame to frame even when they are accurate: F2G-Pose has a rotation-rate error of 25.6\,deg/s and flips its orientation on 3.7\% of the frame pairs, against 14.3\,deg/s and 0.4\% for \model, and the per-frame detectors are less steady still (Cube R-CNN 59.5 and CuTR 62.6 against 16\,deg/s). Only on the driving datasets, where cars turn slowly about one axis, are the specialists steadier (2.0--3.8 against 5.9\,deg/s on nuScenes).\looseness=-1

\subsection{Ablations}
\label{sec:exp_ablation}
Ablations use a short schedule (about 1/8 of the final model) on a fixed benchmark subset; the design ablations exclude \model-Real-to-Sim (third row of \cref{tab:data_ablation}).

\paragraph{Designs for metric 3D geometry: the depth anchor matters most.}
Regressing the distance directly, instead of a correction to the median depth inside the mask (D4), lowers the 3D AUC from 30.3 to 24.6 (seen) and from 43.5 to 36.4 (unseen) (\cref{tab:ablation}); an anchor from the 2D box instead of the mask loses 2.4 points (seen), as the box includes background depth.
Without depth in the tokens and the query (D3), the rotation is less steady (20.9 to 24.8\,deg/s).

\paragraph{Designs for 3D temporal consistency: the 3D memory keeps the orientation consistent.}
The 3D memory (D2) improves consistency more than per-frame accuracy. Trained without it, the model has a higher rotation-rate error (25.3 against 20.9\,deg/s).
In the final model, switching the memory read off at inference doubles the rotation-rate error (12.7 to 25.7\,deg/s), and more than doubles the flip rate (2.1\% to 5.9\%; \cref{tab:ablation}, bottom).
Our 2D tracker alone explains little of the gain (\cref{tab:tracker_source}): its tracks raise per-frame WildDet3D from 19.9 to 22.2.

\input{tables/data_ablation}

\input{tables/label_quality}

\paragraph{Our new data drives generalisation to unseen datasets.}
With every kept source seeing the same number of clips (\cref{tab:data_ablation}), our four sets raise the 3D AUC from 27.7 to 30.2 (seen) and 37.1 to 44.5 (unseen).
The pseudo-labelled real videos give most of the unseen gain (\eg DynOPETs 49.1 to 71.6), and the synthetic videos most of the seen gain on top of them (\eg HOI4D 70.9 to 77.6).

\paragraph{Each stage of our pseudo-label generation pipelines improves the labels.}
Run on videos with human 3D boxes (\cref{tab:label_quality}), the SA-V pipeline raises per-frame WildDet3D from 30.5 to 80.1 by scaling each box to the depth inside the mask and aligning the boxes across frames, against 63.1 for a box fitted to the masked depth points on each frame; on HO-Cap~\cite{wang2025hocapcapturedataset3d}, the DROID pipeline, which registers and tracks a reconstructed mesh, raises this baseline from 42.1 to 73.4, as single-view points cover only the visible surface.

%% file: tables_arxiv/main_results.tex
\begin{table*}[t]
\centering
\footnotesize
\setlength{\tabcolsep}{2.5pt}
\begin{tabular*}{\textwidth}{@{\extracolsep{\fill}}l|cccccccc|c}
\toprule
\multicolumn{10}{l}{\textbf{(a)} Seen datasets, held-out videos} \\
\midrule
Method & SA-V$^\dagger$ & HOI4D & CA-1M & EmbScan & ADT & SAIL-VOS & nuScenes & Waymo & Mean \\
\midrule
\multicolumn{10}{l}{\textit{RGB input}} \\
3D-MOOD & 1.7 & 9.1 & 1.2 & 2.3 & 0.4 & 3.2 & 14.1 & 2.5 & 4.7 \\
DetAny3D & 4.8 & 5.2 & 5.5 & 7.3 & 0.0 & 3.3 & 15.1 & 2.2 & 5.5 \\
WildDet3D & 9.4 & 24.8 & 6.8 & 7.1 & 1.1 & 4.1 & 18.4 & 13.8 & 10.9 \\
OVMono3D (MoGe-2) & 6.1 & 4.3 & 5.5 & 7.0 & 0.2 & 3.8 & 16.7 & 7.6 & 6.5 \\
MoGe-2 lifting & 9.8 & 38.1 & 8.4 & 7.8 & 4.5 & 7.1 & 14.7 & 10.3 & 13.0 \\
\rowcolor{oursbg} \model (ours) & \textbf{19.4} & \textbf{62.5} & \textbf{12.8} & \textbf{22.7} & \textbf{10.2} & \textbf{16.4} & \textbf{30.1} & \textbf{22.9} & \textbf{25.4} \\
\midrule
\multicolumn{10}{l}{\textit{RGB-D input}} \\
WildDet3D & 14.0 & 37.6 & 9.5 & 10.9 & 4.4 & 10.5 & 19.9 & 14.0 & 15.2 \\
OVMono3D$^\ddagger$ & 6.0 & 3.8 & 4.1 & 6.6 & 0.2 & 4.9 & 16.6 & 5.6 & 6.0 \\
depth lifting$^\ddagger$ & 26.5 & 74.8 & 18.5 & 14.3 & \textbf{19.5} & 30.6 & 4.2 & 24.3 & 26.6 \\
\rowcolor{oursbg} \model (ours) & \textbf{48.4} & \textbf{85.9} & \textbf{24.1} & \textbf{35.2} & 17.0 & \textbf{33.2} & \textbf{39.1} & \textbf{27.4} & \textbf{37.4} \\
\bottomrule
\end{tabular*}

\vspace{6pt}
\begin{tabular*}{\textwidth}{@{\extracolsep{\fill}}l|cccc|c|c}
\toprule
\multicolumn{7}{l}{\textbf{(b)} Datasets unseen in video training, and all datasets} \\
\midrule
Method & Objectron & ARKitScenes & Argoverse 2 & DynOPETs & Mean & All (a+b) \\
\midrule
\multicolumn{7}{l}{\textit{RGB input}} \\
3D-MOOD & 47.9 & 9.1 & 4.8 & 10.7 & 18.1 & 9.6 \\
DetAny3D & 52.3 & 15.1 & 3.1 & 20.9 & 22.8 & 11.8 \\
WildDet3D & 54.4 & 17.3 & 8.7 & 21.4 & 25.5 & 16.2 \\
OVMono3D (MoGe-2) & 57.0 & 19.2 & 4.5 & 16.4 & 24.3 & 12.9 \\
MoGe-2 lifting & 16.0 & 12.4 & 5.6 & 19.5 & 13.4 & 13.1 \\
\rowcolor{oursbg} \model (ours) & \textbf{61.3} & \textbf{31.8} & \textbf{8.8} & \textbf{23.4} & \textbf{31.3} & \textbf{27.5} \\
\midrule
\multicolumn{7}{l}{\textit{RGB-D input}} \\
WildDet3D & 54.4 & 20.7 & 8.6 & 28.3 & 28.0 & 19.9 \\
OVMono3D$^\ddagger$ & 57.0 & 18.8 & 7.7 & 16.6 & 25.0 & 12.9 \\
depth lifting$^\ddagger$ & 16.0 & 13.8 & 10.4 & 81.7 & 30.5 & 28.0 \\
\rowcolor{oursbg} \model (ours) & \textbf{61.3} & \textbf{37.0} & \textbf{12.0} & \textbf{85.7} & \textbf{49.0} & \textbf{41.6} \\
\bottomrule
\end{tabular*}
\caption{\textbf{Promptable 3D tracking} (3D AUC). \model has the best mean on seen and unseen datasets from RGB and with depth: over all datasets it reaches 41.6 with depth, against 19.9 for SAM\,3.1 with per-frame WildDet3D and 28.0 for depth lifting. Bold: best per input group. Each baseline lifts the 2D track of the released SAM\,3.1 tracker to 3D on every frame, with the named 3D detector or with the depth inside the mask (effect of our tracker in \cref{tab:tracker_source}); $^\dagger$pseudo ground truth (official SA-V test split), not averaged; $^\ddagger$MoGe-2 depth where there is no dense depth (\cref{sec:supp_eval}).}
\label{tab:main}
\end{table*}

%% file: tables_arxiv/closed_vocab_full.tex
\begin{table*}[t]
\centering
\footnotesize
\setlength{\tabcolsep}{6pt}
\begin{tabular}{ll|c|cc}
\toprule
Method & Input & 3D AUC$\uparrow$ & Rot.$\downarrow$ & Flip$\downarrow$ \\
\midrule
\multicolumn{5}{l}{\textit{nuScenes, 7 tracking classes}} \\
MonoDIS + AB3DMOT & 1 camera & 8.6 & 6.1 & 2.4 \\
QD-3DT & 1 camera & 20.0 & 3.8 & 0.2 \\
MoMA-M3T & 1 camera & 17.7 & 4.5 & 0.8 \\
SAM\,3.1 + WildDet3D & 1 camera & 23.5 & 14.9 & 10.6 \\
SAM\,3.1 + WildDet3D & 1 camera + LiDAR depth & 25.7 & 15.2 & 10.9 \\
\textcolor{gray}{CC-3DT (R101 detector)} & \textcolor{gray}{6 cameras} & \textcolor{gray}{36.4} & \textcolor{gray}{4.7} & \textcolor{gray}{0.5} \\
\textcolor{gray}{CC-3DT (BEVFormer detector)} & \textcolor{gray}{6 cameras} & \textcolor{gray}{40.9} & \textcolor{gray}{3.2} & \textcolor{gray}{0.3} \\
\textcolor{gray}{PF-Track} & \textcolor{gray}{6 cameras} & \textcolor{gray}{41.3} & \textcolor{gray}{3.0} & \textcolor{gray}{0.2} \\
\textcolor{gray}{Sparse4Dv3} & \textcolor{gray}{6 cameras} & \textcolor{gray}{44.4} & \textcolor{gray}{2.0} & \textcolor{gray}{0.2} \\
\cmidrule(l{6pt}r{6pt}){1-5}
\rowcolor{oursbg} \model (ours) & 1 camera & 37.0 & 5.9 & 0.8 \\
\rowcolor{oursbg} \model (ours) & 1 camera + LiDAR depth & 45.7 & 5.9 & 0.8 \\
\midrule
\multicolumn{5}{l}{\textit{Argoverse 2, all 26 classes}} \\
SAM\,3.1 + WildDet3D (zero-shot) & 1 camera & 8.7 & 10.0 & 10.4 \\
SAM\,3.1 + WildDet3D (zero-shot) & 1 camera + LiDAR depth & 8.6 & 9.2 & 10.2 \\
\textcolor{gray}{Far3D (detector)} & \textcolor{gray}{7 cameras} & \textcolor{gray}{11.6} & \textcolor{gray}{2.1} & \textcolor{gray}{1.9} \\
\cmidrule(l{6pt}r{6pt}){1-5}
\rowcolor{oursbg} \model (ours, zero-shot) & 1 camera & 8.8 & 2.9 & 1.2 \\
\rowcolor{oursbg} \model (ours, zero-shot) & 1 camera + LiDAR depth & 12.0 & 2.9 & 1.2 \\
\midrule
\multicolumn{5}{l}{\textit{Omni3D domains (Objectron, ARKitScenes), all objects}} \\
Cube R-CNN (detector) & RGB & 21.7 & 59.5 & 19.1 \\
SAM\,3.1 + WildDet3D & RGB & 35.9 & 45.8 & 13.2 \\
\cmidrule(l{6pt}r{6pt}){1-5}
\rowcolor{oursbg} \model (ours) & RGB & 46.6 & 16.2 & 2.8 \\
\midrule
\multicolumn{5}{l}{\textit{Indoor scans (CA-1M, EmbodiedScan, ARKitScenes), all objects}} \\
CuTR & RGB & 8.9 & 68.6 & 18.6 \\
SAM\,3.1 + WildDet3D & RGB & 10.4 & 81.4 & 20.6 \\
CuTR & RGB-D & 15.9 & 62.6 & 17.9 \\
SAM\,3.1 + WildDet3D & RGB-D & 13.7 & 81.5 & 20.7 \\
\cmidrule(l{6pt}r{6pt}){1-5}
\rowcolor{oursbg} \model (ours) & RGB & 22.4 & 16.3 & 3.6 \\
\rowcolor{oursbg} \model (ours) & RGB-D & 32.1 & 16.4 & 3.5 \\
\midrule
\multicolumn{5}{l}{\textit{Hand--object (HOI4D, DynOPETs), all objects}} \\
SAM\,3.1 + WildDet3D & RGB & 23.1 & 58.1 & 11.5 \\
GenPose++ (category-level 6D, SOPE-trained) & RGB-D & 91.6 & 59.8 & 10.5 \\
F2G-Pose (category-level 6D, SOPE-trained) & RGB-D & 95.7 & 25.6 & 3.7 \\
SAM\,3.1 + WildDet3D & RGB-D & 32.9 & 58.2 & 11.8 \\
\cmidrule(l{6pt}r{6pt}){1-5}
\rowcolor{oursbg} \model (ours, no SOPE) & RGB & 42.9 & 14.2 & 0.4 \\
\rowcolor{oursbg} \model (ours, no SOPE) & RGB-D & 85.8 & 14.3 & 0.4 \\
\bottomrule
\end{tabular}
\caption{\textbf{Comparison with state-of-the-art domain-specific models} (on the objects each model covers). \model is the best single-camera method in every block except close-range RGB-D pose estimation (F2G-Pose). Gray rows use all cameras of the vehicle. Protocol in \cref{sec:supp_external}. Rot.: rotation-rate error (deg/s); Flip: flipped frame pairs (\%); both on each model's own tracks (\cref{sec:supp_eval}). Zero-shot: no Argoverse~2 data in training. SOPE: the synthetic category-level pose data of Omni6DPose, the only training data of the pose estimators; \model does not use it (it is trained on HOI4D, not on DynOPETs).}
\label{tab:closed_vocab}\label{tab:supp_closed_vocab}
\end{table*}

%% file: tables/ablation.tex
\begin{table}[t]
\centering
\footnotesize
\setlength{\tabcolsep}{3.5pt}
\resizebox{\linewidth}{!}{%
\begin{tabular}{l|cc|c|ccc}
\toprule
 & \multicolumn{3}{c|}{3D AUC$\uparrow$} & \multicolumn{3}{c}{Temporal error$\downarrow$} \\
Variant & Seen & Unseen & SA-V$^\dagger$ & Rot. & Flip & Jitter \\
\midrule
\rowcolor{oursbg} \model & \textbf{30.3} & 43.5 & 38.6 & \textbf{20.9} & \textbf{4.5} & 3.12 \\
\midrule
\multicolumn{7}{l}{\textit{Designs for 3D temporal consistency}} \\
\quad (D2) w/o 3D memory & 29.6 & \textbf{45.3} & \textbf{39.3} & 25.3 & 5.8 & 3.18 \\
\midrule
\multicolumn{7}{l}{\textit{Designs for metric 3D geometry}} \\
\quad (D3) w/o depth in the tokens and the query & 29.3 & 41.9 & 39.0 & 24.8 & 5.5 & 3.14 \\
\quad (D4) w/o depth anchor & 24.6 & 36.4 & 21.9 & 24.5 & 5.2 & \textbf{2.96} \\
\quad (D4) depth anchor from the box, not the mask & 27.9 & 43.0 & 33.9 & 21.4 & 5.0 & 3.92 \\
\quad w/o mask conditioning & 28.9 & 43.2 & 37.8 & 22.4 & 5.2 & 2.99 \\
\midrule
\multicolumn{7}{l}{\textit{Final model (full schedule)}} \\
\rowcolor{oursbg} \model & \textbf{36.5} & \textbf{49.1} & \textbf{48.4} & \textbf{12.7} & \textbf{2.1} & \textbf{2.55} \\
\quad (D2) 3D memory off at inference & 34.5 & 48.4 & 45.7 & 25.7 & 5.9 & 3.04 \\
\bottomrule
\end{tabular}}
\caption{\textbf{Ablations of the designs of \cref{sec:method}} (3D AUC and temporal errors). Top: one design removed or replaced, short schedule; bottom: the final model with the memory read switched off. The depth anchor matters most for accuracy; the 3D memory lowers the rotation-rate error and the flips. All rows use the benchmark subset of the ablations, so the final model differs from \cref{tab:main}. $^\dagger$pseudo ground truth, not averaged. Metrics in \cref{sec:supp_eval}, setup in \cref{sec:supp_results}.}
\label{tab:ablation}
\end{table}

%% file: tables/data_ablation.tex
\begin{table}[t]
\centering
\footnotesize
\setlength{\tabcolsep}{3.5pt}
\begin{tabular}{ccc|cc|c}
\toprule
 \multicolumn{3}{c|}{+ our datasets (\model-)} & \multicolumn{3}{c}{3D AUC$\uparrow$} \\
\makecell{SA-V\\+DROID} & Kubric & \makecell{Real-\\to-Sim} & Seen & Unseen & SA-V$^\dagger$ \\
\midrule
 &  &  & 27.7 & 37.1 & 29.9 \\
$\checkmark$ &  &  & 28.7 & 42.5 & 37.7 \\
$\checkmark$ & $\checkmark$ &  & \textbf{30.3} & 43.5 & 38.6 \\
\rowcolor{oursbg}$\checkmark$ & $\checkmark$ & $\checkmark$ & 30.2 & \textbf{44.5} & \textbf{39.8} \\
\bottomrule
\end{tabular}
\caption{\textbf{Training-data ablation} (3D AUC; short schedule). Added to the public sources, our pseudo-labelled real videos give most of the gain on unseen datasets (37.1 to 42.5), and all four sets together reach 44.5. $^\dagger$pseudo ground truth, not averaged. Setup in \cref{sec:supp_results}.}
\label{tab:data_ablation}
\end{table}

%% file: tables/label_quality.tex
\begin{table}[t]
\centering
\footnotesize
\setlength{\tabcolsep}{4pt}
\begin{tabular}{l|c}
\toprule
Pseudo-label generation pipeline & 3D AUC$\uparrow$ \\
\midrule
\multicolumn{2}{l}{\textit{\model-SA-V} (205 HOI4D / DynOPETs videos)} \\
\quad \textcolor{gray}{Baseline: per-frame box fit to the masked depth points} & \textcolor{gray}{63.1} \\
\quad Per-frame WildDet3D & 30.5 \\
\quad + scale to the depth in the mask & 76.3 \\
\rowcolor{oursbg}\quad + cross-frame alignment and smoothing & \textbf{80.1} \\
\midrule
\multicolumn{2}{l}{\textit{\model-DROID} (64 HO-Cap sequences)} \\
\quad \textcolor{gray}{Baseline: per-frame box fit to the masked depth points} & \textcolor{gray}{42.1} \\
\rowcolor{oursbg}\quad Mesh registration and 6D tracking across views & \textbf{73.4} \\
\bottomrule
\end{tabular}
\caption{\textbf{Our pseudo-label generation pipelines, stage by stage}, against a baseline that fits a box to the depth points inside the mask on each frame, run on videos with human 3D boxes that are not used for training (with sensor depth, so that the stages after depth estimation are measured; details in \cref{tab:pl_quality} and \cref{sec:supp_data}).}
\label{tab:label_quality}
\end{table}

%% file: sec_arxiv/6_downstream.tex
\section{Downstream: robot manipulation}
\label{sec:robot}

\input{tables_arxiv/robot_both}

\begin{figure*}[tbp]
\centering
\includegraphics[width=\textwidth]{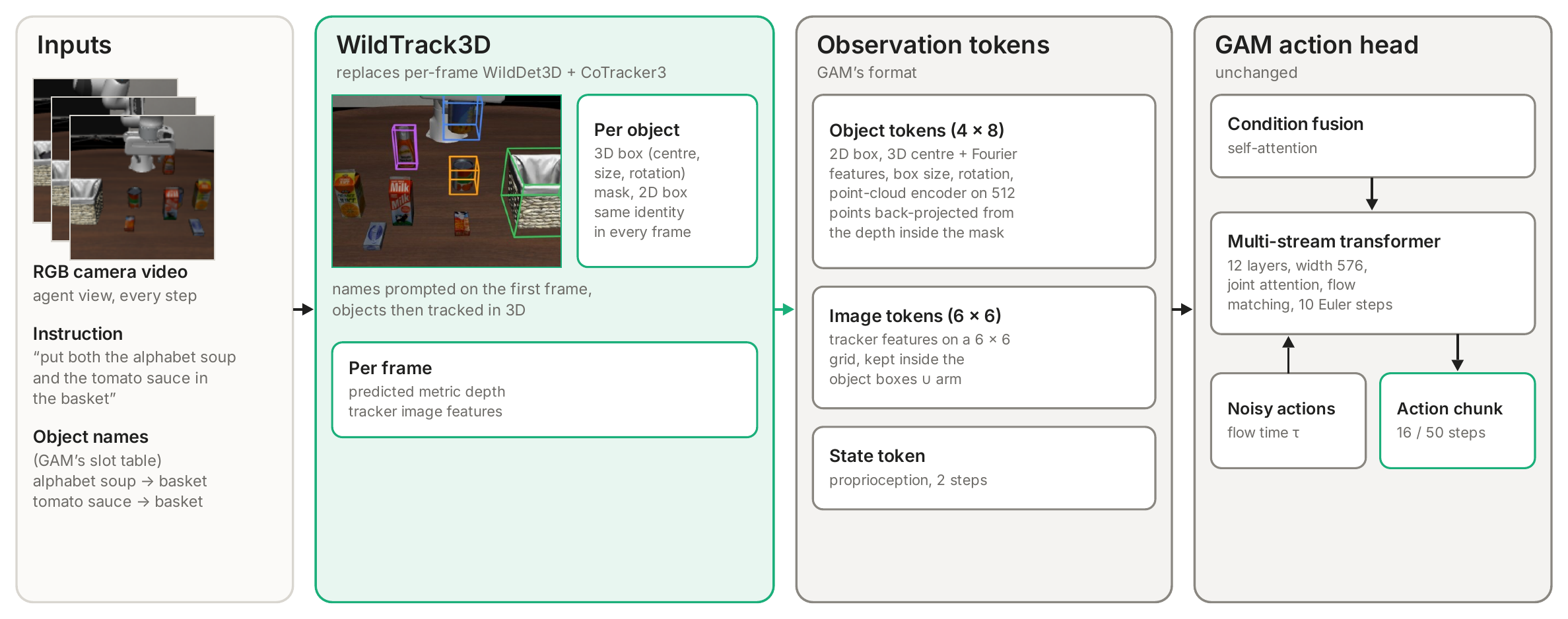}
\caption{\textbf{\policy.} \model (green) is prompted with the task object names on the first frame and tracks the objects in 3D; its boxes, masks, predicted depth and features are converted to GAM's observation tokens, and GAM's action head (grey, unchanged) predicts action chunks by flow matching. In GAM the same tokens come from WildDet3D on every frame associated with CoTracker3 point tracks.}
\label{fig:policy_arch}
\end{figure*}
\begin{figure*}[tbp]
\centering
\includegraphics[width=\textwidth]{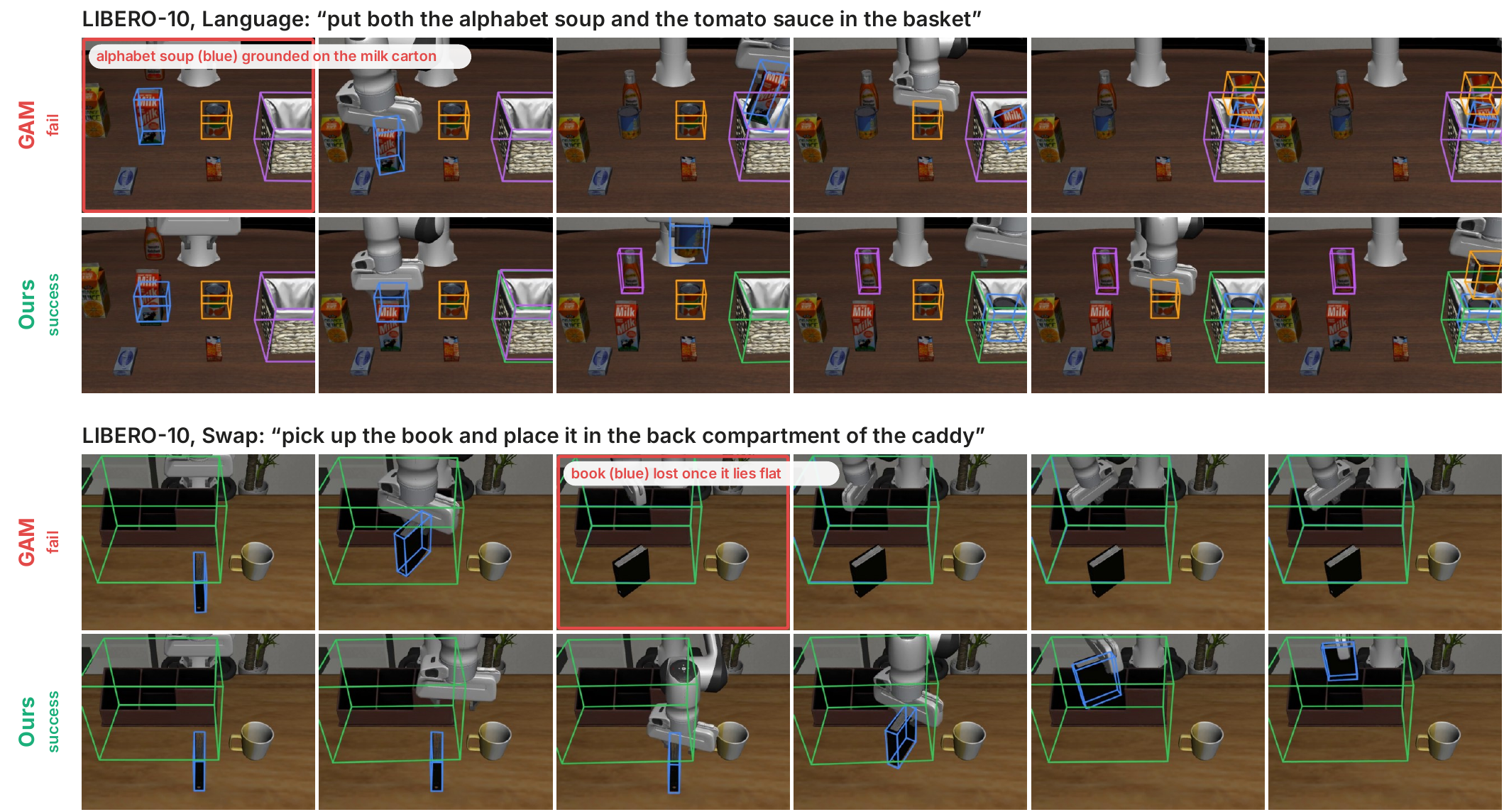}
\caption{\textbf{LIBERO-PRO rollouts where GAM fails and \policy succeeds}, same task and initial state; each frame shows the per-object 3D boxes the policy receives (one colour per object slot), six frames evenly spaced over each rollout. Top: GAM grounds ``alphabet soup'' on the milk carton and puts the carton in the basket. Bottom: after the book is knocked flat, GAM's per-frame detector no longer finds it and the policy never picks it up; \model keeps tracking the book into the caddy.}
\label{fig:rollouts}\label{fig:rollouts_full}
\end{figure*}
\begin{figure*}[tbp]
\centering
\includegraphics[width=\textwidth]{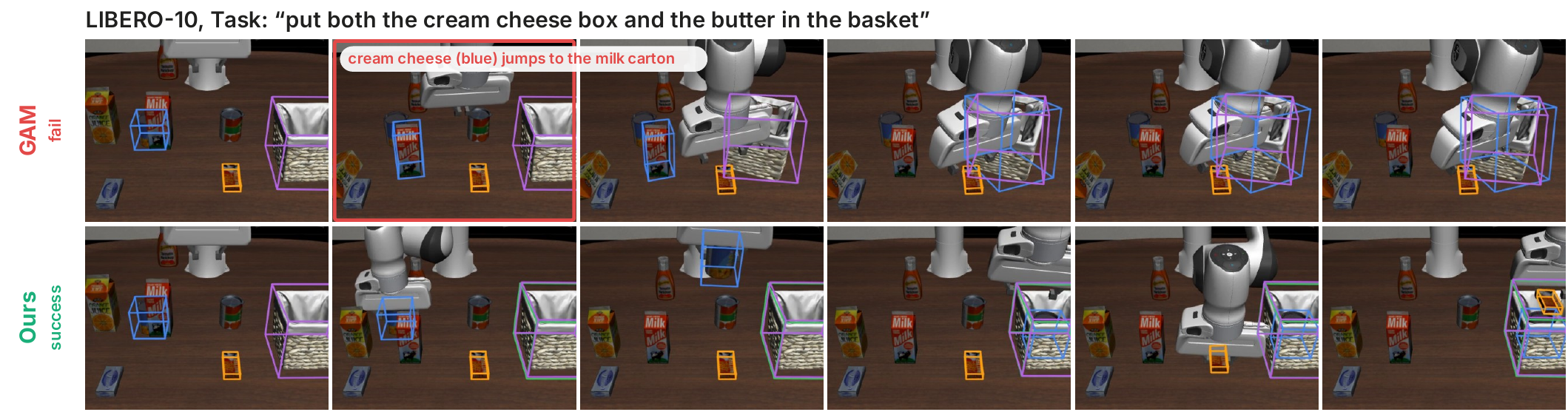}
\caption{\textbf{More LIBERO-PRO rollouts} (as \cref{fig:rollouts_full}). GAM's cream-cheese track switches to the milk carton behind it and its basket box drifts once the gripper reaches it; \model keeps both objects and places them.}
\label{fig:rollouts_supp}
\end{figure*}
\ifdefined\arxivversion
\begin{figure*}[tbp]
\centering
\includegraphics[width=\textwidth]{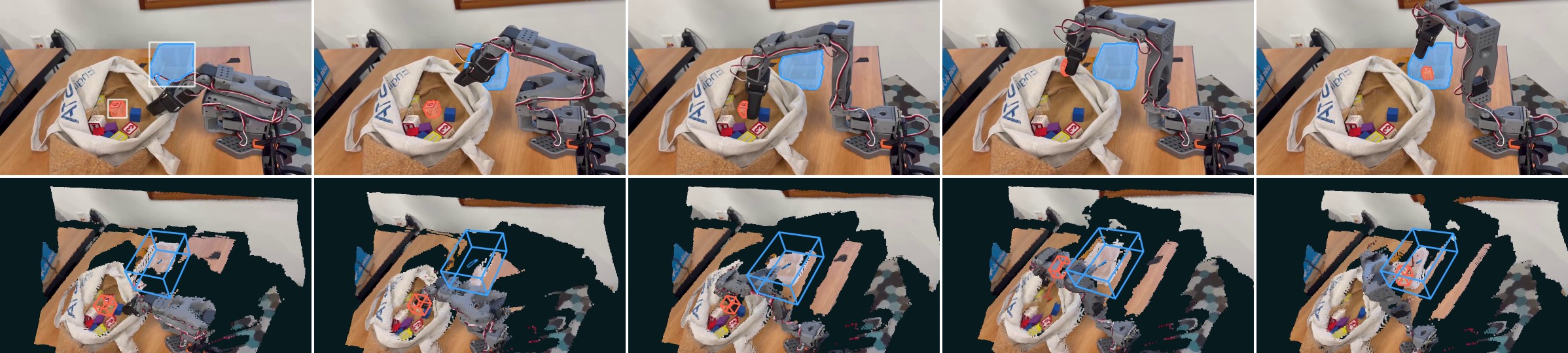}
\caption{\textbf{\model on a real robot video} (``put the number 6 block into the box''). Top: input frames with the tracked masks; bottom: the 3D boxes in the point cloud back-projected from the depth that \model predicts. The block (red) and the clear box (blue) are prompted with 2D boxes on the first frame, and only RGB is used. The block stays tracked while the gripper covers it and while it is carried, and its 3D box ends inside that of the container.}
\label{fig:real_robot}
\end{figure*}
\fi

\paragraph{\policy.}
We use \model as the perception of a manipulation policy and take the action head from the Grounded Action Model (GAM)~\cite{zhang2026groundedactionmodel3d}; object-centric spatial inputs are also used for action reasoning~\cite{lee2025molmoactactionreasoningmodels,fang2026molmoact2actionreasoningmodels} and humanoid control~\cite{jia2026reflexvisuallygroundedreactive}.
The task objects are prompted by name on the first frame and tracked by \model; for each object, its 3D box and a point cloud back-projected from the depth that \model predicts from RGB (the simulator depth is not used) are given, with image tokens inside the object boxes and the robot proprioception, to GAM's head, which predicts action chunks (\cref{fig:policy_arch}).
GAM obtains the same observations by running WildDet3D on every frame and associating the detections with CoTracker3~\cite{karaev2024cotracker3simplerbetterpoint} point tracks.
As in GAM, the perception is fine-tuned on simulator renders and the head is trained with GAM's recipe (\cref{sec:supp_robot}).

\paragraph{Tracking objects in 3D makes the policy more robust to unseen task variations.}
\policy has the highest success on both benchmarks (\cref{tab:libero,tab:robotwin50}).
On LIBERO-PRO~\cite{zhou2026liberoprorobustfairevaluation}, trained on the unperturbed demonstrations only, it reaches 66.3 against 61.0 for GAM and 64.9 for the best VLA, and 51.8 on the Task perturbation against at most 41.0 for any other method.
On the 50 tasks of RoboTwin~2.0~\cite{chen2025robotwin20scalabledata} it has the highest success in the randomized scenes (49.0) and on average (57.0).
The gains over GAM are largest in scenes with several similar objects, where per-frame detection confuses or loses them (\cref{fig:rollouts}), and one tracker instead of per-frame detection plus point tracking is 2.6$\times$ faster (255 vs.\ 670\,ms per step, \cref{tab:robot_time}).

\ifdefined\arxivversion
\paragraph{Real-robot video.}
\Cref{fig:real_robot} shows \model on a real-world video of a low-cost arm that puts a wooden block into a clear box.
The two objects are prompted with 2D boxes on the first frame, the input is RGB only, and default camera intrinsics are used.
\model keeps the identity and the metric 3D box of the block through the grasp, in which the gripper covers most of it, and through the transport, and places its box inside that of the container at the end.
\fi

%% file: tables_arxiv/robot_both.tex
\begin{table*}[t]
\begin{minipage}[t]{0.55\textwidth}\centering
\footnotesize
\setlength{\tabcolsep}{3pt}
\resizebox{\linewidth}{!}{\begin{tabular}{l|cccc|c}
\toprule
Method & Obj & Pos & Sem & Task & Mean \\
\midrule
\multicolumn{6}{l}{\textit{Vision-language-action models}} \\
OpenVLA-OFT~\cite{kim2025finetuningvisionlanguageactionmodelsoptimizing} & 27.6 & 5.8 & 59.0 & 0.6 & 23.3 \\
NORA~\cite{hung2025norasmallopensourcedgeneralist} & 70.5 & 0.0 & 86.2 & 0.0 & 39.2 \\
MolmoAct~\cite{lee2025molmoactactionreasoningmodels} & 76.0 & 1.5 & 85.8 & 1.5 & 41.2 \\
$\pi_0$~\cite{black2026pi0visionlanguageactionflowmodel} & 90.5 & 0.0 & 90.5 & 0.0 & 45.2 \\
X-VLA~\cite{zheng2025xvlasoftpromptedtransformerscalable} & 79.0 & 0.8 & 96.8 & 6.8 & 45.8 \\
VLA-Adapter~\cite{wang2025vlaadaptereffectiveparadigmtinyscale} & 73.8 & 0.0 & 90.8 & 19.8 & 46.1 \\
OpenVLA~\cite{kim2024openvlaopensourcevisionlanguageactionmodel} & 93.0 & 0.0 & 97.2 & 0.0 & 47.6 \\
SimVLA~\cite{luo2026simvlasimplevlabaseline} & 81.5 & 8.2 & 98.8 & 6.0 & 48.6 \\
HABILIS Brain 0~\cite{pahk2026habilisbrain0geometrychange} & 71.8 & 18.1 & 93.0 & 21.4 & 51.1 \\
$\pi_{0.5}$~\cite{intelligence2025pi05visionlanguageactionmodelopenworld} & \textbf{96.0} & 20.8 & 95.8 & 0.8 & 53.3 \\
QuoVLA~\cite{wang2026quovlaquotientspacevisionlanguageaction} & 88.3 & 36.0 & \textbf{99.5} & 25.5 & 62.3 \\
CounterAlign~\cite{kondoh2026counteraligncounterfactualsupervisionvisionlanguageaction} & 81.0 & \textbf{40.8} & 96.8 & 41.0 & 64.9 \\
\midrule
\multicolumn{6}{l}{\textit{World-action models}} \\
PatchWAM~\cite{wang2026actionworthpatchunified} & 80.8 & 8.8 & 96.8 & 5.0 & 47.8 \\
Flex-$\pi$~\cite{yan2026flexpimultistreamworldactionmodel} & 87.2 & 11.8 & 98.2 & 5.0 & 50.6 \\
\midrule
\multicolumn{6}{l}{\textit{Grounded action models}} \\
GAM~\cite{zhang2026groundedactionmodel3d} & 75.8 & 32.8 & 95.0 & 40.5 & 61.0 \\
\rowcolor{oursbg} \policy (ours) & 81.2 & 40.0 & 92.3 & \textbf{51.8} & \textbf{66.3} \\
\bottomrule
\end{tabular}}
\caption{\textbf{LIBERO-PRO} (success rate in \%, per perturbation; trained on the original demonstrations only). \policy has the highest mean and the highest success on the Task perturbation; it differs from GAM only in the 3D perception. Sources of the baseline numbers in \cref{sec:supp_robot}.}
\label{tab:libero}
\end{minipage}\hfill
\begin{minipage}[t]{0.41\textwidth}\centering
\footnotesize
\setlength{\tabcolsep}{6pt}
\resizebox{\linewidth}{!}{\begin{tabular}{l|ccc}
\toprule
Method & Easy & Hard & Avg. \\
\midrule
\multicolumn{4}{l}{\textit{Action policies}} \\
DP$^\dagger$~\cite{chi2024diffusionpolicyvisuomotorpolicy} & 28.0 & 0.6 & 14.3 \\
ACT$^\dagger$~\cite{zhao2023learningfinegrainedbimanualmanipulation} & 29.7 & 1.7 & 15.7 \\
RDT$^\dagger$~\cite{liu2025rdt1bdiffusionfoundationmodel} & 34.5 & 13.7 & 24.1 \\
DP3$^\dagger$~\cite{ze20243ddiffusionpolicygeneralizable} & 55.2 & 5.0 & 30.1 \\
\midrule
\multicolumn{4}{l}{\textit{Vision-language-action models}} \\
starVLA~\cite{community2026starvlalegolikecodebasevisionlanguageaction} & 46.5 & 3.2 & 24.9 \\
$\pi_0^\dagger$~\cite{black2026pi0visionlanguageactionflowmodel} & 46.4 & 16.3 & 31.4 \\
GalaxeaVLA~\cite{jiang2025galaxeaopenworlddatasetg0} & 62.7 & 12.7 & 37.7 \\
Xiaomi Robotics-0~\cite{cai2026xiaomirobotics0opensourcedvisionlanguageactionmodel} & 62.9 & 18.2 & 40.5 \\
EventVLA~\cite{yang2026eventvlaeventdrivenvisualevidence} & 65.6 & 15.7 & 40.6 \\
ABot-M0~\cite{yang2026abotm0vlafoundationmodel} & 57.4 & 30.4 & 43.9 \\
X-VLA~\cite{zheng2025xvlasoftpromptedtransformerscalable} & 68.0 & 20.9 & 44.5 \\
$\pi_{0.5}^\dagger$~\cite{intelligence2025pi05visionlanguageactionmodelopenworld} & 64.0 & 25.9 & 45.0 \\
Spatial Forcing~\cite{li2025spatialforcingimplicitspatial} & 77.2 & 26.7 & 52.0 \\
\midrule
\multicolumn{4}{l}{\textit{World-action models}} \\
AHA-WAM~\cite{cai2026ahawamasynchronoushorizonadaptiveworldactionmodeling} & 64.3 & 3.2 & 33.8 \\
Fast-WAM~\cite{yuan2026fastwamworldactionmodels} & \textbf{77.8} & 1.9 & 39.9 \\
X-WAM~\cite{guo2026unified4dworldaction} & 70.0 & 25.8 & 47.9 \\
\midrule
\multicolumn{4}{l}{\textit{Grounded action models}} \\
GAM$^\dagger$~\cite{zhang2026groundedactionmodel3d} & 63.0 & 47.6 & 55.3 \\
\rowcolor{oursbg} \policy$^\dagger$ (ours) & 65.1 & \textbf{49.0} & \textbf{57.0} \\
\bottomrule
\end{tabular}}
\caption{\textbf{RoboTwin 2.0} (success rate in \%, 50 tasks; trained on clean demonstrations only, so the Hard scenes are unseen). \policy has the highest success in the Hard scenes and on average. $^\dagger$One policy per task.}
\label{tab:robotwin50}
\end{minipage}
\end{table*}

%% file: sec/2_related.tex
\section{Related Work}
\label{sec:related}
\paragraph{Promptable segmentation and 3D detection.}
Memory-based video segmentation~\cite{oh2019videoobjectsegmentationusing,cheng2022xmemlongtermvideoobject,cheng2024puttingobjectvideoobject} became promptable for any object with SAM\,2~\cite{ravi2024sam2segmentimages} and SAM\,3~\cite{carion2026sam3segmentconcepts}, and video-language models track objects named in text~\cite{clark2026molmo2openweightsdata}, but only in 2D.
Single-image 3D detectors grew from closed~\cite{brazil2023omni3dlargebenchmarkmodel,ren20213dspatialrecognitionspatially,lazarow2024cubifyanythingscalingindoor} to open vocabulary~\cite{yao2025openvocabularymonocular3d,yang20253dmoodlifting2d3d,zhang2025detect3dwild,huang2026wilddet3dscalingpromptable3d}, yet estimate every frame independently.
Driving 3D trackers associate per-frame detections~\cite{weng20203dmultiobjecttrackingbaseline,hu2019jointmonocular3dvehicle,hu2021monocularquasidense3dobject,huang2023delvingmotionawarematchingmonocular,fischer2022cc3dtpanoramic3dobject} or propagate object queries~\cite{pang2023standingpastfuturespatiotemporal,wang2023exploringobjectcentrictemporalmodeling,lin2023sparse4dv2recurrenttemporal,lin2023sparse4dv3advancingendtoend,jiang2023far3dexpandinghorizonsurroundview}, for fixed classes.

\paragraph{Object pose and geometry.}
Pose trackers need a CAD model, reference images or RGB-D input~\cite{wen2024foundationposeunified6dpose,wen2023bundlesdfneural6doftracking,wen2021bundletrack6dposetracking,wen2020se3tracknetdatadriven6dpose}, or depth and a known category~\cite{zhang2024omni6dposebenchmarkmodeluniversal,zhang2026f2gposegeometryawarefoundationfeature,lee2023ttacopetesttimeadaptationcategorylevel}.
\model builds on metric depth~\cite{yang2024depthanythingunleashingpower,piccinelli2024unidepthuniversalmonocularmetric,wang2025moge2accuratemonoculargeometry,tan2026maskeddepthmodelingspatial} and feed-forward reconstruction~\cite{wang2025vggtvisualgeometrygrounded}; point trackers~\cite{karaev2024cotracker3simplerbetterpoint} follow points, not objects.

\paragraph{Videos with 3D object annotations}
exist only per domain: driving~\cite{caesar2020nuscenesmultimodaldatasetautonomous,sun2020scalabilityperceptionautonomousdriving,wilson2023argoverse2generationdatasets}, indoor scans~\cite{baruch2022arkitscenesdiverserealworlddataset,wang2023embodiedscanholisticmultimodal3d,lazarow2024cubifyanythingscalingindoor}, object-centric captures~\cite{ahmadyan2020objectronlargescaledataset,guo2023handaldatasetrealworldmanipulable}, egocentric and hand--object video~\cite{pan2023ariadigitaltwinnew,liu2024hoi4d4degocentricdataset,zhan2024oakink2datasetbimanualhandsobject,liu2024tacobenchmarkinggeneralizablebimanual,formhoi,meng2025dynopetsversatilebenchmarkdynamic} and synthetic scenes~\cite{hu2021sailvos3dsyntheticdataset,greff2022kubricscalabledatasetgenerator,huang2026syntheticobjectcompositionsscalable}.
\dataset unifies ten of them and adds four new sets. An extended discussion is in \cref{sec:supp_related}.

%% file: sec/7_conclusion.tex
\section{Conclusion}
\label{sec:conclusion}
We presented \model, a model that tracks any prompted object in a video as a metric 3D box: a promptable video tracker keeps the object's identity, and a 3D head with a depth-anchored distance and an object-centric 3D memory estimates its geometry.
Trained on \dataset, 238K videos and 2.29M object tracks from fourteen sources, it is far ahead of 2D tracking followed by per-frame 3D detection on seen and unseen datasets, and its tracks serve as the perception of a manipulation policy.

%% file: sec_arxiv/X_suppl.tex
\clearpage
\ifdefined\arxivversion\else\setcounter{page}{1}\fi
\maketitlesupplementary
\appendix

\noindent The figures of the supplement are in the main text. The appendix follows the order of the paper:
details of the method and its training (\cref{sec:supp_impl}),
details of \dataset (\cref{sec:supp_data}),
details of the evaluation sets, metrics and baselines (\cref{sec:supp_eval}),
additional results (\cref{sec:supp_results}),
details of the robot experiments (\cref{sec:supp_robot}),
details of video editing with 3D boxes (\cref{sec:supp_videoedit}),
an extended discussion of related work (\cref{sec:supp_related})
and a discussion of limitations (\cref{sec:supp_limits}).

\section{Details of the method}
\label{sec:supp_impl}

\paragraph{Input.}
Images are resized with their aspect ratio kept and padded to $1008\times1008$; masks, boxes, intrinsics and depth follow the same transformation.
The tracker's token grid is $72\times72$ (patch size 14); the 3D head works on this grid.

\paragraph{Video tracker.}
\label{sec:supp_tracker}
The tracker is the released SAM\,3.1 multiplex model~\cite{carion2026sam3segmentconcepts}. Its memory holds the prompt frame and the six most recent frames, and up to 16 object pointers.
Before any 3D training we turn it into a tracker with a mask-based memory, the \emph{mask-memory tracker} of \cref{tab:tracker_source}: a 2D box readout is added, and the memory is written only from the tracker's own predicted masks.
With the image encoder frozen, the memory encoder, memory attention, mask decoders, object-pointer projections and box readout (19.8M parameters) are trained on all 50{,}583 SA-V training videos with ground-truth 2D box and presence losses and distillation from the released model (\cref{tab:supp_train}).
In both 3D stages the first 28 of the 32 ViT blocks are frozen, and the last four blocks and the necks (except the propagation neck, frozen in the image stage) are trained at $0.1\times$ the base learning rate.
In the image stage the tracker heads are also trained at $0.1\times$, and the modules that carry information over time (memory encoder and attention, propagation decoder, object-pointer projection) and the box readout are frozen.
In the video stage the tracker heads and these modules are trained at the base rate, as are the detector heads of SAM\,3.1 on the image steps; the box readout stays frozen.
The tracker never receives depth.
The 3D losses also reach the last four ViT blocks, through the image tokens that the 3D head reads.

\paragraph{Depth network.}
The depth network is LingBot-Depth~\cite{tan2026maskeddepthmodelingspatial} (ViT-L/14, depth-completion release) with the weights of WildDet3D~\cite{huang2026wilddet3dscalingpromptable3d}. It predicts a full-resolution metric depth map and 256-d latents from the image and, when given, sensor depth.
It runs on the unpadded image, and its latents are resampled bilinearly to the padded token grid.
It is frozen in the image stage.
In the video stage the first 21 of its 24 encoder blocks stay frozen, the last three are trained at $1/300$ and the neck and heads at $1/30$ of the base learning rate.
It keeps the depth losses of WildDet3D (L1, scale-invariant log, affine-invariant global and local, edge, validity and camera-ray terms; \cref{tab:supp_loss}), computed on two frames of each video clip (frames with ground-truth depth preferred) and only where the depth is measured or rendered: CA-1M, Waymo, nuScenes, HOI4D, ADT, EmbodiedScan, TACO, SAIL-VOS\,3D, \model-Kubric and \model-Real-to-Sim; on the image steps it is trained on the depth of the image data.
The estimated depth of \model-SA-V, \model-DROID and FORM-HOI is never a target, but it can be given as the input depth under the policy below.
The depth map and the latents are detached before the 3D head and the 3D memory, so the 3D losses do not change the depth network.
The sensor-depth input is drawn once per clip: none (70\%), with 60--90\% of the $14\times14$ patches removed at the same places in every frame (20\%), or complete (10\%); clips without stored depth are always RGB-only.

\paragraph{3D head.}
\emph{Frame tokens.} The tracker's ViT tokens (1024-d) are concatenated with the Plücker ray embedding of each patch under $K_t$ and projected to 768 dimensions; depth tokens and the projected depth latents are added (both through zero-initialised projections), and two self-attention layers (12 heads) follow. All objects of a frame share these tokens.
A depth token encodes the log of the mean predicted depth in its cell, its validity and Fourier features of the log depth.
\emph{Object query.} The query of an object is the sum of embeddings of (i) the normalised 2D box of its predicted mask (the prompt box on the prompt frame), (ii) the tracker's output token for the object, (iii) depth statistics over this box and over its central half (mean log depth, whether any depth is valid, valid fraction, Fourier features), and (iv) the mask cropped to its box and resized to $16\times16$ (zero-initialised).
Objects do not attend to each other.
\emph{Depth anchor.} $\bar z_t$ is the median of the predicted depth inside the predicted mask, eroded by one pixel, on a grid of at most 288 pixels (at least four valid pixels; otherwise inside the uneroded mask, then the median depth of the patches in the central half of the box, then in the whole box).
\emph{Attention.} The query reads the 3D memory with two cross-attention layers, then the frame tokens with six cross-attention layers; each frame layer adds to its attention logits a learned scale (initialised to 0) times the fraction of each cell covered by the mask.
\emph{Box decoder.} It regresses the offset of the projected 3D centre from the centre of the 2D box, the log-depth residual $\delta_t$ (zero-initialised), the log size, the rotation in the 6D representation and a 3D quality score; the centre is the back-projection of the projected centre at depth $z_t$.

\paragraph{3D memory.}
After each frame on which the tracker reports the object present, the head writes three kinds of tokens.
A \emph{box token} encodes the predicted box: projected centre and log depth with Fourier features, log size, 6D rotation, normalised 2D box and quality.
An \emph{appearance token} sums the query output and the frame tokens mean-pooled inside the mask.
Four \emph{point tokens} describe the object's shape: the cells at least half inside the mask (at most 256) are back-projected with the predicted depth and $K_t$; each point is described by its position relative to the centroid, its coordinates in the frame of the predicted box and its relative log depth, encoded by a shared MLP; the max- and mean-pooled features and the max-pooled features of the eight octants of the box are concatenated and projected to four tokens.
The memory keeps the tokens of the last 8 written frames; each token receives an embedding of its time gap to the current frame and of the offset of its 2D box from the current one, and a learned null token lets the query read nothing.
The read enters the query through a zero-initialised projection, so training starts from the head without memory.
During training the written box is replaced by the ground-truth box with probability $0.5\,(1-s/0.3S)$ at step $s$ of $S$, \ie only during the first 30\% of the video stage.

\input{tables_arxiv/supp_train}

\input{tables/supp_loss}

\paragraph{Training.}
\Cref{tab:supp_train} lists the settings of the three training stages and \cref{tab:supp_loss} the losses of the video stage.
\emph{Image stage.} Samples are drawn from the image data of WildDet3D~\cite{huang2026wilddet3dscalingpromptable3d} (Omni3D 72\%, CA-1M, Waymo, 3EED, FoundationPose and in-the-wild images) and, for 10\%, from single frames of seven \dataset sources; WildDet3D's own 3D head is trained in this stage.
\emph{Video stage.} Each clip has 8 frames sampled at 2\,FPS from a source drawn with the weights of \cref{tab:data}; all objects visible in its first frame (at most 16) are prompted with their 2D boxes.
15\% of the optimiser steps are image steps with the losses of the image stage.
The box losses are taken on frames whose 3D box is stored in the source rather than interpolated (including the pseudo labels), with the targets encoded relative to the 2D box (the ground-truth box with probability 0.5, otherwise the predicted one).
The target axes are named once, on the first frame of the object in the clip (\cref{sec:train}). A box still has four equivalent namings under this rule; the size and rotation losses use the one with the lowest loss over the whole clip, one choice per object, so that the naming does not change between frames; frames whose ground-truth rotation is marked invalid get no rotation loss.
The relative-motion loss compares the predicted and ground-truth changes of projected centre, log depth and rotation between frames $t-k$ and $t$, $k\in\{1,2,4\}$.
\emph{Initialisation.} The video stage takes the tracker and the depth network from the image stage. Its 3D head, which replaces WildDet3D's, is first trained on images; the memory read, the latent projection, the depth residual and the mask conditioning start from zero.
No 3D training run uses an evaluation video, and none uses Argoverse~2, DynOPETs or the images and videos of the Objectron and ARKitScenes evaluation sequences (their Omni3D training images are part of the image data).
\emph{Compute.} The mask-memory tracker takes about 10 hours on 8 H200 GPUs, the image stage about 20 hours and the video stage about 12 hours on 32 (wall-clock time, including the evaluation after each epoch).

\section{Details of \dataset}
\label{sec:supp_data}

\input{tables/data_sources}

\paragraph{Format.}
Every source is converted to one format.
A video stores its frames (or a reference to the source video and the source frame indices), the intrinsics and, where available, the camera poses.
A track stores the prompt, per-frame presence, the 2D box and, where available, the mask, and a 3D box in the camera frame of each annotated frame: centre (metres, OpenCV camera convention), size $(W,H,L)$ and a full 3D rotation.
Each annotation records its source (human, sensor, renderer or our pseudo-labelling), and frames are joined only through source frame indices, never through array positions.
Boxes are stored with an object-fixed axis naming; when a clip is loaded, the naming of the axes is chosen once on its first frame (so that the up axis is the one closest to gravity) and kept for the whole clip.
\Cref{tab:data} lists the sources.
Hours count every camera view of a multi-camera recording, and categories are distinct category names; for our two pseudo-labelled sets these are open-vocabulary names given by a vision-language model, so synonyms are counted separately.
A moving object is a track whose box moves in the world by more than half its diagonal (and at least 10\,cm) from its starting position; a moving camera is one that moves by more than 20\,cm or $10^\circ$ over the video.
\model-Real-to-Sim adds exact boxes for every visible object of whole simulated scenes, mostly static scene objects, with people, animals and vehicles.

\paragraph{Held-out data.}
A registry of held-out data is built automatically from the evaluation sets: the source identifiers of every evaluation video, and the official held-out lists of every benchmark (for example the HOI4D test instances and the SA-V val and test videos).
The data loader checks every training clip against the registry and stops on a match.

This section details the four pipelines of \cref{fig:data,fig:pipelines_full} that produce our new sets.
Every panel of \cref{fig:pipelines_full} is an actual intermediate output for one example (SA-V \texttt{sav\_000002}, DROID \texttt{shard00875\_ep008}, Kubric scene 19222, Real-to-Sim cast \texttt{farmyd035\_p0104}).
All four output the format above; their boxes are converted to the camera frame of every frame and their axes are named once per track.

\paragraph{\model-SA-V.}
We start from the 50{,}583 SA-V training videos~\cite{ravi2024sam2segmentimages}, whose objects are annotated with manual masklets at 6\,FPS on 24\,FPS videos.
\emph{Objects.}
For each masklet we take a seed frame that maximises the mask area while penalising contact with the image border.
Masklets whose largest mask covers less than 0.4\% of the image are dropped.
A vision-language model (Qwen3.5-9B~\cite{qwen3.5}) sees the seed frame with the masklet outlined and the rest dimmed, and returns a short category label and whether the outlined region is a discrete object with a meaningful 3D box; scene geometry (ground, walls, water), flat graphics and regions spanning several objects are rejected.
A second pass of the same model (temperature 0) re-examines all 163{,}327 labels for an outlined part named as its whole object (for example legs labelled ``person''): 10{,}890 masklets are dropped as parts, and 1{,}039 are corrected and kept, with their boxes recomputed.
Over both passes the model also rejects body parts and garments, which the prompt does not list (about 14{,}500 masklets), so people are kept as whole persons.
\emph{Geometry.}
VGGT-Omega~\cite{wang2026vggtomega} is run on the whole video at 24\,FPS (at 12 or 8\,FPS for videos longer than 1{,}000 or 2{,}000 frames) and gives depth, intrinsics and camera poses up to scale.
One metric scale per video is the median, over five evenly spaced frames, of the per-frame median ratio between WildMoGe~\cite{xiangli2026honeyishrunkarc} metric depth (MoGe-2~\cite{wang2025moge2accuratemonoculargeometry} fine-tuned on MetricScenes) and the VGGT-Omega depth over the pixels valid in both; depth and camera translations are multiplied by it.
\emph{Boxes.}
On every annotated frame, WildDet3D~\cite{huang2026wilddet3dscalingpromptable3d} predicts the box of each object from the RGB image, the metric depth and the intrinsics, prompted with the tight box of the manual mask and the label.
\emph{Depth-consistent scale.}
The distance of a predicted box is its least reliable component, so each box is scaled about the camera centre: its centre and size are multiplied by a factor $s$ and its rotation is kept, which leaves its projection unchanged.
The pixels of the manual mask are back-projected with the depth after removing small components, depth discontinuities, log-depth outliers (beyond 6 robust standard deviations) and the farthest 10\% of points; $s\in[0.05,20]$ is the factor that places the largest number of these points inside the box, found exactly by sweeping the interval of $s$ for which each point is inside (at least 32 points are required).
A box with fewer points (2.2\% of the boxes) takes $s$ interpolated in $\log s$ between the nearest fitted frames of its object, or held from the nearest one at either end; the 89 boxes of objects without any fitted frame keep $s=1$.
\emph{Smoothing.}
The boxes are moved to the world frame with the camera poses, and each track is smoothed with a Kalman filter and a Rauch--Tung--Striebel backward pass: the centre with a constant-velocity model, the size in log space and the rotation with an iterated error-state filter on SO(3), after choosing among the symmetric descriptions of the box the one closest to the track.
The measurement noise of each track is estimated from the scatter of each box about the line through its two neighbours and weighted by the detector confidence; a measurement whose squared Mahalanobis distance $d^2$ exceeds 16 has its noise multiplied by $d^2/16$ instead of being rejected, which suppresses orientation flips and depth outliers.
The symmetric description is re-chosen only in segments whose rotation jumps by more than $30^\circ$ between consecutive boxes, outward from the most confident box.
The output is densified to 24\,FPS inside each segment of consecutive annotated frames with a box; a segment of one or two boxes is kept or interpolated without filtering, and the boxes are moved back to every camera frame.
\emph{Filtering.}
After conversion, a box is marked as having no valid rotation when its track rotates by more than $45^\circ$ in one step relative to the longest consistent part of the track (1.1\% of the boxes), and as having no valid size when its size deviates by more than 50\% from the size measured on frames where the object is fully visible (10.3\%, mostly occluded or truncated objects).
Of the 50{,}583 videos, 47{,}305 keep at least one object; after removing 500 held-out videos and videos whose labels fail validation, 46{,}724 videos with 129{,}023 3D tracks are used; a further 51{,}314 masklets in these videos have no 3D box and are not counted: about 58\% were rejected by the vision-language model (for example arms, trousers and walls) and about 42\% are below the 0.4\% area threshold.
These boxes are pseudo ground truth; on SA-V we therefore report results separately and do not use SA-V to rank methods.
\emph{Label quality.}
To measure how accurate the boxes of this pipeline are, we run it on benchmark videos that have human 3D boxes (HOI4D and the two DynOPETs sets, 205 videos) and score the output of each stage with the benchmark protocol (\cref{tab:pl_quality}).
The human masks and category names take the place of the SA-V masklets and the VLM labels; the DynOPETs set of unseen objects has no category names, so we write a short noun for each object from its first frame.
These datasets have sensor depth and calibrated intrinsics, which replace the predicted depth and intrinsics; the camera poses are still estimated by VGGT-Omega, with the metric scale of their translations set to the median ratio between the sensor depth and the VGGT-Omega depth.
The stages themselves are unchanged, except for the frame limit of VGGT-Omega (400 instead of 1{,}000 frames, a memory limit of the hardware used); it leaves a box every 0.5\,s instead of every 1/6\,s in 60 of the 75 DynOPETs videos, and for the two per-frame rows a scored frame without a box takes the nearest one in time.
The per-frame boxes reach a 3D AUC of 30.5; the depth-consistent scale raises it to 76.3 and smoothing to 80.1.
\input{tables/supp_pl_quality}

\paragraph{\model-DROID.}
DROID~\cite{khazatsky2025droidlargescaleinthewildrobot} episodes are recorded at 15\,FPS by three stereo cameras, two static external cameras and one on the wrist, together with the robot state; the world frame is the robot base.
\emph{Object.}
A vision-language model (Qwen3.5-9B) reads the language instructions of an episode with one of its frames and names the primary manipulated object (for example ``Close the kettle'' $\rightarrow$ kettle); episodes whose object is not a discrete object with a meaningful 3D box, or not rigid (a second question, asked on the best wrist frame when the wrist camera sees the object), are skipped.
\emph{Depth and cameras.}
FoundationStereo~\cite{wen2025foundationstereozeroshotstereomatching} computes metric depth for every frame of every camera from its rectified stereo pair, at the native resolution ($1280\times720$, or $672\times376$ for the wrist camera of 3.6\% of the episodes) with the factory calibration.
The external cameras are initialised with VGGT~\cite{wang2025vggtvisualgeometrygrounded} and refined by aligning the robot, rendered from its model at the recorded joint angles, with the stereo depth on 10 frames; when VGGT fails or the mean depth error stays above 8\,cm, the refinement is repeated from the DROID calibration and the better result is kept, and episodes still at 8\,cm or more are discarded.
The wrist camera uses the recorded per-frame pose; episodes in which it differs on the first frame by more than $5^\circ$ or 2\,cm from the pose given by the end effector and the camera mount are discarded.
On rigs whose wrist camera is mounted upside down (8\% of the released episodes, detected from where the gripper appears in its image), the recorded pose of the other eye, rotated by $180^\circ$ about the optical axis, is used.
\emph{Masks.}
SAM\,3~\cite{carion2026sam3segmentconcepts} segments the object from its name on every frame of every view; in each view, the frame with the best product of detection score and the fraction of the mask outline away from the image border seeds the SAM\,3 video tracker, which propagates that one instance forward and backward through the episode.
The same vision-language model then checks that the seed masks of the views show the same physical object, and episodes where they differ are dropped.
\emph{Mesh.}
SAM\,3D Objects~\cite{sam3dteam2026sam3d3dfyimages} reconstructs the object on the best view from the RGB image, the mask and a point map in which the depth of the three cameras is fused; the box is the minimum-volume oriented bounding box of the mesh.
\emph{Tracking.}
FoundationPose~\cite{wen2024foundationposeunified6dpose} registers the mesh on the view and frame with the most confident video mask that does not touch the image border, and tracks it forward and backward in all three views.
On each frame, a view whose rendered silhouette is far from its mask (mean boundary distance above 0.15 of the mask size) abstains, and the pose is that of the single confident view or the mean of the largest group of views that agree within 5\,cm and $45^\circ$; views that all disagree give no pose.
After five consecutive frames without a pose the segment ends and the object is registered again.
\emph{Selection.}
Of the 71{,}006 DROID episodes with stereo recordings and a calibration result, 26{,}815 pass every check and are tracked; we keep those with a pose on at least 80\% of the frames, a valid calibration and stereo depth, which leaves 16{,}870 episodes.
The 44{,}191 untracked episodes are dropped because the object is unsuitable (12{,}224) or not rigid (4{,}532), the seed masks show different objects (8{,}226), no view has a mask (7{,}157) or the cameras cannot be calibrated (12{,}052).
\emph{Label quality.}
DROID has no human 3D boxes, so we check the labels against the robot's recorded state, which the pipeline uses to place the cameras but not to locate the object.
(i)~While the gripper is closed within 15\,cm of the object and the end effector moves by at least 10\,cm (9{,}748 segments in 8{,}069 episodes, 692K frames), the object should not move relative to the gripper: we express each box in the end-effector frame and score it against the segment's medoid box with the benchmark protocol (3D AUC over IoU thresholds $0.05,\dots,0.50$).
(ii)~Before the first grasp, frames on which the gripper is more than 15\,cm away (16{,}792 episodes, 2.0M frames) should show a static object; we score the world-frame boxes in the same way.
The carried boxes reach a 3D AUC of 84.5 (median segment 92.2; median centre deviation 0.6\,cm) and the static ones 88.3 (99.4; 0.3\,cm; \cref{tab:droid_quality}).
These checks measure consistency, not absolute accuracy: an error in the size or scale of the reconstructed mesh that is the same on every frame is not detected.
To measure absolute accuracy we also run the pipeline on 64 sequences of HO-Cap~\cite{wang2025hocapcapturedataset3d} (190 camera tracks, 12{,}668 scored frames on a $\approx$2\,FPS grid), which has human 3D object poses and is not used for training.
Three of its eight static RealSense cameras stand in for the wrist and the two external cameras; the sensor depth and the calibrated camera poses replace stereo depth and calibration, the object name is given instead of derived from a task, and the robot checks are skipped.
The pipeline reaches a 3D AUC of 73.4 against the human boxes (95\% bootstrap interval over sequences 63.7--82.6; median centre error 0.69\,cm; IoU $\geq$ 0.5 on 65\% of the frames), against 42.1 for a box fitted to the masked depth points of every frame, which covers only the visible surface (median volume 0.46 of the human box), and 29.1 for per-frame WildDet3D (\cref{tab:label_quality}).
\input{tables/supp_droid_quality}

Each camera view becomes one video (50{,}610), with the world box projected into it on every frame; between consecutive frames the box description closest to the previous one is chosen among its symmetries, and 1.1\% of the frames, which still rotate by more than $45^\circ$, have no valid rotation.
Depth is stored on a 2\,FPS grid.

\paragraph{\model-Kubric.}
We generate synthetic videos with Kubric~\cite{greff2022kubricscalabledatasetgenerator} (PyBullet~\cite{coumans2016pybullet} physics, Blender~\cite{blender} Cycles rendering).
\emph{Assets.}
The pool contains 36{,}449 textured models from Sketchfab and TexVerse~\cite{zhang2025texverseuniverse3dobjects} under permissive licences (drawn 80\% of the time) and the 1{,}033 Google Scanned Objects~\cite{downs2022googlescannedobjectshighquality} (20\%), in 4{,}631 categories.
Unlike MOVi, every asset is scaled to its real-world size, estimated by a language model (median error of $1.18\times$ on Google Scanned Objects, whose sizes are known) and jittered by $\mathcal{U}(0.9,1.1)$, so that the data does not teach wrong size priors.
\emph{Scenes.}
Each scene places 10--20 objects on one of 153 scanned floors under one of 509 HDR environment maps; 40\% of the scenes contain 1--3 identical copies of an object, which can only be told apart by tracking, and 30\% contain one furniture-sized object (larger than 0.6\,m) that never moves.
A fifth of the scenes are static, 40\% have 1--2 events and 40\% have 3--7 events, each event pushing, carrying (lifting, moving and rotating) or dropping an object, with speeds capped so that the motion can be tracked at 2\,FPS.
\emph{Cameras.}
Each scene is rendered from four cameras with different motions: orbit, dolly (with zoom for 5{,}181 videos, which then have per-frame intrinsics), walk, hand-held with small motion and a static tripod (10\% of the videos); 35\% of the views are close-ups of one object, and the camera keeps at least 8\,cm from every object.
\emph{Rendering and labels.}
Each video has 36 frames at 6\,FPS ($640\times480$) with RGB, depth and instance segmentation; the box of every object is its object-frame box transformed by the simulated 6D pose, so the labels are exact.
The 20{,}000 scenes give 80{,}000 videos; scenes 0--399 (1{,}600 videos), with held-out assets, environment maps and floors, are kept for testing, and 78{,}400 videos with 1.22M tracks are used for training.

\paragraph{\model-Real-to-Sim.}
Each scene is built from text and rendered with Blender~4.5~\cite{blender}.
\emph{Scenes.}
A language model writes scene descriptions from a taxonomy of 157 indoor and outdoor scene types; for each description a text-to-image model (Qwen-Image~\cite{wu2025qwenimagetechnicalreport}) generates and edits two to four photorealistic reference views, which a vision-language model checks against the description.
A coding agent rebuilds the scene in Blender from openly licensed (mostly CC0) assets, and an independent reviewer model compares the result with the references and asks for up to three repairs.
\emph{Actors.}
Walkable areas, waypoints and seats are computed from the scene geometry and labelled by a language model, which then casts people, animals and vehicles from an asset library balanced across demographics and stages their activities; the plan is checked in code and by a reviewer model.
Captured motion clips are retargeted to the planned paths with planted feet, riders are attached with inverse kinematics and vehicles are driven in code; numeric checks and a visual review reject broken casts.
\emph{Cameras.}
Each cast is recorded by up to five cameras that are at least $60^\circ$ apart, each with one of five motions (static, pan, hand-held, dolly, orbit), and a camera is kept only if the targets are usefully visible on at least 70\% of its frames.
\emph{Rendering and labels.}
Videos are rendered with Cycles at $1280\times720$ and 12\,FPS (4--8\,s), with log-encoded metric depth.
The box of every object is the tight extent of its evaluated mesh along axes fixed to its root, so articulated people and animals get an amodal box per frame; each record carries the exact visible, in-image and occluded pixel counts from the render.
Besides the people, animals and vehicles we keep the static scene objects that are visible on at least 200 pixels of some frame and come within 40\,m of the camera while visible, at most eight per category in each video (those visible on the most frames, then the nearest), so that distant clutter such as rows of books, trees or parked cars does not dominate the supervision (69.9K of the 91.2K training tracks); presence is 1 when at least 200 pixels are visible and 0 when the object is outside the image or at least 95\% occluded.
The first release has 469 environments, 1{,}861 casts and 8{,}606 videos; the 12 environments whose number is divisible by 20 (250 videos) are held out, which leaves 8{,}356 training videos with 91.2K tracks.

\paragraph{Converted sources.}
Each existing source keeps its official annotation.
Where a dataset annotates boxes in the world frame (CA-1M, EmbodiedScan, Aria Digital Twin), the boxes are projected into every frame with the camera poses and the per-frame visibility is computed from the ground-truth depth, instead of relying on per-frame lists that miss or truncate objects.
For CA-1M we use the intrinsics of the ground-truth renderings rather than those of the RGB stream.
For HOI4D we correct a per-camera pixel offset between the RGB and depth streams, which we estimate by aligning depth and image edges.
Driving boxes are moved from the vehicle or global frame to each camera frame with the calibrations and ego poses.

\section{Details of the evaluation}
\label{sec:supp_eval}

\input{tables/supp_bench}

\input{tables/supp_sav_valtest}

\paragraph{Evaluation sets.}
We evaluate on two groups of datasets.
\emph{Seen datasets}: held-out videos of eight datasets whose training split is part of \dataset, covering in-the-wild video (SA-V, with our pseudo ground truth), hand--object interaction (HOI4D), indoor scans (CA-1M, EmbodiedScan), egocentric video (ADT), synthetic movies (SAIL-VOS\,3D) and driving (nuScenes, Waymo).
We use the full public validation split where one exists and otherwise all videos we hold out; no evaluation video, and no object instance held out by a benchmark, is used in 3D training.
For SA-V we use the official SA-V test split (val and test in \cref{tab:supp_sav_valtest}). These videos are not part of the SA-V training set, and none of our training data contains them. Their 3D boxes come from the same labelling pipeline as \model-SA-V (\cref{sec:supp_data}), with depth estimated from the video (VGGT-Omega), not from a sensor.
\emph{Unseen datasets}: four datasets of which no video is used in training: Objectron~\cite{ahmadyan2020objectronlargescaledataset} (object-centric captures), ARKitScenes~\cite{baruch2022arkitscenesdiverserealworlddataset} (indoor scans), Argoverse~2~\cite{wilson2023argoverse2generationdatasets} (driving) and the two test sets of DynOPETs~\cite{meng2025dynopetsversatilebenchmarkdynamic} (handheld and tabletop objects).
Single images of Objectron and ARKitScenes are part of Omni3D~\cite{brazil2023omni3dlargebenchmarkmodel}, on which WildDet3D and our image stage are trained.
CA-1M is annotated on ARKitScenes captures: our CA-1M training videos come from the ARKitScenes training fold and share no capture and no venue with the 110 ARKitScenes validation captures we evaluate on.
\Cref{tab:supp_bench} gives the size of each evaluation set.
HOI4D, Aria Digital Twin, EmbodiedScan and SAIL-VOS\,3D have no official split with public 3D ground truth for tracking; for them we hold out videos (and, for HOI4D, object instances) with a fixed rule and release the lists.
The means of \cref{tab:main} are over the datasets with real ground truth, and DynOPETs is the mean of its two test sets.
The SA-V boxes are our pseudo ground truth, built from the same depth that the RGB-D depth lifting uses, so SA-V is reported separately and not averaged.
Objectron has no benchmark depth, so every method uses RGB only there.

\paragraph{3D AUC.}
Each object is prompted with its 2D box on the first frame in which it is visible with a 3D annotation, and is then scored on every annotated frame after the prompt on a $\approx$2\,FPS grid.
A scored frame succeeds at threshold $\tau$ if the tracker outputs a 3D box whose IoU with the ground-truth box (full rotation, metric scale) is at least $\tau$; a missing box counts as a failure.
3D AUC averages the success over $\tau\in\{0.05,0.10,\dots,0.50\}$, the thresholds of the AP3D metric of Omni3D~\cite{brazil2023omni3dlargebenchmarkmodel}, then over frames, tracks and benchmarks.

\paragraph{3D IoU.}
The 3D IoU is the exact volume IoU of two oriented boxes: the intersection volume is the convex hull of the corners of each box inside the other and the intersections of the edges of each box with the faces of the other, so no box is approximated as axis-aligned.

\paragraph{Temporal metrics.}
The metrics of \cref{tab:ablation} compare the motion of the predicted box with that of the ground-truth box over consecutive scored frames of a track.
\emph{Rotation-rate error}: the geodesic angle between the predicted and the ground-truth frame-to-frame rotation, divided by the time step; RMS over a track, median over tracks.
Because a box can be described by several equivalent axis namings, the predicted increment is aligned to the naming that best matches its size before comparing.
\emph{Flips}: the fraction of consecutive frame pairs whose rotation increments differ by more than $45^\circ$.
\emph{Jitter}: the RMS error of the box-centre acceleration over three consecutive frames, divided by the box diagonal; median over tracks.

\paragraph{Baselines.}
\emph{2D track.} All baselines share one 2D track per object: the released SAM\,3.1 multiplex video predictor~\cite{carion2026sam3segmentconcepts}, prompted with the first-frame box (as two corner points) and propagated forward over the scored frames; its per-frame object score is the presence.
Without a text prompt the released predictor drops every tracked mask after the prompt frame, because it merges the tracker's masks into detector outputs that do not exist; we patch this merge to keep the tracker's masks and change nothing else.
\emph{Per-frame WildDet3D.} WildDet3D~\cite{huang2026wilddet3dscalingpromptable3d} is run on every frame, prompted with the tracked 2D box, with the same image resolution as our model; the RGB-D variant receives the benchmark depth.
The oracle variant replaces the tracked box with the ground-truth 2D box on every frame on which the object is visible.
\emph{Temporal smoothing.} We also smoothed the per-frame boxes of the RGB-D baseline over each track with the Kalman filter of WildDet3D's tracking demo, with its default parameters. The filter runs in camera coordinates on the 2\,FPS grid, so under camera motion it lags behind the object: the boxes become steadier but less accurate (mean 3D AUC 15.2 to 9.5 on the seen datasets, with the largest drops on the driving and indoor-scan videos). We therefore do not list it as a baseline in \cref{tab:main}.
\emph{Other open-vocabulary detectors.} DetAny3D~\cite{zhang2025detect3dwild} is prompted with the tracked box on every frame, from RGB. 3D-MOOD~\cite{yang20253dmoodlifting2d3d} is prompted with the class name; its detection that best overlaps the tracked box (2D IoU $\geq$ 0.5) is taken, and the frame has no box otherwise. OVMono3D-LIFT~\cite{yao2025openvocabularymonocular3d}, in its release that takes a depth map as input, lifts the tracked box from MoGe-2 depth in the RGB group and from the benchmark depth in the RGB-D group; on the driving datasets it receives MoGe-2 depth scaled to the sparse LiDAR, since it expects dense depth.
\emph{Depth lifting.} The tracked mask is back-projected with metric depth, outliers are removed with DBSCAN and a box is fitted to the largest cluster, with its vertical axis along gravity and the minimum-area footprint when the video gives gravity, and PCA axes otherwise (OVMono3D-GEO~\cite{yao2025openvocabularymonocular3d}). The RGB group uses MoGe-2~\cite{wang2025moge2accuratemonoculargeometry} depth with the benchmark intrinsics; the RGB-D group uses the benchmark depth, and MoGe-2 on Objectron, which has none.
\emph{Our 2D tracker} (\cref{tab:tracker_source,tab:supp_tracker}) is the mask-memory tracker \model is initialised from, run with its own presence and without any 3D training; per-frame WildDet3D then lifts its boxes as above.

\section{Additional results}
\label{sec:supp_results}

\subsection{Baselines for part of the benchmark}
\label{sec:supp_external}
\input{tables/tracker_source}

\input{tables_arxiv/supp_external}

\Cref{tab:closed_vocab} also gives per-frame WildDet3D on the same tracks, which is below \model in every block.
Three further methods apply only to some datasets (\cref{tab:supp_cutr,tab:supp_nus,tab:supp_f2g}).
All comparisons of \cref{tab:closed_vocab} use one protocol, on the objects each model covers: a prompted track takes the model's track (trackers) or the per-frame detection matched to the SAM\,3.1 track (detectors) that overlaps the prompt box within the first second, and every row of a block is scored on the same tracks.
The nuScenes block uses the seven classes of its tracking benchmark; the multi-camera rows use six cameras on nuScenes and seven on Argoverse~2.
Far3D is a detector trained on Argoverse~2 and matched per frame like the other detectors, Cube R-CNN~\cite{brazil2023omni3dlargebenchmarkmodel} is trained on Omni3D, which includes the training splits of Objectron and ARKitScenes, and no Argoverse~2 video is used to train \model.
CuTR~\cite{lazarow2024cubifyanythingscalingindoor}, a class-agnostic indoor 3D detector trained on CA-1M, is run on every frame of the indoor scans, with the gravity direction of the video; each track takes the detection whose 2D box best overlaps its SAM\,3.1 box.
On nuScenes we map the released validation results of two closed-vocabulary trackers to the prompted tracks: the camera tracking baseline of nuScenes (AB3DMOT~\cite{weng20203dmultiobjecttrackingbaseline} on MonoDIS~\cite{simonelli2019disentanglingmonocular3dobject} detections) and the multi-camera PF-Track~\cite{pang2023standingpastfuturespatiotemporal}.
F2G-Pose~\cite{zhang2026f2gposegeometryawarefoundationfeature}, a category-level RGB-D pose and size estimator, is run on every frame on the SAM\,3.1 masks; GenPose++~\cite{zhang2024omni6dposebenchmarkmodeluniversal}, the category-level estimator of Omni6DPose that F2G-Pose builds on, is run the same way on the hand--object sets. The other closed-vocabulary models of \cref{tab:supp_closed_vocab} (QD-3DT, MoMA-M3T, CC-3DT, Sparse4D\,v3 on nuScenes, Far3D on Argoverse~2, Cube R-CNN) are run from their released weights; their official metrics on the full validation sets match the published ones (\eg nuScenes AMOTA 0.312 and 0.434 for CC-3DT, 0.478 for Sparse4D\,v3).
With depth, CuTR is above per-frame WildDet3D on the same track on CA-1M and EmbodiedScan (14.2 vs.\ 10.9 on EmbodiedScan), but far below \model; both nuScenes trackers stay below \model (28.0 and 5.7 vs.\ 39.1), partly because they cover only seven classes.
F2G-Pose is the most accurate method on the close-range hand--object sets with accurate depth, HOI4D (93.5 vs.\ 85.9) and DynOPETs (98.0 vs.\ 85.7), where per-frame pose estimation from the object's depth points is very accurate; it is far below \model on the indoor scans and on Objectron. The released F2G-Pose model is trained on the synthetic SOPE images of Omni6DPose, not on HOI4D or DynOPETs.

\subsection{Ablations}
\label{sec:supp_ablation}
\input{tables/supp_ablation}

\Cref{tab:supp_ablation} gives per-benchmark results of \model and of the same run after each epoch of the video stage.

\paragraph{Designs of the 3D memory.}
We also trained three other designs of the 3D memory with the full schedule and compared them with our separate memory trained on the same data.
Adding a point-cloud branch or more point tokens to the separate 3D memory gives the same mean 3D AUC and the same temporal errors.
Storing the 3D state in the tracker's memory instead gives a 1.5 times higher rotation-rate error (25.5 vs.\ 17.0\,deg/s) and twice the flips (6.0\% vs.\ 3.1\%), close to the model without 3D memory; we keep the separate memory.

\paragraph{Ablation setup.}
All ablation runs start from the same image-stage checkpoint and use a short schedule (42K clips with all data, about 1/8 of the final model, batch 64, same learning-rate steps), and every source that is kept gets the same number of clips in each run.
They are evaluated on a fixed subset of the benchmark: all SA-V test and HOI4D videos and at most 135 videos of every other dataset.
In \cref{tab:data_ablation} the first row trains on the public sources of \dataset only, the next rows add \model-SA-V and -DROID and then \model-Kubric, and the last row adds \model-Real-to-Sim at sampling weight 0.05 on top of the clips of the other sources.
The component ablations (\cref{tab:ablation}) use the data of the third row, so their first row equals it; each row removes or replaces one component of the 3D head, and the three temporal errors are means over the eleven seen and unseen datasets.
The bottom rows of \cref{tab:ablation} evaluate the final model on the same subset.

\subsection{Qualitative results and failure modes}
\label{sec:supp_qual}

\paragraph{Qualitative examples.}
In \cref{fig:qualitative_full}a the objects are kept while the people walk with a moving camera (SA-V), the cars pass the ego vehicle (nuScenes), the camera circles two chairs or walks through a bathroom (Objectron, ARKitScenes), a hand lifts a kettle, turns it by about 120$^\circ$ and puts it on another table (HOI4D), and a camera is picked up and moved (DynOPETs); Objectron, ARKitScenes and DynOPETs are unseen in training.
In \cref{fig:qualitative_full}b, with the models and protocol of \cref{tab:closed_vocab}, the monocular tracker QD-3DT on nuScenes jumps to a car 14\,m further away at night, Far3D (seven cameras) on Argoverse~2 places the car ahead 6\,m too far, CuTR on EmbodiedScan predicts a bin about half its size, and Cube R-CNN on Objectron a camera box 2.5$\times$ too large.
The top view overlays the box footprints in that frame's camera, with depth pointing up and the ground truth filled.

\paragraph{Failure modes of the baselines.}
The following details complement \cref{sec:exp_main} (numbers from \cref{tab:main}); \cref{fig:supp_qualitative} shows all baselines on four videos.
\emph{Open-vocabulary detectors.} The text-prompted 3D-MOOD often has no detection on the prompted object outside the object-centric Objectron captures (47.9 there; 4.7 seen and 18.1 unseen overall), so the track is lost on those frames. The box-prompted DetAny3D is close to WildDet3D on Objectron (52.3 vs.\ 54.4) and DynOPETs (20.9 vs.\ 21.4) but far below it on HOI4D (5.2 vs.\ 24.8) and Waymo (2.2 vs.\ 13.8). OVMono3D-LIFT is the best baseline on Objectron (57.0) and ARKitScenes (19.2 from RGB) but weak on most other datasets (6.5 and 24.3 from RGB, 6.0 and 25.0 with depth): even with accurate depth it places objects outside its Omni3D training domain too close and too small (\eg HOI4D, 3.8 with depth).
\emph{Depth lifting} is better than \model on Aria Digital Twin (19.5 vs.\ 17.0) and close on SAIL-VOS\,3D (30.6 vs.\ 33.2).
\emph{Oracle 2D boxes.} With ground-truth 2D boxes, per-frame WildDet3D is above \model on Objectron's short single-object captures, whose images are in WildDet3D's training data (69.7 vs.\ 61.3), and on the indoor scans and Argoverse~2 (\eg ARKitScenes 66.4 vs.\ 37.0), where static objects leave and re-enter the view among many similar ones and the oracle is given the right object on every frame; it is far below \model on the videos with moving objects (HOI4D, DynOPETs, SAIL-VOS\,3D).
\emph{Hard datasets.} On Argoverse~2 more than half of the scored frames show cars beyond 50\,m; \model is better than per-frame WildDet3D within 20\,m but places distant cars too close, and LiDAR depth raises it from 8.8 to 12.0.
\emph{Closed-vocabulary models} (\cref{tab:closed_vocab}). On nuScenes, MonoDIS with AB3DMOT reaches 8.6 and CC-3DT 36.4 with its own detector (40.9 with BEVFormer detections). On indoor scans without depth \model reaches 22.4 against 8.9 for CuTR.

\section{Details of the robot experiments}
\label{sec:supp_robot}
\policy is the released GAM code~\cite{zhang2026groundedactionmodel3d} with its LIBERO-PRO and RoboTwin~2.0 configurations, in which the perception is replaced by \model; the action head, its inputs, the training recipe and the evaluation code are GAM's.

\input{tables/robot_libero_full}

\input{tables/robot_robotwin}

\input{tables/robot_robotwin50_full}

\paragraph{Observations.}
At the first frame of an episode \model detects each task object from its name and then tracks it, so no detector or point tracker runs on later frames.
The object names are GAM's: on LIBERO-PRO its released tables that map an instruction to up to four slots (two pick-and-place pairs); on RoboTwin its per-task slot names; when several objects share a name (\eg three blocks) the instances are assigned in a fixed image order, and for a few tasks the names are parsed from the instruction, as in the GAM release.
Each tracked object is converted to GAM's observation format (\cref{fig:policy_arch}): detection tokens from its 2D and 3D boxes and a point cloud back-projected from \model's predicted depth inside its mask (on RoboTwin the table plane is removed, as in GAM); the image tokens are the tracker features pooled on a $6\times6$ grid and kept inside the object boxes and the arm.
The simulator depth is not used by the perception.

\paragraph{Perception fine-tuning.}
The whole training setup follows GAM~\cite{zhang2026groundedactionmodel3d}. As in GAM, the perception is first adapted to the rendered domain of each simulator: we fine-tune \model alone, independently of any policy, on video clips rendered from the simulator with 2D boxes, 3D boxes and depth exported from the simulator state, plus text-prompted detection frames with the task object names, mixed with 10\% of real images.
The perception is then frozen, and the policies are trained on the clean demonstrations only.

\paragraph{Policy training.}
LIBERO-PRO: one policy for the 40 tasks on the 50 demonstrations per task, action chunks of 16 steps, global batch 512 (8 GPUs), learning rate $2\times10^{-4}$ with a cosine schedule over 19{,}800 steps; we use the checkpoint at step 6{,}600, the step of the released GAM policy.
RoboTwin: one policy per task on its 50 clean demonstrations, action chunks of 50 steps, 300 epochs, batch 192, learning rate $2\times10^{-4}$.
In both cases the policy receives no language input; the instruction enters only through the prompted objects.

\paragraph{Evaluation.}
LIBERO-PRO: 4 suites $\times$ 4 perturbations $\times$ 10 tasks, 50 rollouts per task (as in~\cite{zhang2026groundedactionmodel3d}), at most 300 steps (520 on LIBERO-10), with temporal ensembling of the action chunks.
A cell is the mean of its 10 task success rates, and the mean is over the 16 cells.
In the Goal-Obj cell the perturbed scene of ``put the wine bottle on the rack'' fails to load in the simulator (missing rack region); we count this task as 0.
RoboTwin: 100 rollouts per task in clean and in randomized scenes, with the unseen instructions of the benchmark.
Baseline numbers are as reported. LIBERO-PRO: NORA, MolmoAct, $\pi_0$, X-VLA, OpenVLA and $\pi_{0.5}$ (LIBERO-PRO leaderboard) and Flex-$\pi$ from~\cite{zhang2026groundedactionmodel3d}; OpenVLA-OFT, VLA-Adapter and SimVLA from~\cite{pahk2026habilisbrain0geometrychange}; QuoVLA from~\cite{wang2026actionworthpatchunified}; the others from their papers.
RoboTwin: from the official leaderboard and~\cite{zhang2026groundedactionmodel3d}; every listed method, including Fast-WAM~\cite{yuan2026fastwamworldactionmodels}, is trained on the 50 clean demonstrations per task, and results of methods trained with an additional 500 randomized demonstrations per task follow a different protocol and are not used.
\Cref{tab:libero_full} gives the LIBERO-PRO results per suite, \cref{tab:robotwin50_full} the RoboTwin results per task, and \cref{tab:robotwin} the seven RoboTwin tasks for which GAM released policies, where we also run the released GAM policies in our evaluation.

Against GAM, the largest gains are on the Goal ($+6.3$) and Long (LIBERO-10, $+12.4$) suites, whose scenes hold several similar objects; it is also better on Object and $2.8$ lower on Spatial (\cref{tab:libero_full}); on RoboTwin, methods co-trained on all tasks are better in clean scenes but fall below 27 in the randomized ones (\cref{tab:robotwin50}).
\Cref{fig:rollouts_full,fig:rollouts_supp} show LIBERO-PRO rollouts where GAM fails and \policy succeeds; the GAM rollouts are the released GAM policy run in our evaluation, with the same initial states.

\paragraph{Run time.}
\input{tables/robot_time}

\Cref{tab:robot_time} is measured on one H200 over 600 LIBERO-PRO control steps with the same simulator and policy; only the perception differs.

\section{Details of video editing with 3D boxes}
\label{sec:supp_videoedit}
\label{sec:videoedit}

\begin{figure*}[t]
\centering
\includegraphics[width=0.9\textwidth]{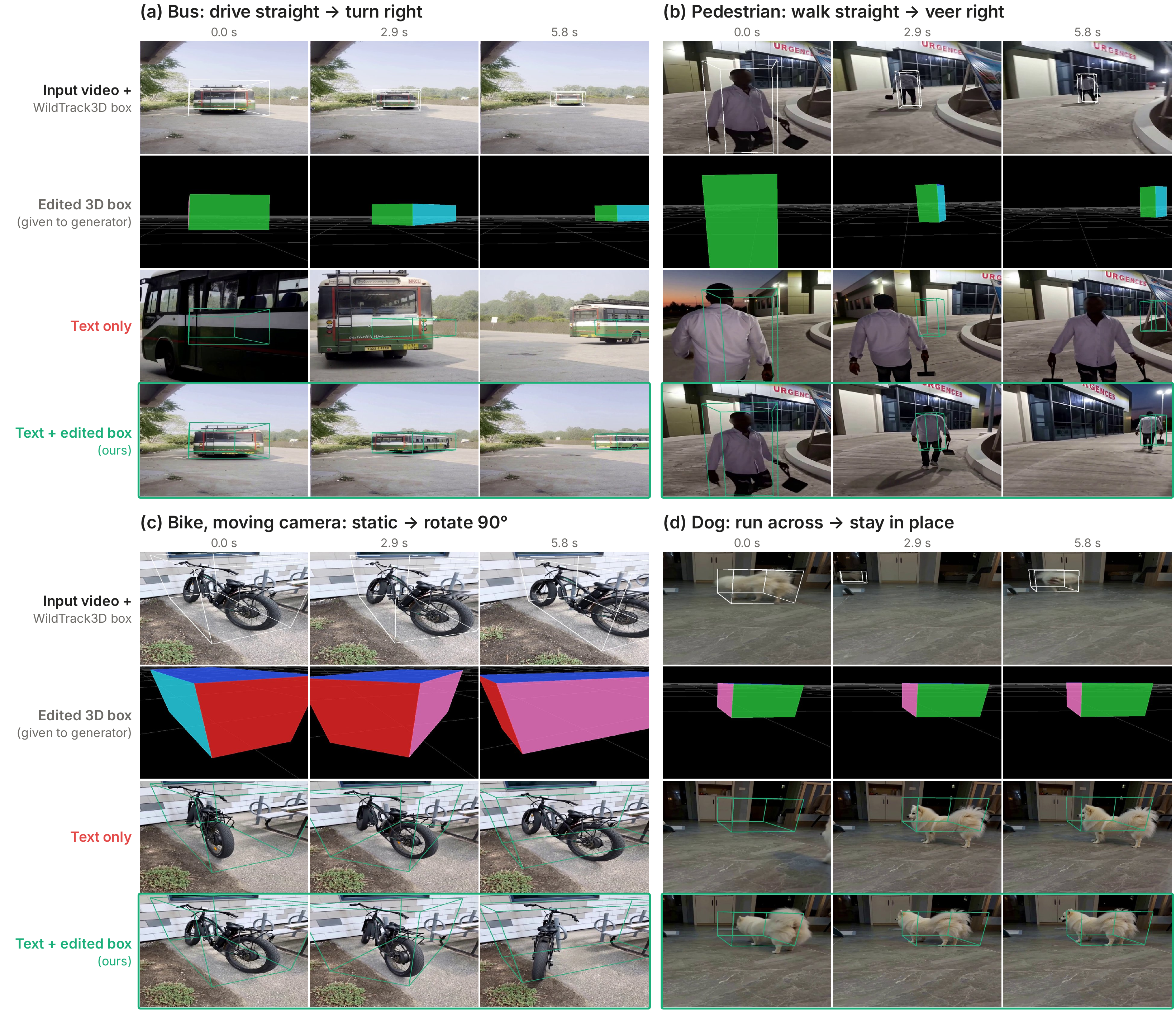}
\caption{\textbf{Editing object motion with 3D boxes}, more examples. Row 2 is the layout video the generator receives: the edited box rendered from the input camera trajectory on a ground grid over a black background. Green in rows 3--4: the edited box, projected for reference only (it is not drawn by the generator). The edits include rotation under a moving camera (c) and keeping a non-rigid object in place (d).}
\label{fig:videoedit_full}
\end{figure*}

\model turns an object in a video into a metric 3D box track, which can be edited directly: where, how far and how fast the object moves, and how it turns.
We edit the track (turn, stop, slow down, rotate), render the edited box as a layout video and give it, with the first frame, to an off-the-shelf video generator (MiniMax-H3~\cite{minimaxh3}); no model is trained.
Re-tracking the generated videos with \model, the object follows the edited box with 0.55 2D IoU, against 0.26 with a text prompt only (17 edits of 12 held-out videos, \cref{fig:videoedit_full}).

\input{tables/videoedit}

\paragraph{Setup.}
\model tracks the prompted object; we edit its 3D trajectory and render the edited box as a coloured cuboid from the input camera trajectory.
The generator, MiniMax-H3~\cite{minimaxh3} in its reference-to-video mode, receives the first frame, this layout video and a text prompt that describes the scene and the edited motion; the prompt says the box only marks where the object is and is not to be drawn.
The baseline is the same generator with the same first frame, seed and prompt, without the layout video.
Videos are generated at $1152\times768$, 141 frames, and resampled to the input grid (8\,fps, 47 frames) for evaluation.

\paragraph{Results.}
\Cref{tab:videoedit} re-tracks the edited object in every generated video with \model.
On the frames where the edit departs from the original motion, box conditioning reaches 0.496 2D IoU while text only (0.151) is close to ignoring the edit (0.105); 11 of 17 edits exceed 0.5, against 3 for text only.
Image quality does not drop (VBench subject consistency 0.936 vs.\ 0.916).
Edits fail when the object is small and distant, when the edited box leaves the frame, and for translations of a few decimetres, which the generator renders as a camera pan.

\section{Details of related work}
\label{sec:supp_related}
\model builds on top of architectural designs that have worked well for 3D detection, video tracking, including incorporating memory modules.

\paragraph{Promptable video segmentation.}
Semi-supervised video object segmentation follows an object given its mask on one frame.
Space-time memory networks~\cite{oh2019videoobjectsegmentationusing} store features and masks of past frames and read them with attention; XMem~\cite{cheng2022xmemlongtermvideoobject} organises the memory into stores of different lifetimes for long videos, and Cutie~\cite{cheng2024puttingobjectvideoobject} adds object-level queries that make the read robust to distractors.
SAM\,2~\cite{ravi2024sam2segmentimages} turns this design into a promptable model trained on SA-V, which segments any object from a point, box or mask prompt and keeps it through occlusion with a memory of mask features and object pointers; SAM\,3~\cite{carion2026sam3segmentconcepts} adds concept prompts and a presence prediction.
These models answer \emph{which pixels} belong to the object, in every frame.
Our tracker is initialised from this line of work and keeps its 2D memory unchanged in role; what we add is \emph{where the object is in 3D}, with a second memory that stores geometry instead of appearance (\cref{sec:design}).

\paragraph{Single-image 3D detection.}
Omni3D~\cite{brazil2023omni3dlargebenchmarkmodel} unified indoor and outdoor datasets and trained one detector for a fixed label set, and Cubify Anything~\cite{lazarow2024cubifyanythingscalingindoor} scaled exhaustive indoor box annotation.
Open-vocabulary detectors remove the label set: OVMono3D~\cite{yao2025openvocabularymonocular3d} lifts the boxes of an open-vocabulary 2D detector, 3D-MOOD~\cite{yang20253dmoodlifting2d3d} and DetAny3D~\cite{zhang2025detect3dwild} train promptable 3D heads on top of 2D foundation features, and WildDet3D~\cite{huang2026wilddet3dscalingpromptable3d} accepts text, box and point prompts with optional depth input and is trained on in-the-wild images.
All of them take one image.
Applied to a video they re-estimate every frame independently, so the size and orientation of the same object change from frame to frame and an occluded or truncated view is predicted from what that frame shows alone; this combination, on top of a 2D tracker, is our main baseline (\cref{tab:main}).
Our 3D head keeps the box parameterisation and the camera- and depth-aware tokens of this line of work and adds the 3D memory and the depth anchor.

\paragraph{3D multi-object tracking.}
Tracking-by-detection methods associate per-frame 3D detections: AB3DMOT~\cite{weng20203dmultiobjecttrackingbaseline} with a 3D Kalman filter and box overlap, and Mono3DT~\cite{hu2019jointmonocular3dvehicle}, QD-3DT~\cite{hu2021monocularquasidense3dobject}, MoMA-M3T~\cite{huang2023delvingmotionawarematchingmonocular} and CC-3DT~\cite{fischer2022cc3dtpanoramic3dobject} with learned appearance and motion models, the last across the cameras of a rig.
In these methods time enters after the boxes are predicted, through box parameters and embeddings.
Query-based trackers put time inside the detector: PF-Track~\cite{pang2023standingpastfuturespatiotemporal}, StreamPETR~\cite{wang2023exploringobjectcentrictemporalmodeling}, Sparse4D~\cite{lin2023sparse4dv2recurrenttemporal,lin2023sparse4dv3advancingendtoend} and Far3D~\cite{jiang2023far3dexpandinghorizonsurroundview} propagate object queries from frame to frame and move them with the ego-motion.
This is the closest design to ours, but these models are trained per dataset for a fixed set of driving classes, need a calibrated multi-camera rig and known ego-motion, and detect all objects of their classes; none follows an object given by a prompt.
Our memory entries stay in the camera frame of the frame that wrote them, so no camera pose is needed, and the object is defined by a prompt, not by a class.

\paragraph{Object pose estimation and tracking.}
Instance-level 6D pose trackers follow a known object: se(3)-TrackNet~\cite{wen2020se3tracknetdatadriven6dpose} and FoundationPose~\cite{wen2024foundationposeunified6dpose} need its CAD model or a few reference images, and BundleTrack~\cite{wen2021bundletrack6dposetracking} and BundleSDF~\cite{wen2023bundlesdfneural6doftracking} remove the model but need RGB-D video.
Category-level methods~\cite{zhang2024omni6dposebenchmarkmodeluniversal,zhang2026f2gposegeometryawarefoundationfeature,lee2023ttacopetesttimeadaptationcategorylevel} drop the instance model but need depth and a category seen in training.
We predict an oriented box instead of a full pose, from monocular RGB with depth as an optional input, for an object of any category given only a 2D prompt; \cref{tab:closed_vocab} compares with these models on their own domains.

\paragraph{Scene geometry and point tracking.}
Monocular metric depth~\cite{yang2024depthanythingunleashingpower,piccinelli2024unidepthuniversalmonocularmetric,wang2025moge2accuratemonoculargeometry,tan2026maskeddepthmodelingspatial} and feed-forward reconstruction~\cite{wang2025vggtvisualgeometrygrounded} recover the geometry of a scene, but not which part of it is one object or how large and how oriented that object is.
Our depth network and our pseudo-label pipelines build on them.
Point trackers~\cite{karaev2024cotracker3simplerbetterpoint} follow individual points through a video; they give correspondences on the visible surface, not the extent or the orientation of an object, and lose the object when the tracked points are occluded.

\paragraph{Videos with 3D object annotations.}
Videos with 3D boxes or object poses exist only for separate domains, each with its own cameras, categories and box conventions: driving, recorded from a vehicle rig with LiDAR~\cite{caesar2020nuscenesmultimodaldatasetautonomous,sun2020scalabilityperceptionautonomousdriving,wilson2023argoverse2generationdatasets}; indoor scans of static rooms~\cite{baruch2022arkitscenesdiverserealworlddataset,wang2023embodiedscanholisticmultimodal3d,lazarow2024cubifyanythingscalingindoor}; object-centric captures of a single static object~\cite{ahmadyan2020objectronlargescaledataset,guo2023handaldatasetrealworldmanipulable}; egocentric and hand--object video recorded in instrumented spaces~\cite{pan2023ariadigitaltwinnew,liu2024hoi4d4degocentricdataset,zhan2024oakink2datasetbimanualhandsobject,liu2024tacobenchmarkinggeneralizablebimanual,formhoi,meng2025dynopetsversatilebenchmarkdynamic}; and synthetic scenes~\cite{hu2021sailvos3dsyntheticdataset,greff2022kubricscalabledatasetgenerator}.
Large in-the-wild and robot collections such as SA-V~\cite{ravi2024sam2segmentimages} and DROID~\cite{khazatsky2025droidlargescaleinthewildrobot} have masks or robot states but no 3D object annotation.
\dataset converts ten of these sources to one format and adds four new sets (\cref{sec:data}).

\section{Limitations}
\label{sec:supp_limits}
\model relies on the video tracker for the identity of an object: when the tracker switches to a similar object, or loses an object that leaves the view and re-enters it, the 3D box follows.
Its distance is predicted relative to the depth observed on the object, so it is most accurate with sensor depth and less accurate for distant objects seen from RGB alone.
The 3D memory covers the last eight frames in which the object was present and does not bridge long occlusions.
Finally, the model runs at about 4 frames per second on one H200 GPU (255\,ms per frame), which suffices for the 2\,FPS evaluation and for the robot policies we test, but not for high-rate control.

%% file: tables_arxiv/supp_train.tex
\begin{table*}[t]
\centering
\footnotesize
\setlength{\tabcolsep}{5pt}
\resizebox{\linewidth}{!}{\begin{tabular}{@{}l p{0.25\textwidth} p{0.26\textwidth} p{0.33\textwidth}@{}}
\toprule
 & Mask-memory tracker & Image stage & Video stage \\
\midrule
Data & SA-V train (50{,}583 videos) & WildDet3D image data + 10\% \dataset frames & \dataset + 15\% image steps \\
Sample & 8 frames, $\le$16 objects & 1 image & 8 frames at 2\,FPS, $\le$16 objects \\
Batch & 16 & 128 & 256 (32 GPUs $\times$ 8 accumulation) \\
Length & 2 rounds $\times$ 3 epochs (9{,}480 steps each) & 12 epochs (22{,}188 steps) & 4 $\times$ (348 video + 61 image steps) = 1{,}636 \\
Optimiser & AdamW, wd 0.1 & AdamW, wd $10^{-4}$ & AdamW, wd $10^{-4}$ \\
Learning rate & $5\times10^{-7}$ (round 2: box readout $10^{-4}$), cosine & $10^{-4}$ & $3\times10^{-4}$ \\
Warm-up & -- & 1{,}000 steps & 100 steps \\
Decay & cosine to $0.1\times$ & $\times0.1$ at epochs 6, 9 & $\times0.1$ at epochs 2, 3 \\
Trained & tracker memory, decoders, box readout (image encoder frozen) & ViT blocks 29--32, tracker heads ($\times0.1$); WildDet3D heads (depth network frozen) & ViT blocks 29--32 and necks ($\times0.1$), tracker, detector (image steps), 3D head and memory; depth net: last 3 blocks ($\times1/300$), neck and heads ($\times1/30$) \\
Gradient clip & 0.1 & 0.1 & 0.1 \\
Precision & bf16 & bf16 (depth network fp32) & bf16 \\
Hardware & 8 H200, $\approx$10\,h & 32 H200, $\approx$20\,h & 32 H200, $\approx$12\,h \\
\bottomrule
\end{tabular}}
\caption{\textbf{Training settings.} The mask-memory tracker is trained from the released SAM\,3.1 by distillation; the image stage follows WildDet3D~\cite{huang2026wilddet3dscalingpromptable3d}; the video stage takes the tracker and the depth network from the image stage (initialisation in \cref{sec:supp_impl}). Times are wall-clock and include evaluation and restarts.}
\label{tab:supp_train}
\end{table*}

%% file: tables/supp_loss.tex
\begin{table}[t]
\centering
\footnotesize
\setlength{\tabcolsep}{4pt}
\resizebox{\linewidth}{!}{%
\begin{tabular}{lll}
\toprule
Loss & Form & Weight \\
\midrule
Mask & focal + dice + IoU (SAM) on frames with a mask & 20 / 1 / 1 \\
Presence & binary cross-entropy, every frame & 1 \\
\midrule
Projected centre & L1 on the offset from the 2D box (px/10) & 1 \\
Depth & L1 on $2\log z$ & 5 \\
Size & L1 on $2\log\mathbf{s}$, clip-consistent axis naming & 1 \\
Rotation & L1 on the 6D rotation, clip-consistent naming & 1 \\
3D quality & focal loss to $0.7\,q_{\text{depth}}+0.3\,\text{IoU}_{3D}$ & 20 \\
Relative motion & L1 on changes over $k\in\{1,2,4\}$ frames & 0.5 \\
\midrule
Depth network & WildDet3D depth losses: L1 1, SILog 0.5, & 5 \\
 & \quad affine-inv.\ global 1, local 1, edge 1, & \\
 & \quad validity 0.1, camera rays 1 & \\
\bottomrule
\end{tabular}}
\caption{\textbf{Losses of the video stage.} The box losses (middle) are taken on frames whose 3D box is stored rather than interpolated; centre, depth, size and rotation are normalised by the number of object-frames with a visible 2D box. Image steps use the losses of the image stage (with box-depth weight 5) and the depth-network losses.}
\label{tab:supp_loss}
\end{table}

%% file: tables/data_sources.tex
\begin{table*}[t]
\centering
\small
\setlength{\tabcolsep}{4pt}
\resizebox{\linewidth}{!}{%
\begin{tabular}{llrrrrrrrrl}
\toprule
Source & Domain & Videos & Tracks & Frames & Hours & Categories & \makecell{Moving\\objects} & \makecell{Moving\\camera} & Weight & 3D boxes from \\
\midrule
\rowcolor{oursbg}\model-SA-V~\cite{ravi2024sam2segmentimages} & In the wild & 46\,724 & 129\,023 & 3\,895\,723 & 178 & 5.0K & 62\% & 73\% & 0.30 & WildDet3D + metric VGGT-Omega (pseudo) \\
\rowcolor{oursbg}\model-DROID~\cite{khazatsky2025droidlargescaleinthewildrobot} & Robot & 50\,610 & 50\,610 & 12\,221\,534 & 225 & 801 & 61\% & 33\% & 0.12 & stereo depth + calibrated cameras \\
\rowcolor{oursbg}\model-Kubric~\cite{greff2022kubricscalabledatasetgenerator} & Synthetic & 78\,400 & 1\,220\,288 & 2\,822\,400 & 127 & 4.6K & 6\% & 67\% & 0.10 & renderer (6D pose, metric size) \\
\rowcolor{oursbg}\model-Real-to-Sim & Simulated scenes & 8\,356 & 91\,184 & 584\,904 & 13 & 1.0K & 5\% & 60\% & 0.05 & renderer (evaluated mesh, metric) \\
\midrule
CA-1M~\cite{lazarow2024cubifyanythingscalingindoor} & Indoor scan & 3\,157 & 380\,569 & 2\,038\,496 & 59 & 3.0K & 0\% & 100\% & 0.05 & laser-scan annotation \\
EmbodiedScan~\cite{wang2023embodiedscanholisticmultimodal3d} & Indoor scan & 1\,857 & 59\,373 & 374\,343 & 35 & 255 & 0\% & 100\% & 0.03 & human annotation on scans \\
Aria Digital Twin~\cite{pan2023ariadigitaltwinnew} & Egocentric & 214 & 49\,406 & 121\,301 & 6 & 116 & 2\% & 100\% & 0.01 & digital twin \\
Waymo~\cite{sun2020scalabilityperceptionautonomousdriving} & Driving & 2\,390 & 91\,449 & 237\,339 & 13 & 4 & 41\% & 95\% & 0.07 & LiDAR annotation \\
nuScenes~\cite{caesar2020nuscenesmultimodaldatasetautonomous} & Driving & 4\,114 & 112\,667 & 165\,315 & 22 & 23 & 33\% & 93\% & 0.10 & LiDAR annotation \\
HOI4D~\cite{liu2024hoi4d4degocentricdataset} & Hand--object & 1\,044 & 1\,044 & 313\,200 & 6 & 7 & 77\% & 76\% & 0.02 & annotated object poses \\
FORM-HOI~\cite{formhoi} & Hand--object & 16\,540 & 16\,540 & 12\,590\,252 & 116 & 61 & 84\% & 0\% & 0.07 & object poses \\
OakInk2~\cite{zhan2024oakink2datasetbimanualhandsobject} & Hand--object & 2\,508 & 12\,076 & 4\,018\,524 & 37 & 93 & 53\% & 24\% & 0.04 & motion capture \\
TACO~\cite{liu2024tacobenchmarkinggeneralizablebimanual} & Hand--object & 20\,483 & 40\,966 & 3\,206\,529 & 30 & 20 & 44\% & 4\% & 0.07 & motion capture \\
SAIL-VOS 3D~\cite{hu2021sailvos3dsyntheticdataset} & Synthetic & 1\,900 & 34\,350 & 63\,743 & 2 & 26 & 8\% & 40\% & 0.02 & game engine \\
\midrule
\dataset &  & 238\,297 & 2\,289\,545 & 42\,653\,603 & 869 & 12.1K & 13\% & 52\% & 1.05 &  \\
\bottomrule
\end{tabular}}
\caption{\textbf{Sources of \dataset.} Training videos, object tracks and frames per source after removing every evaluation video and held-out object instance. Existing sources have either many static objects (indoor scans) or moving objects of few categories (driving, hand--object); our four sets (shaded) add moving objects of open vocabulary. Weight is the sampling weight of the source in the video stage (a clip is drawn from a source with probability proportional to it). Hours, categories, moving objects and moving cameras are defined in the text; for the sets we build, the citation refers to the source videos or the renderer.}
\label{tab:data}
\end{table*}

%% file: tables/supp_pl_quality.tex
\begin{table}[t]
\centering
\footnotesize
\setlength{\tabcolsep}{2.8pt}
\begin{tabular}{l|ccc|c}
\toprule
Boxes & HOI4D & COPE119 & UOPE56 & Mean \\
\midrule
Per-frame WildDet3D & 23.8 & 36.3 & 31.2 & 30.5 \\
+ depth-consistent scale & 72.7 & 80.5 & 75.7 & 76.3 \\
\rowcolor{oursbg}+ world-frame smoothing (ours) & 73.6 & 85.0 & 81.8 & 80.1 \\
\bottomrule
\end{tabular}
\caption{\textbf{Accuracy of the SA-V labelling pipeline given sensor depth} (3D AUC against human 3D boxes; HOI4D and the two DynOPETs sets). The pipeline is run on benchmark videos with human 3D boxes, with the human masks and category names in place of the SA-V masklets and VLM labels, and the sensor depth and calibrated intrinsics in place of the predicted ones; each stage is scored with the benchmark protocol.}
\label{tab:pl_quality}
\end{table}

%% file: tables/supp_droid_quality.tex
\begin{table*}[t]
\centering
\footnotesize
\setlength{\tabcolsep}{5pt}
\begin{tabular}{l|rr|cc|cc}
\toprule
Check & Segments & Frames & 3D AUC & Median & IoU$\geq$0.5 & Centre dev. \\
\midrule
Carried: fixed relative to the gripper & 9{,}748 & 692K & 84.5 & 92.2 & 70.2\% & 0.6\,cm \\
Not yet touched: static in the world & 16{,}792 & 2.0M & 88.3 & 99.4 & 80.2\% & 0.3\,cm \\
\bottomrule
\end{tabular}
\caption{\textbf{Consistency of the \model-DROID labels with the recorded robot state.} Each frame's box is scored against the medoid box of its segment, in the end-effector frame (carried) or the world frame (not yet touched), with the benchmark protocol (3D AUC over IoU thresholds $0.05,\dots,0.50$). Median: median segment; IoU$\geq$0.5: share of frames; Centre dev.: median distance of the box centre from the segment's median centre. A constant error, such as a wrong mesh scale, is not detected.}
\label{tab:droid_quality}
\end{table*}

%% file: tables/supp_bench.tex
\begin{table}[t]
\centering
\footnotesize
\setlength{\tabcolsep}{4pt}
\resizebox{\linewidth}{!}{%
\begin{tabular}{llrrr}
\toprule
Benchmark & Split & Videos & Tracks & Frames \\
\midrule
\multicolumn{5}{l}{\textit{Seen datasets, held-out videos}} \\
SA-V$^\dagger$ & test & 89 & 141 & 5\,104 \\
HOI4D & val & 130 & 130 & 5\,460 \\
CA-1M & val & 108 & 12\,441 & 1\,361\,107 \\
EmbodiedScan & heldout & 100 & 2\,986 & 428\,656 \\
ADT & heldout & 22 & 4\,232 & 638\,595 \\
SAIL-VOS 3D & heldout & 552 & 8\,336 & 55\,484 \\
nuScenes & val & 880 & 18\,699 & 227\,455 \\
Waymo & val & 605 & 22\,642 & 542\,648 \\
\midrule
\multicolumn{5}{l}{\textit{Datasets unseen in training}} \\
Objectron & test & 2\,870 & 3\,338 & 57\,139 \\
ARKitScenes & val & 117 & 1\,151 & 157\,831 \\
Argoverse 2 & val & 150 & 7\,005 & 141\,570 \\
DynOPETs COPE119 & cope119\_test & 35 & 35 & 2\,802 \\
DynOPETs UOPE56 & uope56 & 40 & 40 & 3\,224 \\
\bottomrule
\end{tabular}}
\caption{\textbf{Evaluation sets} of \cref{tab:main}; Frames: scored object-frames. $^\dagger$pseudo ground truth. Seen datasets use their full public validation or test split (SA-V: the official SA-V test split, with our pseudo ground truth; HOI4D, EmbodiedScan, ADT and SAIL-VOS\,3D: videos and, for HOI4D, object instances we hold out from training). Objectron: 2\,870 of the 2\,912 test videos (42 with broken raw data or no promptable object are excluded). ARKitScenes: a fixed subset of 110 of the 549 validation scenes, evenly spaced by scene id (117 videos, as some scenes are split in two).}
\label{tab:supp_bench}
\end{table}

%% file: tables/supp_sav_valtest.tex
\begin{table}[t]
\centering
\footnotesize
\setlength{\tabcolsep}{4pt}
\resizebox{\linewidth}{!}{%
\begin{tabular}{ll|cc}
\toprule
Input & Method & Val & Test \\
\midrule
\multicolumn{4}{l}{\textit{Promptable 3D tracking (\cref{tab:main})}} \\
RGB & SAM\,3.1 + 3D-MOOD & 1.9 & 1.7 \\
 & SAM\,3.1 + DetAny3D & 4.6 & 4.8 \\
 & SAM\,3.1 + WildDet3D & 8.4 & 9.4 \\
 & SAM\,3.1 + OVMono3D (MoGe-2) & 4.4 & 6.1 \\
 & SAM\,3.1 + MoGe-2 lifting & 7.7 & 9.8 \\
\rowcolor{oursbg}  & \model (ours) & 15.7 & 19.4 \\
\midrule
RGB-D & SAM\,3.1 + WildDet3D & 12.2 & 14.0 \\
 & SAM\,3.1 + OVMono3D$^\ddagger$ & 5.9 & 6.0 \\
 & SAM\,3.1 + depth lifting$^\ddagger$ & 24.6 & 26.5 \\
\rowcolor{oursbg}  & \model (ours) & 48.4 & 48.4 \\
\midrule
\textcolor{gray}{oracle (RGB-D)} & \textcolor{gray}{GT 2D boxes + WildDet3D} & \textcolor{gray}{21.1} & \textcolor{gray}{20.2} \\
\midrule
\multicolumn{4}{l}{\textit{Ablations (\cref{tab:ablation}), RGB-D}} \\
\rowcolor{oursbg} \multicolumn{2}{l|}{\model (short schedule)} & 37.0 & 38.6 \\
\multicolumn{2}{l|}{\quad (D2) w/o 3D memory} & 35.7 & 39.3 \\
\multicolumn{2}{l|}{\quad (D3) w/o depth in the tokens and the query} & 36.0 & 39.0 \\
\multicolumn{2}{l|}{\quad (D4) w/o depth anchor} & 20.9 & 21.9 \\
\multicolumn{2}{l|}{\quad (D4) depth anchor from the box, not the mask} & 31.5 & 33.9 \\
\multicolumn{2}{l|}{\quad w/o mask conditioning} & 35.5 & 37.8 \\
\rowcolor{oursbg} \multicolumn{2}{l|}{\model (final, full schedule)} & 48.4 & 48.4 \\
\multicolumn{2}{l|}{\quad (D2) 3D memory off at inference} & 44.7 & 45.7 \\
\bottomrule
\end{tabular}}
\caption{\textbf{SA-V val and test} (3D AUC). Official SA-V val and test splits (91 and 89 videos, 148 and 141 tracks); pseudo ground truth from our SA-V labelling pipeline. The other tables report test.}
\label{tab:supp_sav_valtest}
\end{table}

%% file: tables/tracker_source.tex
\begin{table}[t]
\centering
\footnotesize
\setlength{\tabcolsep}{4pt}
\begin{tabular}{l|ccc}
\toprule
2D track + 3D (RGB-D) & Seen & Unseen & All \\
\midrule
SAM\,3.1 + WildDet3D & 15.2 & 28.0 & 19.9 \\
Our 2D tracker + WildDet3D & 16.9 & 31.5 & 22.2 \\
\textcolor{gray}{GT 2D boxes + WildDet3D} & \textcolor{gray}{28.0} & \textcolor{gray}{46.1} & \textcolor{gray}{34.6} \\
\rowcolor{oursbg} \model (ours) & \textbf{37.4} & \textbf{49.0} & \textbf{41.6} \\
\bottomrule
\end{tabular}
\caption{\textbf{2D tracking vs.\ 3D estimation} (mean 3D AUC, RGB-D). Better 2D tracks, even ground-truth 2D boxes (gray), leave per-frame lifting below \model. Per-dataset numbers in \cref{tab:supp_tracker}.}
\label{tab:tracker_source}
\end{table}

%% file: tables_arxiv/supp_external.tex
\begin{table}[t]
\centering
\footnotesize
\setlength{\tabcolsep}{3pt}
\resizebox{\linewidth}{!}{%
\resizebox{\linewidth}{!}{\begin{tabular}{l|ccc}
\toprule
Method & CA-1M & EmbScan & ARKit \\
\midrule
CuTR (RGB) & 6.7 & 3.8 & 16.2 \\
SAM\,3.1 + WildDet3D (RGB) & 6.8 & 7.1 & 17.3 \\
\rowcolor{oursbg} \model (RGB) & 12.8 & 22.7 & 31.8 \\
CuTR (RGB-D) & 13.8 & 14.2 & 19.6 \\
SAM\,3.1 + WildDet3D (RGB-D) & 9.5 & 10.9 & 20.7 \\
\rowcolor{oursbg} \model (RGB-D) & \textbf{24.1} & \textbf{35.2} & \textbf{37.0} \\
\bottomrule
\end{tabular}}}
\caption{\textbf{Indoor 3D detector} (3D AUC). CuTR~\cite{lazarow2024cubifyanythingscalingindoor}, a class-agnostic indoor 3D detector trained on CA-1M, run on every frame; each track takes the detection whose 2D box best overlaps the SAM\,3.1 track box (2D IoU $\geq$ 0.5), otherwise it is absent on that frame.}
\label{tab:supp_cutr}
\end{table}

\begin{table}[t]
\centering
\footnotesize
\setlength{\tabcolsep}{3pt}
\resizebox{\linewidth}{!}{%
\resizebox{\linewidth}{!}{\begin{tabular}{l|c}
\toprule
Method & nuScenes \\
\midrule
MonoDIS + AB3DMOT (camera, 7 classes) & 5.7 \\
PF-Track (6 cameras, 7 classes) & 28.0 \\
SAM\,3.1 + WildDet3D (RGB) & 18.4 \\
\rowcolor{oursbg} \model (RGB) & 30.1 \\
SAM\,3.1 + WildDet3D (RGB-D) & 19.9 \\
\rowcolor{oursbg} \model (RGB-D) & \textbf{39.1} \\
\bottomrule
\end{tabular}}}
\caption{\textbf{Closed-vocabulary trackers on nuScenes} (3D AUC). Released validation results of a monocular tracker (AB3DMOT~\cite{weng20203dmultiobjecttrackingbaseline} on MonoDIS~\cite{simonelli2019disentanglingmonocular3dobject} detections, the nuScenes camera tracking baseline) and a multi-camera tracker (PF-Track~\cite{pang2023standingpastfuturespatiotemporal}). A prompted track takes the tracker\textquotesingle s track that overlaps the prompt box (2D IoU $\geq$ 0.5) and follows its identity. Both trackers cover the seven nuScenes tracking classes only; here tracks of other classes count as failures (seven-class comparison in \cref{tab:closed_vocab}).}
\label{tab:supp_nus}
\end{table}

\begin{table*}[t]
\centering
\footnotesize
\setlength{\tabcolsep}{5pt}
\resizebox{\linewidth}{!}{\begin{tabular}{l|ccccccc}
\toprule
Method & HOI4D & CA-1M & EmbScan & ADT & Objectron & ARKit & DynOPETs \\
\midrule
GenPose++ & 88.0 & -- & -- & -- & -- & -- & 95.3 \\
F2G-Pose & \textbf{93.5} & 13.9 & 12.7 & 12.7 & 15.6 & 12.7 & \textbf{98.0} \\
SAM\,3.1 + depth lifting & 74.8 & 18.5 & 14.3 & \textbf{19.5} & 16.0 & 13.8 & 81.7 \\
SAM\,3.1 + WildDet3D (RGB-D) & 37.6 & 9.5 & 10.9 & 4.4 & 54.4 & 20.7 & 28.3 \\
\rowcolor{oursbg} \model (RGB-D) & 85.9 & \textbf{24.1} & \textbf{35.2} & 17.0 & \textbf{61.3} & \textbf{37.0} & 85.7 \\
\bottomrule
\end{tabular}}
\caption{\textbf{Category-level RGB-D pose estimation} (3D AUC). GenPose++~\cite{zhang2024omni6dposebenchmarkmodeluniversal} (run on the hand--object sets only, -- elsewhere) and F2G-Pose~\cite{zhang2026f2gposegeometryawarefoundationfeature} estimate the rotation, translation and metric size of an object from RGB-D and its mask, per frame, on the SAM\,3.1 masks; it needs depth (MoGe-2 depth on Objectron). On close-range hand--object data with accurate depth (HOI4D, DynOPETs) per-frame pose estimation from the depth points is very accurate; on indoor scans and Objectron \model is better.}
\label{tab:supp_f2g}
\end{table*}

\begin{table*}[t]
\centering
\footnotesize
\setlength{\tabcolsep}{2.2pt}
\resizebox{\linewidth}{!}{\begin{tabular}{l|cccccccccccc}
\toprule
Method & SA-V$^\dagger$ & HOI4D & CA-1M & EmbScan & ADT & SAIL-VOS & nuScenes & Waymo & Objectron & ARKit & AV2 & DynOPETs \\
\midrule
SAM\,3.1 + WildDet3D & 14.0 & 37.6 & 9.5 & 10.9 & 4.4 & 10.5 & 19.9 & 14.0 & 54.4 & 20.7 & 8.6 & 28.3 \\
Our 2D tracker + WildDet3D & 17.7 & 38.0 & 10.7 & 16.4 & 5.0 & 10.1 & 21.8 & 15.9 & \textbf{64.7} & 23.7 & 9.4 & 28.3 \\
\textcolor{gray}{GT 2D boxes + WildDet3D} & \textcolor{gray}{20.2} & \textcolor{gray}{38.1} & \textcolor{gray}{30.6} & \textcolor{gray}{42.6} & \textcolor{gray}{11.4} & \textcolor{gray}{11.7} & \textcolor{gray}{35.8} & \textcolor{gray}{26.1} & \textcolor{gray}{69.7} & \textcolor{gray}{66.4} & \textcolor{gray}{20.0} & \textcolor{gray}{28.3} \\
\rowcolor{oursbg} \model (ours) & \textbf{48.4} & \textbf{85.9} & \textbf{24.1} & \textbf{35.2} & \textbf{17.0} & \textbf{33.2} & \textbf{39.1} & \textbf{27.4} & 61.3 & \textbf{37.0} & \textbf{12.0} & \textbf{85.7} \\
\bottomrule
\end{tabular}}
\caption{\textbf{2D tracking vs.\ 3D estimation}, per dataset (3D AUC, RGB-D; means in \cref{tab:tracker_source}).}
\label{tab:supp_tracker}
\end{table*}

%% file: tables/supp_ablation.tex
\begin{table*}[t]
\centering
\small
\setlength{\tabcolsep}{4pt}
\resizebox{\linewidth}{!}{%
\begin{tabular}{l|cccccccccc|c|cc}
\toprule
Variant & SA-V$^\dagger$ & HOI4D & Objectron & ARKit & CA-1M & EmbScan & ADT & SAIL-VOS & nuScenes & Waymo & Mean & Rot. & Flip \\
\midrule
\rowcolor{oursbg} \model & 48.3 & 85.9 & 61.3 & 55.6 & 30.1 & 42.1 & 20.6 & 42.9 & 42.9 & 30.9 & 46.1 & 16.9 & 3.1 \\
\midrule
\multicolumn{14}{l}{\textit{\model after each epoch of the video stage}} \\
\quad Video stage, epoch 1 & 37.1 & 71.4 & 55.1 & 47.0 & 23.3 & 33.9 & 15.1 & 36.0 & 33.9 & 24.4 & 37.7 & 24.7 & 5.0 \\
\quad Video stage, epoch 2 & 44.4 & 77.4 & 55.8 & 45.8 & 23.9 & 36.1 & 14.8 & 36.4 & 35.3 & 23.9 & 39.4 & 21.3 & 4.0 \\
\quad Video stage, epoch 3 & 47.5 & 85.4 & 61.1 & 54.8 & 29.5 & 41.3 & 20.5 & 42.9 & 42.6 & 30.4 & 45.6 & 17.2 & 3.1 \\
\bottomrule
\end{tabular}}
\caption{\textbf{Per-benchmark results on the validation videos used during training} (3D AUC; Rot.: rotation-rate error in deg/s; Flip: \%): \model and the same run after each epoch of the video stage (the paper model is epoch 4). SA-V: official test split. Switching the memory off at inference is in \cref{tab:ablation}, bottom.}
\label{tab:supp_ablation}
\end{table*}

%% file: tables/robot_libero_full.tex
\begin{table*}[t]
\centering
\small
\setlength{\tabcolsep}{3.2pt}
\resizebox{\linewidth}{!}{%
\begin{tabular}{ll|cccc|cccc|cccc|cccc|c}
\toprule
 & & \multicolumn{4}{c|}{Spatial} & \multicolumn{4}{c|}{Object} & \multicolumn{4}{c|}{Goal} & \multicolumn{4}{c|}{Long} & \\
Policy & 3D perception & Obj & Pos & Sem & Task & Obj & Pos & Sem & Task & Obj & Pos & Sem & Task & Obj & Pos & Sem & Task & Mean \\
\midrule
NORA~\cite{hung2025norasmallopensourcedgeneralist} & -- & 92 & 0 & 91 & 0 & 86 & 0 & 92 & 0 & 58 & 0 & 88 & 0 & 46 & 0 & 74 & 0 & 39.2 \\
MolmoAct~\cite{lee2025molmoactactionreasoningmodels} & -- & 90 & 0 & 88 & 0 & 92 & 6 & 96 & 0 & 68 & 0 & 85 & 0 & 54 & 0 & 74 & 6 & 41.2 \\
$\pi_0$~\cite{black2026pi0visionlanguageactionflowmodel} & -- & 95 & 0 & \textbf{97} & 0 & 94 & 0 & 90 & 0 & 94 & 0 & 93 & 0 & 79 & 0 & 82 & 0 & 45.2 \\
X-VLA~\cite{zheng2025xvlasoftpromptedtransformerscalable} & -- & 97 & 0 & 96 & 0 & 89 & 2 & 98 & 8 & 68 & 1 & \textbf{98} & 9 & 62 & 0 & 95 & 10 & 45.8 \\
OpenVLA~\cite{kim2024openvlaopensourcevisionlanguageactionmodel} & -- & 97 & 0 & \textbf{97} & 0 & \textbf{98} & 0 & 98 & 0 & 96 & 0 & \textbf{98} & 0 & 81 & 0 & 96 & 0 & 47.6 \\
Flex-$\pi$~\cite{yan2026flexpimultistreamworldactionmodel} & -- & \textbf{99} & 26 & \textbf{97} & 0 & 97 & 5 & \textbf{100} & 0 & 76 & 11 & 97 & 10 & 77 & 5 & \textbf{99} & 10 & 50.6 \\
$\pi_{0.5}$~\cite{intelligence2025pi05visionlanguageactionmodelopenworld} & -- & 97 & 20 & \textbf{97} & 1 & \textbf{98} & 17 & 96 & 1 & \textbf{97} & \textbf{38} & 97 & 0 & \textbf{92} & 8 & 93 & 1 & 53.3 \\
\midrule
GAM~\cite{zhang2026groundedactionmodel3d} & WildDet3D + CoTracker3 & 96 & \textbf{60} & 95 & \textbf{88} & 88 & 47 & 99 & 50 & 69 & 19 & 97 & 16 & 50 & 5 & 89 & 8 & 61.0 \\
\rowcolor{oursbg} \policy (ours) & \model & 96 & 48 & 96 & 87 & 84 & \textbf{60} & \textbf{100} & \textbf{62} & 73 & 27 & 90 & \textbf{37} & 72 & \textbf{26} & 83 & \textbf{20} & \textbf{66.3} \\
\rowcolor{oursbg} & \quad $\Delta$ vs.\ GAM & \dz{0} & \ddn{$-$12} & \dup{+1} & \ddn{$-$1} & \ddn{$-$4} & \dup{+13} & \dup{+1} & \dup{+12} & \dup{+4} & \dup{+8} & \ddn{$-$7} & \dup{+21} & \dup{+22} & \dup{+21} & \ddn{$-$6} & \dup{+12} & \dup{+5.3} \\
\bottomrule
\end{tabular}}
\caption{\textbf{LIBERO-PRO per suite.} Success rate (\%) of the four LIBERO suites under the four LIBERO-PRO perturbations: new object appearance (Obj), swapped object positions (Pos), paraphrased instruction (Sem) and changed task (Task). Pos and Task change the layout or the goal, so a policy that replays the trajectory memorised for the training layout fails. GAM and \policy share the action head and training data and differ only in the 3D perception that produces the object observations; GAM numbers are from~\cite{zhang2026groundedactionmodel3d}. Ours: 50 rollouts per task; Goal-Obj ``put the wine bottle on the rack'' fails to load its perturbed scene and is counted as 0. Baseline numbers are from~\cite{zhang2026groundedactionmodel3d}, which takes them from the LIBERO-PRO leaderboard~\cite{zhou2026liberoprorobustfairevaluation}. Mean is over the 16 cells; best per column in bold.}
\label{tab:libero_full}
\end{table*}

%% file: tables/robot_robotwin.tex
\begin{table*}[t]
\centering
\small
\setlength{\tabcolsep}{3.4pt}
\resizebox{\linewidth}{!}{%
\begin{tabular}{ll|cc|cc|cc|cc|cc|cc|cc|cc}
\toprule
 & & \multicolumn{2}{c|}{\makecell{Beat block\\hammer}} & \multicolumn{2}{c|}{\makecell{Click\\bell}} & \multicolumn{2}{c|}{\makecell{Grab\\roller}} & \multicolumn{2}{c|}{\makecell{Handover\\block}} & \multicolumn{2}{c|}{\makecell{Place can\\basket}} & \multicolumn{2}{c|}{\makecell{Shake\\bottle}} & \multicolumn{2}{c|}{\makecell{Stack\\bowls}} & \multicolumn{2}{c}{Mean} \\
Policy & 3D perception & E & H & E & H & E & H & E & H & E & H & E & H & E & H & E & H \\
\midrule
DP~\cite{chi2024diffusionpolicyvisuomotorpolicy} & -- & 42 & 0 & 54 & 0 & \textbf{98} & 0 & 10 & 0 & 18 & 0 & 65 & 8 & 61 & 0 & 49.7 & 1.1 \\
ACT~\cite{zhao2023learningfinegrainedbimanualmanipulation} & -- & 56 & 3 & 58 & 3 & 94 & 25 & 42 & 0 & 1 & 0 & 74 & 10 & 82 & 0 & 58.1 & 5.9 \\
DP3~\cite{ze20243ddiffusionpolicygeneralizable} & -- & 72 & 8 & 90 & 0 & \textbf{98} & 2 & 70 & 0 & 67 & 2 & 98 & 19 & 83 & 6 & 82.6 & 5.3 \\
RDT~\cite{liu2025rdt1bdiffusionfoundationmodel} & -- & 77 & 37 & 80 & 9 & 74 & 43 & 45 & 14 & 19 & 6 & 74 & 45 & 76 & 30 & 63.6 & 26.3 \\
$\pi_0$~\cite{black2026pi0visionlanguageactionflowmodel} & -- & 43 & 21 & 44 & 3 & 96 & 80 & 45 & 8 & 41 & 5 & 97 & 60 & \textbf{91} & 41 & 65.3 & 31.1 \\
\midrule
GAM~\cite{zhang2026groundedactionmodel3d} & WildDet3D + CoTracker3, released & \textbf{87} & 27 & \textbf{100} & 74 & 97 & \textbf{99} & \textbf{98} & 55 & 74 & 65 & 98 & \textbf{88} & \textbf{91} & \textbf{73} & \textbf{92.1} & 68.7 \\
\rowcolor{oursbg} \policy (ours) & \model & 85 & \textbf{49} & \textbf{100} & \textbf{84} & \textbf{98} & 96 & 93 & \textbf{57} & \textbf{78} & \textbf{74} & \textbf{99} & 81 & 87 & 65 & 91.4 & \textbf{72.3} \\
\rowcolor{oursbg} & \quad $\Delta$ vs.\ released & \ddn{$-$2} & \dup{+22} & \dz{0} & \dup{+10} & \dup{+1} & \ddn{$-$3} & \ddn{$-$5} & \dup{+2} & \dup{+4} & \dup{+9} & \dup{+1} & \ddn{$-$7} & \ddn{$-$4} & \ddn{$-$8} & \ddn{$-$0.7} & \dup{+3.6} \\
\bottomrule
\end{tabular}}
\caption{\textbf{RoboTwin 2.0.} Success rate (\%, 100 rollouts) in clean (E, Easy) and domain-randomised (H, Hard) scenes on the seven tasks for which GAM policies are released. All methods follow the single-task protocol: one policy per task trained on 50 clean demonstrations. Baselines are from the RoboTwin 2.0 paper~\cite{chen2025robotwin20scalabledata}; the GAM rows are run in our evaluation and differ only in the 3D perception. GAM reports only the 50-task average (\cref{tab:robotwin50}).}
\label{tab:robotwin}
\end{table*}

%% file: tables/robot_robotwin50_full.tex
\begin{table}[t]
\centering
\scriptsize
\setlength{\tabcolsep}{2.5pt}
\begin{tabular}{lcc|lcc}
\toprule
Task & E & H & Task & E & H \\
\midrule
Adjust bottle & 100 & 81 & Place can basket & 78 & 74 \\
Beat block hammer & 85 & 49 & Place cans plasticbox & 89 & 78 \\
Blocks ranking rgb & 52 & 40 & Place container plate & 67 & 25 \\
Blocks ranking size & 21 & 16 & Place dual shoes & 50 & 40 \\
Click alarmclock & 98 & 74 & Place empty cup & 83 & 64 \\
Click bell & 100 & 84 & Place fan & 56 & 39 \\
Dump bin bigbin & 91 & 50 & Place mouse pad & 12 & 16 \\
Grab roller & 98 & 96 & Place object basket & 64 & 53 \\
Handover block & 93 & 57 & Place object scale & 25 & 11 \\
Handover mic & 99 & 89 & Place object stand & 60 & 53 \\
Hanging mug & 18 & 14 & Place phone stand & 36 & 35 \\
Lift pot & 79 & 44 & Place shoe & 85 & 66 \\
Move can pot & 82 & 56 & Press stapler & 79 & 71 \\
Move pillbottle pad & 39 & 22 & Put bottles dustbin & 82 & 61 \\
Move playingcard away & 81 & 53 & Put object cabinet & 30 & 31 \\
Move stapler pad & 18 & 8 & Rotate qrcode & 77 & 48 \\
Open laptop & 85 & 73 & Scan object & 34 & 28 \\
Open microwave & 75 & 26 & Shake bottle & 99 & 81 \\
Pick diverse bottles & 43 & 32 & Shake bottle horizontally & 99 & 86 \\
Pick dual bottles & 64 & 50 & Stack blocks three & 67 & 42 \\
Place a2b left & 49 & 38 & Stack blocks two & 63 & 51 \\
Place a2b right & 43 & 27 & Stack bowls three & 78 & 62 \\
Place bread basket & 39 & 30 & Stack bowls two & 87 & 65 \\
Place bread skillet & 28 & 24 & Stamp seal & 38 & 26 \\
Place burger fries & 83 & 71 & Turn switch & 55 & 38 \\
\midrule
\multicolumn{6}{l}{Mean over 50 tasks (E / H / average): 65.1 / 49.0 / 57.0} \\
\multicolumn{6}{l}{GAM~\cite{zhang2026groundedactionmodel3d}: 63.0 / 47.6 / 55.3} \\
\bottomrule
\end{tabular}
\caption{\textbf{RoboTwin 2.0 per task}, \policy, success rate (\%, 100 rollouts) in clean (E) and randomized (H) scenes. GAM reports only the 50-task mean.}
\label{tab:robotwin50_full}
\end{table}

%% file: tables/robot_time.tex
\begin{table}[t]
\centering
\small
\setlength{\tabcolsep}{5pt}
\begin{tabular}{lrrr}
\toprule
ms / step & GAM & \cellcolor{oursbg}Ours & Speed-up \\
\midrule
3D detection + association & 670 & \cellcolor{oursbg}\textbf{255} & 2.6$\times$ \\
Policy & 219 & \cellcolor{oursbg}204 &  \\
Simulator & 23 & \cellcolor{oursbg}21 &  \\
\bottomrule
\end{tabular}
\caption{\textbf{Run time} per control step on LIBERO-PRO (one H200, mean over 600 steps). GAM runs WildDet3D on every frame and associates the objects over time with CoTracker3 point tracks; \model does both in one model. The one-off first-frame grounding (1369 vs.\ 1462\,ms) is excluded.}
\label{tab:robot_time}
\end{table}

%% file: tables/videoedit.tex
\begin{table}[t]
\centering
\footnotesize
\setlength{\tabcolsep}{2pt}
\begin{tabular}{lcccccc}
\toprule
 & \multicolumn{4}{c}{Follows the edit} & \multicolumn{2}{c}{Quality} \\
\cmidrule(lr){2-5}\cmidrule(lr){6-7}
 & 3D & 2D & 2D$_\text{div}$ & \#$>$.5 & Subj. & Bg. \\
\midrule
Input (no edit) & 0.155 & 0.339 & 0.105 & 2 & -- & -- \\
Text only & 0.087 & 0.264 & 0.151 & 3 & 0.916 & 0.940 \\
\rowcolor{oursbg} Text + 3D box & \textbf{0.250} & \textbf{0.552} & \textbf{0.496} & \textbf{11} & \textbf{0.936} & \textbf{0.945} \\
\bottomrule
\end{tabular}
\caption{\textbf{Box-conditioned video editing}: 17 edits on 12 held-out real videos, same first frame and seed.
We track the edited object in each generated video with \model and compare it with the edited box.
3D: 3D IoU; 2D: IoU of the tracked 2D box with the projected edited box; 2D$_\text{div}$: only frames where the edit departs from the original motion; \#$>$.5: edits with 2D IoU above 0.5.
``Input'' scores the unedited video against the edit, \ie a generator that ignores it; the input scores 0.64 2D IoU against its own track (upper bound).
Subj./Bg.: VBench subject / background consistency.}
\label{tab:videoedit}
\end{table}